\documentclass{article}

\usepackage{PRIMEarxiv}

\usepackage[utf8]{inputenc}
\usepackage[T1]{fontenc}
\usepackage[natbibapa]{apacite}
\usepackage{hyperref}
\usepackage{url}
\usepackage{graphicx}%
\usepackage{multirow}%
\usepackage{amsmath,amssymb,amsfonts}%
\usepackage{amsthm}%
\usepackage{mathrsfs}%
\usepackage[title]{appendix}%
\usepackage{xcolor}%
\usepackage{textcomp}%
\usepackage{booktabs}%
\usepackage{array}%
\usepackage{microtype}
\usepackage{pdfpages}
\hypersetup{colorlinks=true,linkcolor=blue!50!black,citecolor=blue!50!black,urlcolor=blue!50!black}

\AtBeginDocument{}

\theoremstyle{plain}%
\newtheorem{theorem}{Theorem}%
\newtheorem{proposition}{Proposition}%

\newcommand{\D}{\mathbb{D}}
\newcommand{\ip}[2]{\langle #1,#2\rangle}

\title{Beyond real hyperbolic space: network representation learning in the Bergman ball}

\author{
	Vladimir Ja\'cimovi\'c \\
	Faculty of Natural Sciences and Mathematics \\
	University of Montenegro, Podgorica, Montenegro \\
	\texttt{vladimirj@ucg.ac.me} \\
	\And
	Zinaid Kapi\'c\thanks{Corresponding author.} \\
	Faculty of Engineering \\
	University of Rijeka, Rijeka, Croatia \\
	Faculty of Technical Engineering \\
	University of Biha\'c, Biha\'c, Bosnia and Herzegovina \\
	\texttt{zkapic@uniri.hr} \\
	\And
	Vehid Kurti\'c \\
	Faculty of Natural Sciences and Mathematics \\
	University of Montenegro, Podgorica, Montenegro \\
	Faculty of Philosophy \\
	University of Zenica, Zenica, Bosnia and Herzegovina \\
	\texttt{vehid.kurtic@unze.ba} \\
}

\begin{document}
\maketitle

\begin{abstract}
Over the last decade, hyperbolic representations have shown very strong results in machine learning, especially for hierarchical data. So far, however, hyperbolic machine learning has been developed almost exclusively in real hyperbolic spaces. We propose the unit ball in $\mathbb{C}^m$ with the Bergman metric, a model of complex hyperbolic space, as a representation space, with Calabi's diastasis as basic proximity score. On this basis we construct equivariant systems of interacting particles (swarms) for three tasks on networks: embedding (reconstruction and link prediction), community detection, and tracking of slowly varying networks. With real symmetric couplings these swarms are gradient flows of explicit potentials, and every minimizer of the embedding loss is a balanced configuration. A single framework thus handles all three tasks, and it is competitive with strong specialized baselines on each of them, although it does not consistently outperform them. At equal dimension, both hyperbolic balls reconstruct tree-like networks far better than Euclidean space. On three networks with pronounced hubs, the Bergman ball is more accurate than the real hyperbolic (Poincar\'e) ball. The rich structure of the Bergman ball, with its kernels, coherent states and complex phases, makes these representations a promising basis for a variety of downstream tasks.
\end{abstract}


	\section{Introduction}\label{sec:introduction}
	
	Geometric machine learning (ML) is a rapidly evolving field that builds the symmetries and the non-Euclidean structure of data into learning algorithms~\citep{bronstein2021}. One of its most promising directions is hyperbolic ML. Since the introduction of Poincar\'e embeddings about a decade ago~\citep{nickel2017}, it has attracted steadily increasing attention from the ML research community~\citep{nickel2018,ganea2018hnn,chami2019,peng2022,mettes2024}. The volume of a hyperbolic ball grows exponentially with its radius, like the number of nodes in a tree, and trees embed in the hyperbolic plane with arbitrarily small distortion~\citep{sarkar2011,desa2018}. Hyperbolic spaces therefore enable faithful representations of hierarchies and hypernymies~\citep{nickel2017,ganea2018}, and the distance from the origin can encode uncertainty~\citep{khrulkov2020,atigh2022}. This leads to compact models with few dimensions~\citep{desa2018,gu2019}. In parallel, it has been argued that hyperbolic latent representations make deep reinforcement learning more effective and more stable, because the possible future states of an agent form a tree~\citep{cetin2023}. In network science, hyperbolic geometry explains the heavy-tailed degrees and strong clustering observed in many real networks~\citep{krioukov2010,papadopoulos2012}.
	
	Essentially all of these studies learn representations in \emph{real} hyperbolic spaces, mostly in the Poincar\'e ball and in the Lorentz model (hyperboloid)~\citep{nickel2017,nickel2018}. These spaces have the same constant negative curvature in every direction. Only a few works go beyond this setting. Xiao et al.\ embedded hierarchies in the unit ball of complex hyperbolic space~\citep{xiao2021} and later extended this to knowledge graphs~\citep{xiao2022}. L\'opez et al.\ used Siegel spaces and other Hermitian symmetric spaces of higher rank~\citep{lopez2021hermitian,lopez2021symmetric}.
	
	In this study we develop the unit ball in $\mathbb{C}^m$, equipped with the Bergman metric, as a representation space for hyperbolic ML. We call it the \emph{Bergman ball} and denote it by $\D^m$. The Bergman ball is backed by a rich classical theory. Mathematicians have studied it for about a century, since Bergman introduced his kernel function~\citep{bergman1922}, and it belongs to the broad family of bounded symmetric domains~\citep{helgason1979}. In complex dimension one (real dimension two), the Bergman ball and the real hyperbolic ball both reduce to the classical Poincar\'e disc, the minimal model of hyperbolic geometry. In every complex dimension $m\ge2$ the two models are non-equivalent and have different properties, although both are negatively curved.
	
	Several features of the Bergman ball are potentially useful for ML.
	\begin{itemize}
		\item \emph{Two curvatures.} With our normalization, sectional curvature equals $-4$ on complex lines and $-1$ on totally real planes, and lies in between otherwise. A space with two curvature scales may represent hierarchy and modular or hub-dominated structure at the same time. This is a hypothesis, which our experiments test only indirectly.
		\item \emph{Complex phase.} The Hermitian product $\ip{z}{w}$ is complex-valued. Triples of points carry Cartan's angular invariant, which has no counterpart in real hyperbolic space~\citep{goldman1999}. Complex phases may therefore encode asymmetric or directed relationships, which we do not test here.
		\item \emph{K\"ahler structure.} The Bergman ball is a K\"ahler manifold with a global K\"ahler potential. This yields real- and complex-valued kernels, Calabi's diastasis and reproducing kernel Hilbert spaces (RKHS)~\citep{aronszajn1950,zhu2005}. These spaces have a quantum-theoretic interpretation in terms of coherent states of $SU(m,1)$~\citep{perelomov1986,berezin1974}. Appendix~\ref{app:glossary} collects these tools.
		\item \emph{Explicit symmetries.} The holomorphic automorphisms form the group $PU(m,1)$, the quotient of $SU(m,1)$ by its finite centre. They act transitively by explicit M\"obius-type maps, so that equivariant operations can be written in closed form. The stabilizer of a point is $U(m)$, which is smaller than the stabilizer $O(2m)$ in the real ball of the same real dimension. The Bergman ball thus distinguishes complex directions, and this is the source of its additional structure.
	\end{itemize}
	
	We consider three tasks on undirected networks: embedding (reconstruction and link prediction), community detection, and tracking of slowly varying networks (communities, individual nodes and future contacts). As the computational tool we use systems of interacting abstract particles (\emph{swarms}) whose dynamics commute with the isometries of the ball. Two simple facts guide the present paper. First, if all particles follow the same infinitesimal automorphism, the swarm moves rigidly by a curve in the automorphism group. All mutual distances are then preserved, so no clustering or embedding can occur. Second, pairwise couplings that depend only on distances keep the dynamics equivariant while letting the particles move differently, which is what embedding and clustering require.
	
	The central quantity of the paper is \emph{Calabi's diastasis}~\citep{calabi1953}, a potential-independent function built from the K\"ahler potential. In the Bergman ball it is a function of the Bergman kernel, and it equals $2\nu\log\cosh$ of the Bergman distance for a parameter $\nu>0$. It thus behaves like a squared distance for nearby points and like a distance for distant ones. The quantity $e^{-D_\nu}$ is Berezin's kernel and the transition probability between coherent states. The diastasis yields closed-form gradients and simple computational procedures. We replace the distance in the softmax ranking loss of Nickel and Kiela by the diastasis to obtain the embedding swarm. We use $e^{-\beta D_\nu}$ as attention weights in a community-detection swarm. When the interactions between particles are real and symmetric, these Bergman swarms are gradient flows of explicit potentials, with respect to the Bergman metric rescaled by positive per-particle factors. Swarms can also be defined with complex or directed interactions. They remain equivariant but need not be gradient flows, and they may have periodic orbits. The swarm formulation is thus broader than gradient-based optimization. This is relevant for directed networks and knowledge graphs, which we leave for future work.
	
	The real hyperbolic ball is not a K\"ahler manifold. However, it sits inside the Bergman ball as a totally real, totally geodesic slice, and we define its diastasis by restriction. The Euclidean squared distance is Calabi's diastasis of flat $\mathbb{C}^m$. The same ranking loss can therefore be used in all three geometries, which allows a controlled comparison at equal dimension. Poincar\'e swarms in the real ball are our main control, and Euclidean swarms serve as the zero-curvature control. For slowly varying networks, we study two memory mechanisms: warm starts, which keep the memory in the particle positions, and plastic Hebbian couplings, which keep it in the interactions. The temporal experiments use Bergman swarms, with Euclidean controls in two exploratory experiments.
	
	We present an extensive experimental study comparing Euclidean space, the Poincar\'e ball and the Bergman ball as representation spaces. For static networks we use a strongly hierarchical network (the WordNet mammal tree~\citep{miller1995}), a moderately hierarchical network with hubs (the political blogs of Adamic and Glance~\citeyearpar{adamic2005}, PolBlogs) and four further networks, from a tree to a contact network. For temporal networks we use a drifting synthetic network with known ground truth and the contacts between students of a high school in Marseille~\citep{mastrandrea2015}. The latter network is not hierarchical, but it is pronouncedly modular. At four real dimensions, both hyperbolic balls perform almost equally well on the two tree-like networks and far better than Euclidean space. On three networks with pronounced hubs, including PolBlogs, the Bergman ball gives clearly higher reconstruction accuracy than the Poincar\'e ball (Section~\ref{sec:geomcomp}). This may reflect the representative power of a manifold with two curvature scales for hubs, but our experiments do not isolate this effect. At ten real dimensions on PolBlogs, the two hyperbolic balls perform similarly. For temporal networks, warm-started Bergman swarms approach the accuracy of independent refits at a fraction of the cost and track migrating nodes much better. Plastic Bergman swarms are competitive with strong graph baselines in community tracking and contact prediction, but they do not consistently outperform them. Overall, the Bergman ball, together with the diastasis and equivariant swarms, is a strong and versatile model. A single framework handles all three tasks and performs competitively on each, and the rich structure of the ball makes it a promising basis for downstream tasks.
	
	\paragraph{Contributions.}
	\begin{itemize}
		\item \emph{Framework.} Diastasis-based Bergman swarms for embedding, community detection and temporal tracking, with Poincar\'e and Euclidean swarms that share the same ranking-loss form as controls (Sections~\ref{sec:methods}--\ref{sec:temporal-framework}).
		\item \emph{Theory.} Every critical point of the embedding loss is balanced (Theorem~\ref{thm:balance}). The two community-detection swarms are gradient flows: one ascends the purity of an empirical coherent-state ensemble, and the other descends a network diastasis energy (Propositions~\ref{prop:grad} and~\ref{prop:flows}). A quantum-theoretic interpretation describes swarms as Schr\"odinger equations for coherent states and the link functions as Born's rule (Appendix~\ref{app:quantum}).
		\item \emph{Static experiments.} A comparison of the three geometries at equal dimension on six networks (Section~\ref{sec:geomcomp}), and community detection on PolBlogs against Louvain and (regularized) spectral clustering.
		\item \emph{Temporal methods and experiments.} Warm starts and plastic Hebbian couplings, a synthetic benchmark with ground truth (Section~\ref{sec:synth}), and a study of the high-school network under published protocols and against spectral embeddings of equal dimension (Sections~\ref{sec:hs} and~\ref{sec:lit}).
	\end{itemize}
	
	\paragraph{Outline.} Section~\ref{sec:related} reviews related work. Section~\ref{sec:methods} introduces the Bergman ball, the Poincar\'e ball and the diastasis. Sections~\ref{sec:embedding-framework}, \ref{sec:community-framework} and~\ref{sec:temporal-framework} describe the embedding swarm, the community-detection swarms and the temporal swarms. Section~\ref{sec:experimental-design} describes the data and protocols, and Section~\ref{sec:results} presents the results, and Section~\ref{sec:concl} concludes with a discussion. Appendix~\ref{app:quantum} contains the quantum-theoretic interpretation and derives the link functions, and Appendix~\ref{app:glossary} collects the main mathematical tools for machine learning in the Bergman ball.
	
	\section{Related work}\label{sec:related}
	
	\paragraph{Hyperbolic embeddings and latent-space models.}
	\citet{krioukov2010} showed how heavy-tailed degree distributions and strong clustering arise in random graphs based on hyperbolic geometry. In these models, radial position corresponds to popularity and angular separation to similarity~\citep{papadopoulos2012}. \citet{nickel2017,nickel2018} learned low-dimensional representations of taxonomies in the Poincar\'e ball and in the Lorentz model, with clear advantages over Euclidean embeddings on hierarchical tasks. Subsequent work examined representation trade-offs~\citep{desa2018}, hierarchical entailment~\citep{ganea2018}, hyperbolic neural networks~\citep{ganea2018hnn,chami2019} and mixed-curvature product spaces~\citep{gu2019}. In latent-space models of networks~\citep{hoff2002}, link probabilities decrease with geometric separation.
	
	\paragraph{Complex hyperbolic and Hermitian symmetric embeddings.}
	\citet{xiao2021} proposed embeddings of hierarchical data in the unit ball model of complex hyperbolic space. They reported improvements over real hyperbolic embeddings, in particular on multitrees, and later applied complex hyperbolic geometry to multi-relational knowledge graphs~\citep{xiao2022}. \citet{lopez2021hermitian,lopez2021symmetric} embedded graphs in Siegel spaces, which are Hermitian symmetric spaces of higher rank. To our knowledge, none of these works uses Calabi's diastasis, reproducing kernels or swarm dynamics, and they do not address community detection or temporal networks. Our comparisons also keep the real dimension and the form of the loss fixed across geometries.
	
	\paragraph{Interacting particles and community detection.}
	Our swarms build on equivariant dynamics in hyperbolic balls~\citep{jacimovic2025}, on hyperbolic barycenters~\citep{jacimovickalaj2024,jacimovic2025clustering} and on the particle view of self-attention~\citep{geshkovski2023}. We compare the community-detection swarms with Louvain modularity optimization~\citep{blondel2008}, conventional spectral clustering and the regularized spectral approach of \citet{qin2013}. Heterogeneous degrees can distort spectral embeddings. Regularization mitigates this problem, but does not always eliminate it. One of our swarms forms transient geometric clusters, which we identify by a distance-threshold rule rather than by a separate $K$-means step.
	
	\paragraph{Dynamic latent-space models and evolutionary clustering.}
	Latent-space models have dynamic extensions in which vertex positions evolve over time~\citep{sarkar2005,sewell2015}. Our temporal prior penalizes changes between consecutive positions, whereas warm starts reuse the previous fit. Evolutionary clustering~\citep{chakrabarti2006} and evolutionary spectral clustering~\citep{chi2007} smooth partitions or affinity matrices over time. Our spectral baseline uses the same decayed contact matrix as the data-Hebbian couplings.
	
	\paragraph{Dynamic and hyperbolic graph embeddings.}
	Dynamic graph embeddings such as DynGEM~\citep{goyal2018} update representations over snapshots. TGN~\citep{rossi2020} uses memory modules, and HTGN~\citep{yang2021} uses hyperbolic temporal representations. Hyperbolic network models~\citep{krioukov2010,papadopoulos2012} also motivate our synthetic generator. \citet{liu2024tgc,liu2026benchtgc} studied temporal graph clustering. Their \emph{School} benchmark is based on the high-school contact network used here, but their evaluation protocols differ from ours.
	
	\paragraph{Temporal network prediction.}
	Memory-based prediction has been explored for higher-order temporal interactions~\citep{jungmuller2023}. Our pairwise baselines use decayed contact histories, optionally with common-neighbour scores, and are tuned on validation days. The high-school contacts were also used for higher-order link prediction~\citep{benson2018}, under a different protocol.
	
	\paragraph{Plasticity.}
	Our coupling updates draw on Hebbian learning~\citep{hebb1949} and on the delta (Widrow--Hoff) rule~\citep{widrow1960}. Two of our variants accumulate contact information, while the Hebbian/anti-Hebbian rule uses prediction residuals. These are adaptations of the original learning principles to pairwise swarm couplings.
	
	\section{Geometry, diastasis and coherent states}\label{sec:methods}\label{sec:geom}
	
	The Bergman ball is the main representation space of this paper. The real hyperbolic (Poincar\'e) ball serves as the main control, and Euclidean space as the zero-curvature control. We call swarms in $\D^m$ whose dynamics commute with the holomorphic automorphisms (the holomorphic isometries of the Bergman metric) \emph{Bergman swarms}. Swarms in the real hyperbolic ball $\mathbb{B}^n\subset\mathbb{R}^n$ whose dynamics commute with the M\"obius transformations of the ball are called \emph{Poincar\'e swarms}. For $m=1$ and $n=2$ both are swarms in the Poincar\'e disc. In real dimension $2m\ge4$ they live in different geometries: pinched complex hyperbolic and constant-curvature real hyperbolic.
	
	\paragraph{Calabi's diastasis.}
	Let $M$ be a K\"ahler manifold whose K\"ahler potential is, at least locally, of the form $\log K(z,z)$, where $K(z,w)$ is holomorphic in $z$ and antiholomorphic in $w$. Calabi's diastasis~\citep{calabi1953} is
	\[
	D(z,w)=\log K(z,z)+\log K(w,w)-\log K(z,w)-\log K(w,z).
	\]
	It does not depend on the choice of potential. It vanishes exactly when $z=w$ and is positive nearby. Calabi introduced it to decide when a K\"ahler manifold admits a holomorphic isometric embedding into a projective space. In the balls considered below, $K$ is a reproducing kernel and the diastasis is a function of the distance.
	
	\paragraph{The Bergman ball.}
	Let $\D^m=\{z\in\mathbb{C}^m:|z|<1\}$, with the Hermitian product $\ip{z}{w}=\sum_k z_k\bar w_k$. We use the normalized complex hyperbolic (Bergman) metric with K\"ahler potential $-\log(1-|z|^2)$. This metric is $1/(m+1)$ times the metric defined by the classical Bergman kernel. Its holomorphic sectional curvature is $-4$, and for $m\ge2$ its real sectional curvatures lie between $-4$ and $-1$. For $a\in\D^m$, let $s_a=(1-|a|^2)^{1/2}$, let $P_a$ be the orthogonal projection onto $\mathbb{C}a$, and put $Q_a=I-P_a$ (with $P_0=0$). The inverse of the metric matrix $H(a)$ is
	\[
	H(a)^{-1}=s_a^4P_a+s_a^2Q_a.
	\]
	Thus the inverse metric scales radial and transverse components by $s_a^4$ and $s_a^2$, respectively. The holomorphic automorphisms of $\D^m$ are generated by unitary transformations and the involutions
	\begin{equation}\label{eq:mobius-automorphism}
		m_a(z)=\frac{a-P_az-s_aQ_az}{1-\ip{z}{a}},
	\end{equation}
	which exchange $a$ and $0$~\citep{rudin1980,zhu2005}. The associated Bergman distance is $d_B(z,w)=\operatorname{artanh}|m_w(z)|$. We write
	\[
	k(z,w)=1-|m_w(z)|^2
	=\frac{(1-|z|^2)(1-|w|^2)}{|1-\ip{z}{w}|^2}
	=\cosh^{-2}d_B(z,w),
	\]
	so that $\varphi(z,w)=-\log k(z,w)=2\log\cosh d_B(z,w)$. For $\nu>0$, the function $K_\nu(z,w)=(1-\ip{z}{w})^{-\nu}$ is the reproducing kernel of a Hilbert space $H_\nu$ of holomorphic functions~\citep{aronszajn1950,zhu2005}. For $\nu>m$, $H_\nu$ is a weighted Bergman space, and $\nu=m+1$ gives the classical Bergman space. Since $\log K_\nu(z,z)=-\nu\log(1-|z|^2)$, Calabi's diastasis of $K_\nu$ is
	\begin{equation}\label{eq:diastasis}
		D_\nu(z,w)=\nu\varphi(z,w)
		=-\nu\log k(z,w)
		=2\nu\log\cosh d_B(z,w).
	\end{equation}
	The diastasis is therefore invariant under all automorphisms. It behaves like $\nu d_B^2$ for nearby points and like $2\nu d_B$ for distant ones, so it interpolates between a squared distance and a distance. With the convention $\operatorname{grad}f=2H^{-1}\partial_{\bar z}f$ for real-valued functions, one obtains (see the proof of Proposition~\ref{prop:grad})
	\begin{equation}\label{eq:gradphi}
		\operatorname{grad}_a\varphi(a,\xi)
		=2\,(s_a^2P_a+s_aQ_a)\,m_a(\xi).
	\end{equation}
	The gradient of $\varphi(\cdot,\xi)$ at $a$ therefore points away from $\xi$, and its negative gradient points towards $\xi$. The disc is the case $m=1$.
	
	\paragraph{Coherent states and the Berezin kernel.}
	The normalized kernel functions $e_z=K_\nu(\cdot,z)/\sqrt{K_\nu(z,z)}$ are the coherent states of $SU(m,1)$ in the sense of \citet{perelomov1986}. The map $z\mapsto[e_z]$ is an isometric embedding of the ball, with metric scaled by $\nu$, into projective Hilbert space. Moreover,
	\[
	e^{-D_\nu(z,w)}=k(z,w)^\nu=|\ip{e_z}{e_w}|^2
	\]
	is the transition probability between the coherent states at $z$ and $w$. It is also the Berezin kernel of Berezin's quantization of the ball~\citep{berezin1974}. In this language, a fitted embedding is an ensemble of coherent states. The holomorphic barycenter of a set of points~\citep{jacimovickalaj2024} is used below both to centre configurations and to interpret the attention swarms (Section~\ref{sec:cd}). It is the maximum-likelihood coherent state of the ensemble (Proposition~\ref{prop:mle}). Appendix~\ref{app:quantum} develops this quantum-theoretic interpretation in detail.
	
	\paragraph{The HolNat family.}
	For $a\in\D^m$ and $s>m$, let $\mathrm{HolNat}_m(a,s)$ be the probability distribution on $\D^m$ with density proportional to $k(a,w)^s=(1-|m_a(w)|^2)^s$ with respect to the invariant measure $d\lambda(w)=dV(w)/(1-|w|^2)^{m+1}$. The condition $s>m$ makes the density integrable. The family is isometry-equivariant: an automorphism $\phi$ maps $\mathrm{HolNat}_m(a,s)$ to $\mathrm{HolNat}_m(\phi(a),s)$. (No single probability measure on the noncompact ball is invariant under every isometry.) For $s=\nu$, $\mathrm{HolNat}_m(a,\nu)$ is the outcome distribution of a coherent-state measurement in the state $e_a$ (Proposition~\ref{prop:born}).
	
	\paragraph{The Poincar\'e ball.}
	As real hyperbolic controls we use Poincar\'e swarms in $\mathbb{B}^n=\{x\in\mathbb{R}^n:|x|<1\}$, whose isometries are represented by M\"obius transformations of the ball. Define
	\[
	k(x,y)=\frac{(1-|x|^2)(1-|y|^2)}{1-2x\cdot y+|x|^2|y|^2}
	=\frac{(1-|x|^2)(1-|y|^2)}{|x-y|^2+(1-|x|^2)(1-|y|^2)}.
	\]
	Let $d_P$ denote the distance of the Poincar\'e metric $4|dx|^2/(1-|x|^2)^2$, which has sectional curvature $-1$. Then
	\[
	\cosh d_P(x,y)=1+\frac{2|x-y|^2}{(1-|x|^2)(1-|y|^2)},
	\qquad k(x,y)=\cosh^{-2}\!\left(\frac{d_P(x,y)}{2}\right).
	\]
	We consider two diastasis-type functions, corresponding to two curvature normalizations:
	\begin{equation}\label{eq:real-diastases}
		\begin{aligned}
			\varphi_{-1}(x,y)
			&=2\log\cosh d_P(x,y)
			=2\log\frac{2-k(x,y)}{k(x,y)},\\
			\varphi_{-4}(x,y)
			&=-\log k(x,y)
			=2\log\cosh\!\left(\frac{d_P(x,y)}{2}\right).
		\end{aligned}
	\end{equation}
	In both cases we set $D_\nu=\nu\varphi$. The real ball is not a K\"ahler manifold, so Calabi's definition does not apply to it directly. However, the first function is the restriction of the Bergman diastasis to a totally real, totally geodesic slice. More precisely, $\D^n\cap\mathbb{R}^n$ inside the complex Bergman ball $\D^n$ is the Beltrami--Klein model of real hyperbolic space of curvature $-1$. For real points $u,v$ in this slice, the Bergman distance satisfies
	\[
	\cosh d_B(u,v)
	=\frac{1-u\cdot v}{\sqrt{(1-|u|^2)(1-|v|^2)}}.
	\]
	Under the change of coordinates $u=2x/(1+|x|^2)$ from the Poincar\'e ball, one has $d_B(u,v)=d_P(x,y)$. Hence the restriction of $2\nu\log\cosh d_B$ is exactly $\nu\varphi_{-1}$. This identifies the real diastasis geometrically. It does not identify the ambient $\D^n$ with the ball $\D^{n/2}$ used in our equal-dimension comparisons.
	
	The second function corresponds to the rescaled metric $|dx|^2/(1-|x|^2)^2$ of curvature $-4$, whose distance is $d_P/2$. This choice matches the holomorphic sectional curvature of the Bergman ball, whereas the curvature-$-1$ choice matches that of its totally real slices. We refer to these variants as the real balls of curvature $-1$ and $-4$. The regularizer in Eq.~\eqref{eq:loss} uses the same coordinate prior for both:
	\[
	-\log(1-|x|^2)=\varphi_{-4}(x,0).
	\]
	
	\paragraph{Euclidean space.}
	For the even real dimensions $n=2m$ used here, we identify $\mathbb{R}^n$ with $\mathbb{C}^m$ and take $\varphi(u,v)=|u-v|^2$ and $D_\nu(u,v)=\nu|u-v|^2$. This is Calabi's diastasis of flat $\mathbb{C}^m$ with K\"ahler potential $|z|^2$. We use the Gaussian prior $\sum_i|u_i|^2$ in place of the boundary prior. The resulting \emph{Euclidean swarm} is ordinary gradient descent in the node coordinates and provides the zero-curvature control.
	
	\paragraph{A common exponent.}
	Throughout, the dimension of a representation is its number of real coordinates per node, so that $\D^2$, $\mathbb{B}^4$ and $\mathbb{R}^4$ all have dimension four. In every geometry of real dimension $n=2m$, we use the same exponent $\nu=n/2+1=m+1$. Each diastasis is a function of the relevant metric distance. It equals $2\nu\log\cosh d$ for the Bergman ball and for the two correspondingly normalized real balls, and $\nu d^2$ in Euclidean space. The embedding comparisons therefore keep the real dimension, the exponent and the form of the ranking loss fixed, while using the appropriate metric and regularizer in each geometry.
	
	\section{Embedding swarm}\label{sec:embedding-framework}\label{sec:emb}
	
	\paragraph{From softmax ranking to the loss.}
	Following \citet{nickel2017}, we model each observed edge $(u,v)$ as the outcome of a ranking experiment: node $u$ chooses one partner from the candidate set $C_u=\{v\}\cup\{v'\notin N(u)\}$, which contains the true neighbour $v$ and all non-neighbours of $u$. Candidates closer to $u$ are more likely to be chosen. Where Nickel and Kiela use the softmax of the negative distance, we use the softmax of the negative diastasis:
	\begin{equation}\label{eq:ranking-softmax}
		P(v\mid u)=\frac{e^{-D_\nu(u,v)}}{\sum_{v'\in C_u}e^{-D_\nu(u,v')}}
		=\frac{|\ip{e_u}{e_v}|^2}{\sum_{v'\in C_u}|\ip{e_u}{e_{v'}}|^2}.
	\end{equation}
	The coherent-state overlap expression on the right applies directly in the Bergman ball. The same diastasis-based softmax is used for the other geometries. It normalizes the transition-probability scores over the candidate set (see Proposition~\ref{prop:born}(iii) for its interpretation). Since $D_\nu=\nu\varphi$, the parameter $\nu$ plays the role of an inverse temperature in the softmax. The negative log-likelihood of the observed rankings, $-\sum_{(u,v)\in E}\log P(v\mid u)$, together with a boundary regularizer, gives the loss
	\begin{equation}\label{eq:loss}
		\begin{split}
			\mathcal{L}={}&\sum_{(u,v)\in E}\Bigl[D_\nu(u,v)+\log\Bigl(e^{-D_\nu(u,v)}+\sum_{v'\notin N(u)}e^{-D_\nu(u,v')}\Bigr)\Bigr]\\
			&-s_0\sum_i\log(1-|z_i|^2).
		\end{split}
	\end{equation}
	The last term is the negative logarithm of a radial prior whose coordinate density is proportional to $\prod_i(1-|z_i|^2)^{s_0}$. We use $s_0=1$. The prior fixes the location of a configuration relative to the origin, whereas the ranking term depends only on pairwise diastases. The same form of ranking loss is used in the Poincar\'e ball with $D_\nu=\nu\varphi_{-1}$ or $D_\nu=\nu\varphi_{-4}$, and in Euclidean space with $D_\nu=\nu|u-v|^2$ and the Gaussian prior.
	
	\paragraph{Balanced configurations.}
	The ranking term depends only on pairwise diastases, so it is invariant under isometries of the ambient geometry. Only the prior fixes where the configuration sits. We call a configuration $z_1,\dots,z_N$ \emph{balanced} (or centred) if its holomorphic barycenter, the minimizer of $a\mapsto\sum_i\varphi(z_i,a)$, is the origin. Existence and uniqueness follow from the proof of Theorem~\ref{thm:balance}(i). In the real ball the barycenter is defined using $\varphi_{-4}$, irrespective of whether the ranking loss uses $\varphi_{-1}$ or $\varphi_{-4}$. In Euclidean space it is the arithmetic mean.
	
	\begin{theorem}[Minimizers are balanced]\label{thm:balance}
		Let $s_0>0$, and let $\mathcal{L}$ be the loss above in the Bergman ball $\D^m$, in the real ball $\mathbb{B}^n$ with $\varphi_{-1}$ or $\varphi_{-4}$ in the ranking term and the stated boundary prior, or in $\mathbb{R}^n$ with the Gaussian prior.
		\begin{itemize}
			\item[(i)] A configuration is balanced if and only if $\sum_i z_i=0$ (with $z_i$ denoting the corresponding real coordinates in the real and Euclidean cases), i.e.\ its Euclidean barycenter is the origin.
			\item[(ii)] The loss $\mathcal{L}$ attains its minimum, and every critical point of $\mathcal{L}$, in particular every minimizer, is balanced.
			\item[(iii)] Every configuration has a balanced image under an isometry, and this image is unique up to the stabilizer of the origin (the unitary group $U(m)$ in the Bergman ball and the orthogonal group $O(n)$ in the real and Euclidean cases). Moving a configuration to its balanced image leaves the ranking term unchanged and strictly decreases $\mathcal{L}$ unless the configuration is already balanced.
		\end{itemize}
	\end{theorem}
	
	\begin{proof}
		\noindent\emph{(i)} In the Bergman ball consider
		\[
		F(a)=\sum_i\varphi(z_i,a),\qquad
		\varphi(z,a)=-\log\bigl(1-|m_a(z)|^2\bigr)=2\log\cosh d_B(z,a).
		\]
		The function $F$ is strictly geodesically convex: on negatively curved hyperbolic space, distance to a fixed point is geodesically convex, and $\log\cosh$ is strictly convex and increasing on $[0,\infty)$. Moreover, $F$ tends to infinity as $a$ approaches the boundary, so it has a unique minimizer, characterized by its vanishing gradient. By Eq.~\eqref{eq:gradphi} and $m_0(z)=-z$,
		\[
		\operatorname{grad}F(0)=2\sum_i m_0(z_i)=-2\sum_i z_i.
		\]
		In the real ball, the same argument applies to $F(a)=\sum_i\varphi_{-4}(z_i,a)$. Its Euclidean-coordinate differential at the origin is $-2\sum_i z_i$. The corresponding Riemannian gradient is obtained by applying the inverse metric, and therefore differs by a constant factor between the curvature-$-1$ and curvature-$-4$ normalizations. In either normalization it vanishes exactly when $\sum_i z_i=0$. In Euclidean space the minimizer of $\sum_i|z_i-a|^2$ is the arithmetic mean. Thus the balanced condition is equivalent to $\sum_i z_i=0$ in all three geometries.
		
		\smallskip
		\noindent\emph{(ii)} Every ranking contribution is $-\log P(v\mid u)\ge0$. The boundary prior with $s_0>0$ tends to infinity if any point approaches the boundary of a hyperbolic ball, and the Gaussian prior is coercive in Euclidean space. Thus the loss attains a global minimum. Let $g_a$ be an isometric involution exchanging $a$ and $0$. The ranking term, denoted by $\mathcal{R}$, is invariant under a common isometry of all nodes, while the prior is $s_0\sum_i\varphi(z_i,0)$ in the Bergman ball and $s_0\sum_i\varphi_{-4}(z_i,0)$ in the real ball. Hence, with $\varphi_0=\varphi$ in the complex case and $\varphi_0=\varphi_{-4}$ in the real case,
		\[
		\mathcal{L}\bigl(g_a(z_1),\dots,g_a(z_N)\bigr)
		=\mathcal{R}(z_1,\dots,z_N)+s_0\sum_i\varphi_0(z_i,a).
		\]
		If the original configuration is a critical point of $\mathcal{L}$, then its isometric image under $g_0$ is also critical, since $g_0$ fixes the origin and preserves the prior. The derivative of the displayed expression at $a=0$ must therefore vanish, implying $\sum_i z_i=0$ by part (i). In Euclidean space the same conclusion follows by varying the configuration under a common translation.
		
		\smallskip
		\noindent\emph{(iii)} Let $b$ denote the unique minimizer of $a\mapsto\sum_i\varphi_0(z_i,a)$ (or the arithmetic mean in Euclidean space). Applying $g_b$, or translating by the negative mean in Euclidean space, produces a balanced configuration and leaves the ranking term unchanged. Strict convexity makes the prior strictly smaller unless the original configuration is already balanced. Any two balanced images in the same isometry orbit differ by an isometry fixing the origin, giving the stated uniqueness up to $U(m)$ or $O(n)$.
	\end{proof}
	
	The theorem establishes a unique \emph{balanced representative within each isometry orbit}, up to an isometry fixing the origin. It does not assert that the network determines a unique embedding globally: unrelated local or global minimizers may exist. A converged interior critical point is balanced in exact arithmetic, but finite optimization runs need not reach this condition. In all our runs the final numerical configurations were measurably unbalanced, and with the diastasis, BFD and Born losses recentring lowered the loss every time (Section~\ref{sec:results}). We therefore recentre learned embeddings at the end, by applying isometries until $\sum_i z_i=0$ to numerical precision. This does not change reconstruction or link-prediction scores based solely on pairwise diastases, but it can change quantities measured from the origin, such as hyperbolic radii.
	
	\paragraph{Dynamics and optimization.}
	The node positions are the parameters, and the embedding swarm follows a Riemannian gradient flow, discretized by an explicit Euler-type update using the inverse metric in each geometry. In the notation of Section~\ref{sec:geom}, the continuous-time equation is
	\begin{equation}\label{eq:embedding-flow}
		\dot z_i=-\operatorname{grad}_{z_i}\mathcal{L},
	\end{equation}
	with an equivalent coordinate implementation obtained by metric-preconditioning the ordinary derivatives. Each particle's displacement is capped at $0.05$ in hyperbolic (Riemannian) length and annealed geometrically to $0.005$ over the last $40\%$ of $2000$ full-batch steps. Points are projected back into the ball if necessary. The step size $\eta$ is chosen separately for every geometry and loss from $\{0.01,0.03,0.1\}$, using the lowest final training loss on seed $0$. Seeds $1$ and $2$ are run with the selected value. No evaluation metric is used for this choice. Initial positions are Gaussian with standard deviation $0.01$, and the final configuration is recentred (Theorem~\ref{thm:balance}). Gradients are computed by automatic differentiation in double precision.
	
	For comparison, we also fit Bernoulli models with the Berezin--Fermi--Dirac (BFD) link $\operatorname{logit}p=\beta(\tau-\varphi)$, where $\beta$ and $\tau$ are learned, and with the Born link $p=k^\nu$, as well as the distance-based ranking loss of Nickel and Kiela (NK). The link functions and their statistical interpretations are derived in Appendix~\ref{app:links}. The same optimization budget and selection procedure are used across these comparisons, although each loss defines a different statistical objective.
	
	\paragraph{The Berezin kernel and the link functions.}
	The three diastasis-based links use the same basic overlap function $k=e^{-\varphi}$, with exponents determined by the model. In the Bergman ball, $k^\nu=e^{-D_\nu}=|\ip{e_z}{e_w}|^2$ is the coherent-state transition probability. The Born link uses $k^\nu$ directly as an edge probability. The BFD link, obtained from a maximum-entropy random-graph model with prescribed expected edge count and energy, applies a saturating Fermi--Dirac function to $k^\beta$:
	\[
	p=\frac{k^\beta}{k^\beta+e^{-\beta\tau}}.
	\]
	The diastasis ranking loss, by contrast, normalizes $k^\nu$ over each candidate set using a softmax. The ranking links thus model conditional neighbour choices, whereas the Bernoulli links model independently sampled edges and non-edges. The analogous distance-based expressions are used in the real hyperbolic and Euclidean control geometries.
	
	\section{Community-detection swarms}\label{sec:community-framework}
	
	We now use the same automorphisms and diastasis to define two swarms for community detection, one driven by the adjacency matrix and the other by a learned embedding. We also identify the potentials underlying their continuous-time dynamics, distinguishing those gradient flows from the additional normalization used in one of the numerical algorithms.
	
	\subsection{Equivariant attention and community readout}\label{sec:cd}
	
	\paragraph{M\"obius attention.}
	The community-detection swarms are Bergman swarms. For nonnegative row-normalized weights $a_{ij}$, they use the following update, equivariant under the holomorphic automorphism group $\operatorname{Aut}(\D^m)$:
	\begin{equation}\label{eq:attn}
		z_i\leftarrow m_{z_i}(\eta M_i),\qquad
		M_i=\sum_j a_{ij}\,m_{z_i}(z_j),\qquad
		\sum_j a_{ij}=1.
	\end{equation}
	The construction has three steps. The automorphism $m_{z_i}$ moves particle $i$ to the origin and carries particle $j$ to $m_{z_i}(z_j)$, the position of $z_j$ as seen from $z_i$. These positions are averaged linearly with attention weights $a_{ij}$ in the chart centred at particle $i$. A step of size $\eta$ is taken towards this average and mapped back by $m_{z_i}$. As in self-attention~\citep{geshkovski2023}, the weights can be obtained from a softmax of pairwise scores, $a_{ij}=e^{\sigma_{ij}}/\sum_l e^{\sigma_{il}}$, possibly with a mask. When the scores depend only on pairwise distances, the update is $\operatorname{Aut}(\D^m)$-equivariant: an automorphism acts on each centred chart by a unitary transformation, which commutes with the weighted average. To first order in $\eta$, Eq.~\eqref{eq:attn} gives the continuous-time vector field
	\begin{equation}\label{eq:attention-flow}
		\dot z_i=-(s_i^2P_{z_i}+s_iQ_{z_i})M_i,
	\end{equation}
	where $s_i=(1-|z_i|^2)^{1/2}$. It is the Bergman-ball analogue of the attention dynamics studied in \citet{geshkovski2023}.
	
	\paragraph{Relation with the holomorphic barycenter.}
	By Eq.~\eqref{eq:gradphi}, if the attention weights are held fixed while differentiating with respect to $z_i$, the vector field in Eq.~\eqref{eq:attention-flow} can be written as
	\begin{equation}\label{eq:towardsbary}
		\dot z_i=-\frac12\operatorname{grad}_{z_i}\sum_j a_{ij}\,\varphi(z_i,z_j).
	\end{equation}
	For fixed weights and fixed neighbouring positions, particle $i$ thus descends the weighted diastasis to the other particles. The minimizer of $a\mapsto\sum_j a_{ij}\varphi(a,z_j)$ is the weighted holomorphic barycenter of $\{z_j\}$. It is unique because $\varphi(\cdot,\xi)=2\log\cosh d_B(\cdot,\xi)$ is strictly geodesically convex, and by Eq.~\eqref{eq:gradphi} it satisfies $\sum_j a_{ij}m_a(z_j)=0$. Consequently, $M_i$ is the M\"obius analogue of a displacement towards this barycenter, and $M_i=0$ precisely when $z_i$ is the weighted barycenter. In the interpretation of Appendix~\ref{app:quantum}, this is the maximum-likelihood coherent state of the weighted ensemble seen by particle $i$. Because the weights and the other particle positions generally change with the configuration, the full swarm is not merely a collection of independent barycenter optimizations. Its global gradient structure is established below.
	
	\paragraph{The two swarms.}
	\begin{itemize}
		\item[(a)] \emph{Network softmax, random start.}
		Initial positions are drawn from the centred distribution $\mathrm{HolNat}_m(0,6)$ of Section~\ref{sec:geom}. The couplings are $a_{ij}=A_{ij}/\deg i$, namely uniform masked attention over the neighbours of each node, equivalently a softmax with scores $\log A_{ij}$ on the allowed entries. The step size is $\eta=0.5$. Without additional normalization, the swarm contracts towards consensus (Proposition~\ref{prop:flows}(iii)). We therefore apply \emph{M\"obius LayerNorm} after every step: the configuration is recentred at its holomorphic barycenter by an isometry and then dilated geodesically about the origin until the median hyperbolic radius equals $\operatorname{artanh}0.5$. The dilation is not an isometry and is not part of the fixed-potential gradient flow described below. We run $300$ steps with LayerNorm ($400$ without it), from three random starts in $\D^1$ and $\D^2$. Readout uses $2$-means on the directions $z_i/|z_i|$ after recentring.
		\item[(b)] \emph{Diastasis softmax, learned start.}
		Initial positions come from a learned embedding. Self-weights are excluded, and for $j\ne i$ the couplings are $a_{ij}\propto e^{-\beta D_\nu(z_i,z_j)}=k(z_i,z_j)^{\beta\nu}$, i.e.\ a softmax with scores $-\beta D_\nu$. We set $\beta=c/\operatorname{median}D_\nu$, with the median taken over distinct node pairs in the initial embedding, and use $\eta=0.1$. From the first two learned embeddings (seeds $0$ and $1$) in $\D^1$, $\D^2$ and $\D^5$, we run $500$ steps with checkpoints every $2$ steps. Readout uses the clusters generated by the dynamics themselves: single-linkage groups with $d_B<0.05$.
	\end{itemize}
	
	\paragraph{Label-free stopping rule for (b).}
	A cluster is \emph{big} if it contains at least $2\%$ of the nodes. Among checkpoints where at least two big clusters together cover at least $80\%$ of the nodes, we select the longest consecutive interval with a constant number of big clusters and read out its middle checkpoint. We also report the best adjusted Rand index (ARI) obtained in hindsight, labelled ``oracle'', but do not use it for the label-free selection.
	
	\paragraph{Baselines.}
	We compare with Louvain~\citep{blondel2008}, spectral clustering of the normalized adjacency, and regularized spectral clustering (Qin--Rohe~\citeyear{qin2013}, with $\tau$ ranging from a quarter to four times the mean degree and row-normalized eigenvectors), all applied directly to the graph. We also use $2$-means on the directions of the static learned embedding, measured in the frame centred at its barycenter.
	
	\subsection{Gradient-flow structure}\label{sec:gradflows}
	
	The continuous-time vector fields underlying both community-detection swarms admit gradient formulations, with a configuration-dependent metric in the softmax case. We first compute the gradient of the purity potential.
	
	\begin{proposition}\label{prop:grad}
		Let $\nu>0$ and define
		\[
		E_\nu=\sum_{i,j}k(z_i,z_j)^\nu
		=\sum_{i,j}e^{-D_\nu(z_i,z_j)}
		\]
		on $(\D^m)^N$. Its Riemannian gradient with respect to $z_i$ is
		\begin{equation}\label{eq:grad-purity}
			\operatorname{grad}_{z_i}E_\nu
			=-4\nu\,(s_i^2P_{z_i}+s_iQ_{z_i})
			\sum_j k(z_i,z_j)^\nu\,m_{z_i}(z_j).
		\end{equation}
	\end{proposition}
	\begin{proof}
		Write $\varphi(a,\xi)=-\log(1-|a|^2)-\log(1-|\xi|^2)+\log(1-\ip{a}{\xi})+\log(1-\ip{\xi}{a})$. The third term is holomorphic in $a$, and the fourth is antiholomorphic. Hence
		\[
		\partial_{\bar a}\varphi(a,\xi)=\frac{a}{1-|a|^2}-\frac{\xi}{1-\ip{\xi}{a}}
		=(s_a^{-2}P_a+s_a^{-1}Q_a)\,m_a(\xi).
		\]
		The second equality follows from Eq.~\eqref{eq:mobius-automorphism} by comparing the components along $a$ and orthogonal to $a$, using $P_a\xi=\ip{\xi}{a}a/|a|^2$ and $|a|^2+s_a^2=1$. Thus $\partial_{\bar z_i}k_{ij}^\nu=-\nu k_{ij}^\nu(s_i^{-2}P_{z_i}+s_i^{-1}Q_{z_i})m_{z_i}(z_j)$. Each off-diagonal pair appears twice in $E_\nu$; the diagonal terms are constant. Using $\operatorname{grad}=2H^{-1}\partial_{\bar z}$ and $H^{-1}=s_i^4P_{z_i}+s_i^2Q_{z_i}$ gives Eq.~\eqref{eq:grad-purity}. The same differential identity yields Eq.~\eqref{eq:gradphi}.
	\end{proof}
	
	A finite-difference check gave relative errors below $10^{-5}$ for $m=1,\ldots,5$. As explained in Appendix~\ref{app:quantum}, $E_\nu=N^2\operatorname{Tr}(\rho_\nu^2)$, where $\rho_\nu=N^{-1}\sum_i|e_{z_i}^{(\nu)}\rangle\langle e_{z_i}^{(\nu)}|$ is the density operator of the empirical coherent-state ensemble in $H_\nu$. The factor $s_i^2P_{z_i}+s_iQ_{z_i}$ is anisotropic for $m\ge2$, unlike the conformal factor $1-|z_i|^2$ in the disc.
	
	\begin{proposition}[Gradient-flow structure of the swarms]\label{prop:flows}
		Consider the vector fields obtained as the first-order continuous-time limits of the M\"obius-attention construction. In part (i), the row-normalization requirement in Eq.~\eqref{eq:attn} is dropped to define an auxiliary unnormalized vector field.
		\begin{itemize}
			\item[(i)] \emph{Unnormalized attention.}
			With weights $a_{ij}=k(z_i,z_j)^\nu$, the vector field is
			\[
			\dot z_i=\frac{1}{4\nu}\operatorname{grad}_{z_i}E_\nu.
			\]
			Up to a constant rescaling of time, this is the gradient ascent flow of the purity potential $E_\nu$ for the product Bergman metric.
			\item[(ii)] \emph{Swarm (b).}
			With softmax weights $a_{ij}=k_{ij}^{\beta\nu}/Z_i$ for $j\ne i$, where $Z_i=\sum_{l\ne i}k_{il}^{\beta\nu}$, define $E_{\beta\nu}=\sum_{i\ne j}e^{-\beta D_\nu(z_i,z_j)}$. Then
			\begin{equation}\label{eq:softmax-purity-flow}
				\dot z_i=\frac{1}{4\beta\nu\,Z_i}\operatorname{grad}_{z_i}E_{\beta\nu}.
			\end{equation}
			This is the gradient ascent flow of $E_{\beta\nu}$ for the configuration-dependent metric $G=\bigoplus_i4\beta\nu Z_i\,g_B$ on $(\D^m)^N$. If $\rho_{\beta\nu}$ denotes the empirical coherent-state density operator in $H_{\beta\nu}$, then
			\[
			E_{\beta\nu}=N^2\operatorname{Tr}(\rho_{\beta\nu}^2)-N,
			\]
			since the $N$ diagonal terms have been excluded. Thus $E_{\beta\nu}$ is an affine rescaling of the purity, and both quantities are non-decreasing along the continuous-time flow. Its stationary points are precisely the critical points of $E_{\beta\nu}$.
			\item[(iii)] \emph{Swarm (a), without M\"obius LayerNorm.}
			For a symmetric adjacency matrix $A$ and $a_{ij}=A_{ij}/\deg i$ (assuming positive degrees), the vector field is
			\begin{equation}\label{eq:network-diastasis-flow}
				\dot z_i=-\frac1{\deg i}\operatorname{grad}_{z_i}V,
				\qquad
				V=\frac14\sum_{i,j}A_{ij}\,\varphi(z_i,z_j)
				=\frac1{4\nu}\sum_{i,j}A_{ij}D_\nu(z_i,z_j).
			\end{equation}
			It is the gradient descent flow of the network diastasis energy $V$ for the degree-weighted metric $\bigoplus_i\deg i\,g_B$. Since $V\ge0$, with equality exactly when adjacent nodes coincide, its global minimizers on a connected graph are the consensus configurations.
		\end{itemize}
	\end{proposition}
	\begin{proof}
		\noindent\emph{(i)} Substitute $a_{ij}=k_{ij}^\nu$ into Eq.~\eqref{eq:attention-flow} and compare the resulting vector field with Proposition~\ref{prop:grad}.
		
		\smallskip
		\noindent\emph{(ii)} The self-term contributes nothing because $m_{z_i}(z_i)=0$. By symmetry of $k$,
		\[
		\operatorname{grad}_{z_i}E_{\beta\nu}
		=-4\beta\nu(s_i^2P_{z_i}+s_iQ_{z_i})
		\sum_{j\ne i}k_{ij}^{\beta\nu}m_{z_i}(z_j),
		\]
		and division by $4\beta\nu Z_i$ gives Eq.~\eqref{eq:softmax-purity-flow}. A vector field $\dot z_i=c_i\operatorname{grad}_{z_i}E$, with $c_i>0$, is the gradient flow of $E$ for the metric $\bigoplus_i c_i^{-1}g_B$, and satisfies $\dot E=\sum_i c_i|\operatorname{grad}_{z_i}E|_{g_B}^2\ge0$.
		
		\smallskip
		\noindent\emph{(iii)} By Eq.~\eqref{eq:towardsbary}, $\dot z_i=-(2\deg i)^{-1}\sum_jA_{ij}\operatorname{grad}_{z_i}\varphi(z_i,z_j)$, whereas symmetry of $A$ gives $\operatorname{grad}_{z_i}V=\frac12\sum_jA_{ij}\operatorname{grad}_{z_i}\varphi(z_i,z_j)$. Hence Eq.~\eqref{eq:network-diastasis-flow} follows.
	\end{proof}
	
	Thus, before discretization, swarm (b) increases the purity of its coherent-state ensemble, while swarm (a) without normalization descends a network diastasis energy whose global minimizers are consensus states. This explains the observed contraction of (a) and the need for M\"obius LayerNorm to preserve a nontrivial representation. The recentring operation is an isometry, but the subsequent geodesic dilation is not. Accordingly, the full LayerNorm algorithm is not asserted to be a gradient flow of $V$. The discrete update in Eq.~\eqref{eq:attn} is a M\"obius--Euler step of the corresponding vector field. Monotonicity for the continuous-time flows does not automatically hold for arbitrary discrete step sizes. In a simulation with $N=30$ particles in $\D^2$, $E_{\beta\nu}$ increased and $V$ decreased monotonically under their respective discrete updates without LayerNorm, with $\eta=0.05$.
	
	\paragraph{When a swarm is not a gradient flow.}
	The gradient structure above relies on symmetric real pairwise couplings. For the two symmetric constructions studied here, row normalization, as in $a_{ij}=A_{ij}/\deg i$ or the softmax weights of swarm (b), can be incorporated into a positive (possibly configuration-dependent) metric, as Proposition~\ref{prop:flows} shows. This need not hold for general directed couplings that cannot be written as $a_{ij}=c_i s_{ij}$ with $s_{ij}=s_{ji}$, nor for complex couplings in which the vector field is multiplied by a phase:
	\[
	\dot z_i=-e^{i\alpha}(s_i^2P_{z_i}+s_iQ_{z_i})M_i.
	\]
	Such dynamics remain equivariant but need not be gradient flows for any Riemannian metric. For example, consider two particles in the disc, coupled only to each other, with $\alpha=\pi/2$ and initial positions $z_1=r$, $z_2=-r$, where $0<r<1$. The positions rotate together at constant radius, with $\dot z_i=-i\omega z_i$ and $\omega=2(1-r^2)/(1+r^2)$, so the solution is a non-constant periodic orbit. Along a genuine gradient flow the potential is strictly monotone away from equilibria, ruling out such orbits. Directed and complex couplings are therefore a motivation for the broader equivariant-swarm formulation, although we do not investigate them experimentally here.
	
	\section{Temporal swarms}\label{sec:temporal-framework}
	
	A temporal network is represented by a sequence of adjacency matrices $A_1,\dots,A_T$ on a common node set. The temporal constructions use the embedding swarm of Section~\ref{sec:embedding-framework} in the Bergman ball, with $\nu=m+1$ and a fixed step size $\eta=0.03$. As in the static embedding experiments, the displacement cap is annealed over the last $40\%$ of the steps of each run. We consider $\D^1$ (the Poincar\'e disc, two real dimensions), $\D^2$ (four real dimensions) and $\D^3$ (six real dimensions). All methods begin with the same full fit of $2000$ steps on the initial snapshot $A_1$.
	
	\paragraph{Refit with alignment.}
	As a reference method, each subsequent snapshot is fitted independently from a fresh random start, using $2000$ steps. To compare the resulting positions over time, the new configuration is aligned to the previous estimate by an isometry. Both configurations are first recentred, and the best-matching unitary transformation, optionally composed with complex conjugation, is obtained by singular value decomposition (SVD). Unitary transformations are holomorphic isometries. Complex conjugation additionally allows an antiholomorphic isometry. Without this alignment, independently fitted configurations generally have unrelated coordinate frames, even when their pairwise geometric relationships are similar.
	
	\paragraph{Warm start.}
	Instead of refitting every snapshot, the swarm can continue from its previous configuration and perform only $S$ optimization steps on the new adjacency matrix, with $S\in\{5,\dots,300\}$. The previous positions are thereby retained as the initial state for the next window. For the real contact network, only nodes active in a window are moved. A node observed for the first time is initialized at the mean position of its previously observed neighbours. This is a rule for initializing newly observed nodes within the common node set, rather than an experiment on a growing network.
	
	\paragraph{The step count as a memory length.}
	The number $S$ of warm-start steps controls the extent to which the positions respond to the current snapshot. Heuristically, in a local coordinate approximation, gradient descent initialized at $z(t-1)$ and stopped after $S$ steps resembles minimization of
	\[
	\mathcal{L}_t(z)+\frac{1}{2\eta S}\|z-z(t-1)\|^2.
	\]
	This is an interpretation of early stopping, not an exact identity for the nonlinear Riemannian dynamics. Small $S$ preserves more of the preceding configuration, whereas large $S$ approaches a fit to the current snapshot and reduces positional memory. We also consider an explicit geometric \emph{temporal prior}, added to the embedding loss:
	\begin{equation}\label{eq:temporal-prior}
		\mathcal{R}_{\mathrm{temp}}(z(t),z(t-1))
		=\gamma\sum_i D_\nu\bigl(z_i(t),z_i(t-1)\bigr).
	\end{equation}
	Unlike the Euclidean quadratic heuristic, this prior is expressed directly in terms of the diastasis of the ambient geometry.
	
	\paragraph{Plastic couplings.}
	An alternative is to store temporal information in the interactions rather than only in the particle positions. Each pair is assigned a coupling $S_{uv}\in[0,1]$, and, for fixed couplings, the positions are updated using the soft-coupling ranking loss
	\begin{equation}\label{eq:soft}
		\begin{split}
			\mathcal L_S(z)={}&\sum_{u,v}S_{uv}\Bigl[D_\nu(u,v)+\log\Bigl(e^{-D_\nu(u,v)}+\sum_w(1-S_{uw})\,e^{-D_\nu(u,w)}\Bigr)\Bigr]\\
			&-s_0\sum_i\log(1-|z_i|^2).
		\end{split}
	\end{equation}
	For binary couplings $S=A$, this reduces to the loss in Eq.~\eqref{eq:loss}, with the same convention for ordered edges and candidate sets. The equivalence was also checked numerically to machine precision. Once per window, the couplings of pairs whose two nodes are active are updated, after which the swarm performs $100$ steps on all nodes observed up to that time.
	
	For the coupling updates, we use the calibrated geometric overlap score $p_{uv}=c\,e^{-D_\nu(u,v)}$, where $c$ is chosen so that the mean score over active pairs equals the contact density of the window. The three update rules, applied to the eligible pairs, are
	\begin{itemize}
		\item \emph{Data-Hebbian:} $S\leftarrow(1-\varepsilon)S+\varepsilon A$. Observed contacts reinforce couplings, while their absence weakens them. The characteristic memory scale is approximately $1/\varepsilon$ windows.
		\item \emph{Geometric Hebbian:} $S\leftarrow(1-\varepsilon)S+\varepsilon(A+\eta_g p)/(1+\eta_g)$, with $\eta_g=0.5$. This rule also reinforces pairs to which the current embedding assigns a high overlap score.
		\item \emph{Hebbian/anti-Hebbian (delta):} $S\leftarrow\operatorname{clip}(S+\varepsilon(A-p),0,1)$. Contacts that are under-predicted by the geometric score strengthen the coupling, whereas over-predicted contacts weaken it.
	\end{itemize}
	The parameter $\varepsilon$ controls how rapidly the couplings respond to new observations. In the delta rule, clipping keeps the updated couplings in $[0,1]$.
	
	\paragraph{Connection with Bernoulli likelihoods.}
	The residual form $A-p$ is closely related to the score of a Bernoulli latent-space model.
	\begin{proposition}[Bernoulli score residual]\label{prop:delta-residual}
		Let the edges be conditionally independent with $A_{uv}\sim\operatorname{Bernoulli}(q_{uv})$, where $q_{uv}=\sigma(\theta_{uv})$ and $\theta_{uv}=\beta\bigl(\tau-\varphi(z_u,z_v)\bigr)$. Then the gradient of their log-likelihood with respect to the latent positions is
		\begin{equation}\label{eq:bernoulli-score}
			\nabla_z\log L
			=-\beta\sum_{u<v}(A_{uv}-q_{uv})\,\nabla_z\varphi(z_u,z_v).
		\end{equation}
	\end{proposition}
	\begin{proof}
		For a single pair, the Bernoulli log-likelihood is $\ell_{uv}=A_{uv}\log q_{uv}+(1-A_{uv})\log(1-q_{uv})$. Since $q_{uv}=\sigma(\theta_{uv})$,
		\[
		\frac{\partial\ell_{uv}}{\partial\theta_{uv}}=A_{uv}-q_{uv},
		\qquad
		\nabla_z\theta_{uv}=-\beta\nabla_z\varphi(z_u,z_v).
		\]
		Summing the products of these derivatives over unordered pairs proves Eq.~\eqref{eq:bernoulli-score}.
	\end{proof}
	Thus, in a logistic Bernoulli model, the prediction residual $A-q$ is the coefficient in the position gradient. Our delta update uses the analogous residual $A-p$ to adapt the \emph{couplings} over time, with $p=c\,e^{-D_\nu}$ rather than $q=\sigma(\theta)$. It is therefore a prediction-error-driven plasticity rule motivated by online latent-space learning, but it is not literally a gradient step of the displayed Bernoulli likelihood with respect to the coupling variables.
	
	\paragraph{New nodes.}
	For a genuinely growing network, a newly arriving node with a small number of observed links could be inserted by solving locally for its coordinates while keeping the existing swarm fixed, followed by M\"obius recentring. The recentring is an isometry and therefore preserves pairwise distances. We do not evaluate node arrival in the present experiments.
	
	\section{Experimental design and evaluation}\label{sec:experimental-design}
	
	Table~\ref{tab:datasets} lists the networks. Results are compared only within each network and protocol. Detailed numerical grids and additional temporal results are in the Supplementary Material.
	
	\begin{table}[!htbp]
		\centering
		\small
		\caption{Networks and experimental settings. The temporal synthetic graph has a fixed vertex set; the high-school contacts are aggregated into time windows.}
		\label{tab:datasets}
		
		\setlength{\tabcolsep}{5pt}
		\renewcommand{\arraystretch}{1.25}
		
		\begin{tabular*}{\textwidth}{@{\extracolsep\fill}>{\raggedright\arraybackslash}p{0.27\textwidth}>{\raggedright\arraybackslash}p{0.25\textwidth}>{\raggedright\arraybackslash}p{0.40\textwidth}@{}}
			\toprule
			\textbf{Benchmark} & \textbf{Size} & \textbf{Primary tasks} \\
			\midrule
			WordNet mammals
			& 1170 nodes, 6448 edges
			& Static hierarchy reconstruction and geometry/loss comparisons \\
			PolBlogs (connected component)
			& 1222 nodes, 16714 edges
			& Static reconstruction, link prediction, and political community recovery \\
			Disease
			& 1044 nodes (tree)
			& Comparison of geometries \\
			AS-733 (Internet)
			& 2000 autonomous systems
			& Comparison of geometries \\
			Email-Eu-core
			& 986 people
			& Comparison of geometries \\
			Drifting synthetic graph
			& 400 nodes, 30 snapshots after initial fit
			& Distance recovery, community and migration tracking, new-edge prediction \\
			SocioPatterns High School 2013
			& 327 students, 188,508 contact records
			& Hourly/daily community tracking and next-window link prediction \\
			\bottomrule
		\end{tabular*}
	\end{table}
	
	\subsection{Static networks}\label{sec:static-protocol}
	\paragraph{Data.} The transitive closure of the mammal subtree in NLTK's WordNet~3.0~\citep{miller1995} has $1170$ nodes and $6448$ edges. (Nickel and Kiela report $1180$ nodes for their version of the subtree.) We use the largest connected component of the Adamic--Glance network~\citep{adamic2005}, symmetrized: $1222$ blogs, $16714$ edges, $586$ liberal and $636$ conservative. For the comparison of geometries (Section~\ref{sec:geomcomp}) we add four networks: the Disease network of \citet{chami2019}, a tree; the Internet at the level of autonomous systems (AS-733~\citep{leskovec2005}), restricted to the $2000$ most connected systems; 
	the Email-Eu-core temporal e-mail
	network~\citep{paranjape2017}, whose directed
	sender--recipient interactions are symmetrized
	by treating each unordered pair as connected
	whenever at least one e-mail was sent in either
	direction ($986$ nodes and $16{,}064$ distinct
	undirected edges in the whole-period aggregate);
	and the high-school contact network of Section~\ref{sec:highschool-design}, aggregated over the whole week. For each network we report the mean Gromov $\delta$~\citep{gromov1987} of the shortest-path metric, estimated from $500{,}000$ random quadruples of nodes; smaller values mean that the network is closer to a tree. As a measure of hubs we report the Gini coefficient of the degrees of the same graph~\citep{kunegis2012}.
	
	\paragraph{Evaluation.} Reconstruction mean rank and mean average precision (MAP) as in \citet{nickel2017}; link-prediction AUC with $15\%$ of edges held out against equally many non-edges; the Spearman correlation of the hyperbolic radius with degree, in the balanced configuration.
	
	\subsection{Drifting synthetic networks}\label{sec:synth-design}
	\paragraph{Ground truth.} A drifting hyperbolic random graph~\citep{krioukov2010} in the hyperbolic plane: $N=400$ nodes, $T=30$ snapshots after the initial one; power-law radial density ($\alpha=0.75$), three angular communities (von Mises spread), Fermi--Dirac links ($T_{\rm FD}=0.3$, mean degree $12$) with quenched link thresholds $u_{ij}$ (an edge exists while $p_{ij}(t)>u_{ij}$; $0.05\%$ of thresholds redrawn per snapshot). In every snapshot each node drifts isotropically by a hyperbolic length $\varepsilon$ (default $0.05$; about $6.8\%$ of edges change per snapshot), and $0.5\%$ of the nodes start migrating to another community over $5$ snapshots.
	\paragraph{Methods.} Warm start with $S\in\{20,100,300\}$ steps per snapshot (optionally with the temporal prior), and refit ($2000$ steps) with and without alignment, in $\D^1$, $\D^2$, $\D^3$ (the truth is two-dimensional).
	\paragraph{Metrics} (averaged over snapshots, mean $\pm$ s.d.\ over seeds). MAP of reconstructing the true graph $G_t$; distance recovery (Spearman correlation between true and estimated pairwise distances, isometry invariant); community ARI (angular $3$-means); AUC of predicting edges that appear at $t+1$; migrant AUC (nodes whose community changed in the last $5$ snapshots, scored by their angular displacement in the method's own frame); per-node distance recovery for migrants and for other nodes.
	\paragraph{Stages.} A: replication over dimension ($5$ seeds). B2: observation noise ($10\%$ or $30\%$ of true edges dropped and replaced by spurious ones in every snapshot; scored against the truth) with the temporal prior $\gamma\in\{0,0.1,0.3,1\}$. C: drift speed $\varepsilon\in\{0.025,0.05,0.1,0.2\}$. D: the disc without migrations. Stages B2--D: $3$ seeds. (A stage B with link-threshold refreshes added almost no noise and is omitted.) Full tables are in Supplementary Section~S7.
	
	\subsection{High-school contact network}\label{sec:highschool-design}
	
	Face-to-face contacts recorded by wearable sensors among $327$
	students of $9$ classes (three in biology, three in
	mathematics--physics, two in physics--chemistry and one in
	engineering studies) of a high school in Marseille,
	2--6 December 2013~\citep{mastrandrea2015}:
	$188{,}508$ contact records of $20$\,s between $5{,}818$ pairs. We aggregate records into $41$ hourly windows within school hours (on average $227$ active students and $499$ contact pairs per window) and, as a robustness check, into $5$ daily windows; an edge is at least one record in the window.
	
	Metrics, over the active students of each window and averaged over windows: class ARI (angular $9$-means) and field ARI ($3$-means); AUC of predicting the next window's contacts among students active in both windows, for all pairs and for pairs not in contact in the current window (``new pairs''); mean hyperbolic displacement between consecutive windows. Baselines: Louvain~\citep{blondel2008} on each window; contact in the current window, the cumulative contact history, and Adamic--Adar for link prediction. Three seeds per setting. An embedding of the whole week's aggregated graph serves as a reference for the class structure (it uses future data).
	
	\section{Experimental results}\label{sec:results}
	
	We first examine fixed networks, including the geometric meaning of their embeddings and the community dynamics. The subsequent subsections examine temporally evolving networks and matched baselines.
	
	\subsection{WordNet mammals: static reconstruction}
	
	Table~\ref{tab:wn} summarizes the WordNet reconstruction results for the tested geometries and losses.
	
	\begin{table}[!htbp]\centering\small
		\caption{WordNet mammals, reconstruction: mean $\pm$ standard deviation over three seeds; $\eta$ is the selected step size. NK: ranking loss with the distance; diastasis: the same loss with $D_\nu$, $\nu=n/2+1$. Bergman rows are Bergman swarms, real-ball rows Poincar\'e swarms.}\label{tab:wn}
		\begin{tabular}{llllrrr}\toprule
			Dim. & Geometry & Curv. & Loss & $\eta$ & Mean rank & MAP\\\midrule
			2 & Poincar\'e disc $\D^1$ & $-4$ & diastasis & 0.03 & 47.77{\scriptsize$\,\pm\,$7.24} & 0.240{\scriptsize$\,\pm\,$0.002}\\
			\midrule
			4 & Euclidean $\mathbb{R}^{4}$ & 0 & NK & 0.01 & 54.50{\scriptsize$\,\pm\,$1.01} & 0.221{\scriptsize$\,\pm\,$0.001}\\
			4 & Euclidean $\mathbb{R}^{4}$ & 0 & diastasis & 0.03 & 50.14{\scriptsize$\,\pm\,$0.58} & 0.226{\scriptsize$\,\pm\,$0.001}\\
			4 & Bergman $\D^{2}$ & $[-4,-1]$ & BFD & 0.1 & 9.09{\scriptsize$\,\pm\,$1.34} & 0.571{\scriptsize$\,\pm\,$0.000}\\
			4 & Bergman $\D^{2}$ & $[-4,-1]$ & Born & 0.1 & 20.76{\scriptsize$\,\pm\,$0.22} & 0.378{\scriptsize$\,\pm\,$0.000}\\
			4 & Bergman $\D^{2}$ & $[-4,-1]$ & NK & 0.1 & 9.88{\scriptsize$\,\pm\,$0.56} & 0.843{\scriptsize$\,\pm\,$0.001}\\
			4 & Bergman $\D^{2}$ & $[-4,-1]$ & diastasis & 0.1 & 4.08{\scriptsize$\,\pm\,$0.80} & 0.949{\scriptsize$\,\pm\,$0.004}\\
			4 & Real ball $\mathbb{B}^{4}$ & $-1$ & NK & 0.01 & 16.58{\scriptsize$\,\pm\,$2.93} & 0.929{\scriptsize$\,\pm\,$0.004}\\
			4 & Real ball $\mathbb{B}^{4}$ & $-4$ & diastasis & 0.03 & 10.60{\scriptsize$\,\pm\,$0.46} & 0.914{\scriptsize$\,\pm\,$0.005}\\
			4 & Real ball $\mathbb{B}^{4}$ & $-1$ & diastasis & 0.1 & 1.93{\scriptsize$\,\pm\,$0.20} & 0.968{\scriptsize$\,\pm\,$0.003}\\
			\midrule
			10 & Euclidean $\mathbb{R}^{10}$ & 0 & diastasis & 0.01 & 16.06{\scriptsize$\,\pm\,$0.01} & 0.571{\scriptsize$\,\pm\,$0.001}\\
			10 & Real ball $\mathbb{B}^{10}$ & $-1$ & NK & 0.01 & 19.28{\scriptsize$\,\pm\,$1.46} & 0.931{\scriptsize$\,\pm\,$0.001}\\
			10 & Real ball $\mathbb{B}^{10}$ & $-4$ & diastasis & 0.03 & 1.01{\scriptsize$\,\pm\,$0.00} & 0.999{\scriptsize$\,\pm\,$0.001}\\
			10 & Real ball $\mathbb{B}^{10}$ & $-1$ & diastasis & 0.1 & 1.00{\scriptsize$\,\pm\,$0.00} & 1.000{\scriptsize$\,\pm\,$0.000}\\
			10 & Bergman $\D^{5}$ & $[-4,-1]$ & diastasis & 0.1 & 1.00{\scriptsize$\,\pm\,$0.00} & 1.000{\scriptsize$\,\pm\,$0.000}\\
			\bottomrule
		\end{tabular}
	\end{table}
	
	Table~\ref{tab:wn} shows reconstruction after $2000$ steps. The diastasis loss gives the best results in every hyperbolic geometry in which we compared losses. In $\D^2$ it reaches MAP $0.949$, against $0.843$ for the distance-based loss and $0.571$ and $0.378$ for the BFD and Born links. In the real ball of curvature $-1$ it gives mean rank $1.9$ against $16.6$ for the distance-based loss. In real dimension four the best geometry is the real ball of curvature $-1$, i.e.\ the Poincar\'e swarm with the restricted Bergman diastasis (MAP $0.968$), ahead of the Bergman ball ($0.949$) and of the real ball of curvature $-4$ ($0.914$). In dimension ten all three hyperbolic geometries reconstruct the hierarchy essentially perfectly with the diastasis loss, while Euclidean space reaches MAP $0.571$. For reference, Nickel and Kiela report mean rank $1.26$ and MAP $0.927$ for the five-dimensional Poincar\'e ball on their version of this subtree~\citep{nickel2017}. Our distance-based (NK) rows use all non-neighbours as negatives and the same optimizer as the other losses, not their protocol, and their mean ranks are not comparable with the published ones.
	
	\paragraph{Balance in practice.} In all $54$ runs with the diastasis, BFD and Born losses (both networks, all geometries and seeds), the learned configuration was not balanced before recentring ($|\frac1N\sum_iz_i|$ between $0.009$ and $0.52$), and recentring lowered the loss in every run, by up to $434$, as Theorem~\ref{thm:balance}(iii) predicts. After recentring, $|\frac1N\sum_iz_i|<10^{-13}$. In the balls, the distance-based loss pushes points onto the projection radius $1-10^{-6}$, where the theorem's interior argument no longer applies and recentring loses precision. For those runs, as for all others, the scores are computed from pairwise quantities before recentring.
	
	\subsection{PolBlogs: reconstruction and link prediction}
	Table~\ref{tab:pb} reports the PolBlogs embeddings with the diastasis loss.
	
	\begin{table}[!htbp]\centering\footnotesize\setlength{\tabcolsep}{3.5pt}
		\caption{PolBlogs embedding with the diastasis loss: mean $\pm$ standard deviation over three seeds; $\eta$ is the selected step size. AUC: link prediction with $15\%$ of the edges ($2507$) held out, three random splits; on the same splits the graph heuristics give Adamic--Adar $0.915$, common neighbours $0.912$, preferential attachment $0.898$. $\rho$: Spearman correlation of the hyperbolic radius (Euclidean norm in $\mathbb{R}^n$) with degree, measured in the balanced configuration.}\label{tab:pb}
		\begin{tabular}{lllrrrrr}\toprule
			Dim. & Geometry & Curv. & $\eta$ & Mean rank & MAP & AUC & $\rho$\\\midrule
			2 & Poincar\'e disc $\D^1$ & $-4$ & 0.01 & 108.1{\scriptsize$\,\pm\,$1.2} & 0.173{\scriptsize$\,\pm\,$0.005} & -- & -0.75{\scriptsize$\,\pm\,$0.01}\\
			\midrule
			4 & Bergman $\D^{2}$ & $[-4,-1]$ & 0.1 & 76.8{\scriptsize$\,\pm\,$0.4} & 0.379{\scriptsize$\,\pm\,$0.003} & 0.926{\scriptsize$\,\pm\,$0.003} & -0.85{\scriptsize$\,\pm\,$0.00}\\
			4 & Real ball $\mathbb{B}^{4}$ & $-1$ & 0.1 & 77.9{\scriptsize$\,\pm\,$0.1} & 0.327{\scriptsize$\,\pm\,$0.001} & 0.921{\scriptsize$\,\pm\,$0.001} & -0.86{\scriptsize$\,\pm\,$0.01}\\
			4 & Euclidean $\mathbb{R}^{4}$ & 0 & 0.1 & 80.7{\scriptsize$\,\pm\,$0.2} & 0.238{\scriptsize$\,\pm\,$0.001} & 0.909{\scriptsize$\,\pm\,$0.004} & -0.83{\scriptsize$\,\pm\,$0.01}\\
			\midrule
			10 & Bergman $\D^{5}$ & $[-4,-1]$ & 0.1 & 62.2{\scriptsize$\,\pm\,$0.3} & 0.743{\scriptsize$\,\pm\,$0.003} & 0.920{\scriptsize$\,\pm\,$0.002} & -0.87{\scriptsize$\,\pm\,$0.00}\\
			10 & Real ball $\mathbb{B}^{10}$ & $-1$ & 0.03 & 59.2{\scriptsize$\,\pm\,$0.9} & 0.734{\scriptsize$\,\pm\,$0.005} & 0.924{\scriptsize$\,\pm\,$0.003} & -0.88{\scriptsize$\,\pm\,$0.00}\\
			10 & Euclidean $\mathbb{R}^{10}$ & 0 & 0.1 & 51.6{\scriptsize$\,\pm\,$0.0} & 0.605{\scriptsize$\,\pm\,$0.002} & 0.918{\scriptsize$\,\pm\,$0.002} & -0.88{\scriptsize$\,\pm\,$0.00}\\
			\bottomrule
		\end{tabular}
	\end{table}
	
	In real dimension four the Bergman ball is the best geometry for reconstruction and link prediction, with a clear margin in MAP over the real ball of curvature $-1$ ($0.379$ against $0.327$, against $0.238$ in Euclidean space). In dimension ten the Bergman ball has the highest MAP ($0.743$ against $0.734$ for the real ball), the real ball the best AUC, and Euclidean space the best mean rank. All hyperbolic embeddings exceed the best graph heuristic in link prediction, by about $0.01$ in AUC. Recentring changes the radius--degree correlation by up to $0.06$ (e.g.\ from $-0.82$ to $-0.85$ in $\D^2$), which is why we always report it for the balanced configuration.
	
	\subsection{Geometry and hierarchy across networks}\label{sec:geomcomp}
	
	Table~\ref{tab:geomcomp} compares the three geometries at equal dimension on six networks. 
	The gain of hyperbolic over Euclidean geometry is large on networks that are tree-like or have pronounced hubs, but is small on the high-school contact network.
	
	\begin{table}[!htbp]\centering\footnotesize
		\caption{Reconstruction MAP at four real dimensions with the diastasis loss (mean over three seeds) in Euclidean space $\mathbb{R}^4$, the Bergman ball $\D^2$ and the real ball $\mathbb{B}^4$ of curvature $-1$, ordered by the mean Gromov $\delta$ of the network. Gini: Gini coefficient of the degrees ($0$ when all degrees are equal, larger when the edges concentrate on a few hubs). Gain: best hyperbolic MAP minus Euclidean MAP. WordNet and PolBlogs as in Tables~\ref{tab:wn} and~\ref{tab:pb}.}\label{tab:geomcomp}
		\begin{tabular}{llrrrrrr}\toprule
			Network & Type & mean $\delta$ & Gini & $\mathbb{R}^4$ & $\D^2$ & $\mathbb{B}^4$ & Gain\\\midrule
			Disease & tree & 0.000 & 0.40 & 0.408 & \textbf{0.993} & 0.992 & $+0.59$\\
			WordNet mammals & hierarchy & 0.002 & 0.51 & 0.226 & 0.949 & \textbf{0.968} & $+0.74$\\
			AS-733 (Internet) & hubs & 0.148 & 0.59 & 0.199 & \textbf{0.621} & 0.557 & $+0.42$\\
			Email-Eu-core & hubs & 0.190 & 0.54 & 0.414 & \textbf{0.610} & 0.551 & $+0.20$\\
			PolBlogs & hubs & 0.204 & 0.62 & 0.238 & \textbf{0.379} & 0.327 & $+0.14$\\
			High school (whole week) & contact & 0.229 & 0.21 & 0.797 & 0.797 & \textbf{0.810} & $+0.01$\\
			\bottomrule
		\end{tabular}
	\end{table}
	
	On the two tree-like networks both hyperbolic balls are far better than Euclidean space and nearly equal to each other, so the real ball suffices. On the three networks with pronounced hubs the Bergman ball is better than the real ball ($0.621$ against $0.557$ on AS-733, $0.610$ against $0.551$ on Email-Eu-core, $0.379$ against $0.327$ on PolBlogs), and both are better than Euclidean space. On AS-733 the Bergman ball is also more stable across seeds (spread of MAP $0.007$, against $0.07$ for the real ball). 
	On the high-school contact network, which has comparatively low degree heterogeneity, all three geometries achieve MAP close to $0.80$, providing little evidence of a substantial
	reconstruction advantage from hyperbolic geometry under this protocol.
	The mean $\delta$ alone does not order the gains: Email-Eu-core, PolBlogs and the high school have similar $\delta$ ($0.19$--$0.23$) but very different gains, so the heterogeneity of degrees matters as well as the hierarchy: the Gini coefficient of the degrees is $0.54$ and $0.62$ for Email-Eu-core and PolBlogs and only $0.21$ for the high school. Hubs alone do not favour the Bergman ball, however: WordNet has a Gini coefficient of $0.51$, and there the real ball is slightly better.
	
	\subsection{PolBlogs: community detection}
	
	\paragraph{Comparison with baselines.} Table~\ref{tab:cd} shows that the swarms reach the accuracy of the best graph-based baseline but do not exceed it. Plain spectral clustering of the normalized adjacency fails completely (ARI $0.00$), because on this network with strongly heterogeneous degrees its leading eigenvectors localize on hubs. Regularization repairs this, and regularized spectral clustering reaches $0.80$--$0.81$. Louvain finds $8$--$11$ communities with ARI $0.76$--$0.77$ against the two political labels. Swarm (a) with M\"obius LayerNorm gives $0.81$--$0.83$ over three random starts in the disc and $0.81$ in $\D^2$. Swarm (b) with $c=10$ gives $0.72$--$0.77$ with the label-free stopping rule. Swarm (a) is thus on a par with regularized spectral clustering, swarm (b) somewhat below, and both are close to Louvain. Among the configurations producing two clusters, the
	spread between initial embeddings reaches $0.09$ for
	swarm (b); the unstable $c=5$ case has a larger spread.
	We therefore do not claim that our methods perform better.
	The static embedding already contains the community information (angular $2$-means $0.76$--$0.84$), and the swarms do not add to it. What the swarms add is the following. Swarm (a) recovers the communities from a random start without a fitted embedding. Swarm (b) is the only geometric method in the table whose clusters emerge from the dynamics itself, without a separate clustering step, and it comes with a label-free rule for reading them out.
	
	\begin{table}[!htbp]\centering\footnotesize
		\caption{Community detection on PolBlogs, adjusted Rand index against the political labels. Ranges are over seeds (three random starts for swarm (a), three embeddings for the static readout, two embeddings for swarm (b), five seeds for Louvain). ``Selected'' uses the label-free stopping rule; ``oracle'' is the best checkpoint in hindsight.}\label{tab:cd}
		\begin{tabular}{@{}>{\raggedright\arraybackslash}p{0.36\textwidth}ll@{}}\toprule
			Method & Space & ARI\\\midrule
			Spectral clustering, normalized adjacency & graph & 0.00\\
			Louvain ($8$--$11$ communities) & graph & 0.76--0.77\\
			Regularized spectral clustering (Qin--Rohe) & graph & 0.80--0.81\\\midrule
			Static embedding, angular $2$-means & $\D^1$/$\D^2$/$\D^5$ & 0.76--0.81 / 0.81--0.84 / 0.78--0.79\\\midrule
			(a) without LayerNorm, angular readout (oracle) & $\D^1$ / $\D^2$ & 0.83--0.84 / 0.82--0.84\\
			(a) with LayerNorm, angular readout at step $300$ & $\D^1$ / $\D^2$ & 0.81--0.83 / 0.81\\\midrule
			(b) swarm clusters, $c=10$, selected (oracle) & $\D^1$ & 0.77 / 0.72 (0.78 / 0.74)\\
			(b) swarm clusters, $c=5$, selected (oracle) & $\D^1$ & 0.58 / 0.04 (0.58 / 0.47)\\
			(b) swarm clusters, $c=20$, selected (oracle) & $\D^1$ & 0.81 / 0.72 (0.81 / 0.72)\\
			(b) swarm clusters, $c=10$, selected (oracle) & $\D^2$ & 0.77 / 0.75 (0.78 / 0.76)\\
			(b) swarm clusters, $c=10$ and $c=80$ & $\D^5$ & no two-cluster stage (oracle $\le0.20$)\\\bottomrule
		\end{tabular}
	\end{table}
	
	\paragraph{(a) Network softmax.} The swarm never forms separate clusters by itself. Without normalization it contracts to consensus, as predicted by Proposition~\ref{prop:flows}(iii): in the disc the largest hyperbolic distance from the barycenter falls from $1.38$ at the start to $0.019$ at step $50$ and to $10^{-8}$ at step $400$. The direction of approach encodes the communities, so an angular readout reaches $0.82$--$0.84$ (best checkpoint between steps $20$ and $180$), but by step $400$ the information is lost (ARI $0.00$ in five of six runs) as the cloud shrinks towards the limits of double precision. The dynamics is thus a hyperbolic power iteration on the random-walk matrix, which explains why it matches regularized spectral clustering. With the M\"obius LayerNorm the configuration becomes stationary and the readout stable: the partitions at steps $200$ and $300$ agree with ARI $0.987$--$1.000$ in all six runs (Figures~\ref{fig:a} and~\ref{fig:dyn}).
	
	\paragraph{(b) Diastasis softmax.} Here the dynamics produce explicit clusters. With $c=10$ the swarm passes through a two-cluster state that the label-free rule finds, ARI $0.72$--$0.77$ in $\D^1$ and $0.75$--$0.77$ in $\D^2$, before merging into one cluster (Figures~\ref{fig:b} and~\ref{fig:dyn}). By Proposition~\ref{prop:flows}(ii) this is a transient on the way to the maximum of the purity, which is consensus. In the disc this state is long-lived (two big clusters covering $99$--$100\%$ of the nodes from step $40$ to step $124$ for the first embedding, selected step $82$). In $\D^2$ it lasts about $15$ steps. For $c=5$ the swarm collapses within $30$ steps, and the rule picks a short-lived three-cluster state. For $c=20$ it coarsens slowly through several large clusters and reaches the two-cluster state only after about $270$--$320$ steps. The rule then finds it ($0.72$--$0.81$). The dynamics thus turn the angular information of the embedding into explicit clusters. In $\D^5$ the swarm shows no two-cluster stage. With $c=10$ it collapses abruptly. With $c=80$, which puts $\beta\nu$ above the threshold of Appendix~\ref{app:quantum}, a single cluster grows slowly and holds $70$--$71\%$ of the nodes after $500$ steps, while the rest stays spread. We attribute this to the degree-dominated diastasis in ten dimensions, which pulls every node towards the hubs (see also the threshold discussed in Appendix~\ref{app:quantum}).
	
	\subsection{Geometric visualizations and community structure}\label{sec:vis}
\begin{figure}[!htbp]\centering
		\includegraphics[width=0.6\textwidth]{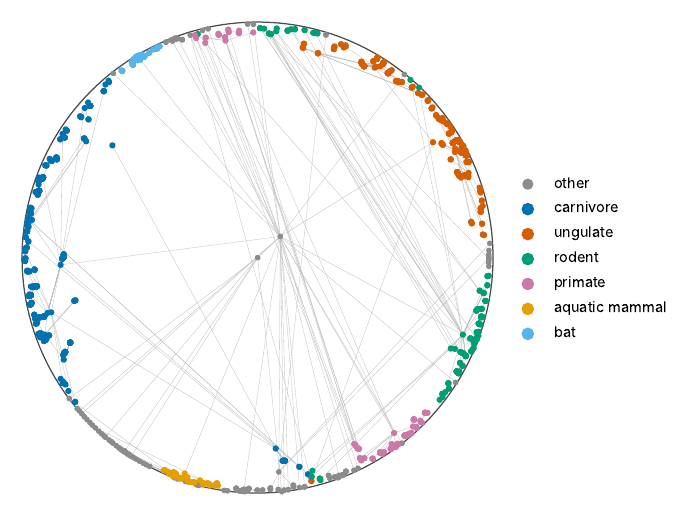}
		\caption{WordNet mammals embedded in $\D^1$ by the embedding swarm with the diastasis loss (direct hypernym edges drawn as segments). Major subtrees occupy angular sectors; the reconstruction is imperfect in two dimensions (MAP $0.24$).}\label{fig:wn}
	\end{figure}

\begin{figure}[!htbp]\centering
		\includegraphics[width=0.95\textwidth]{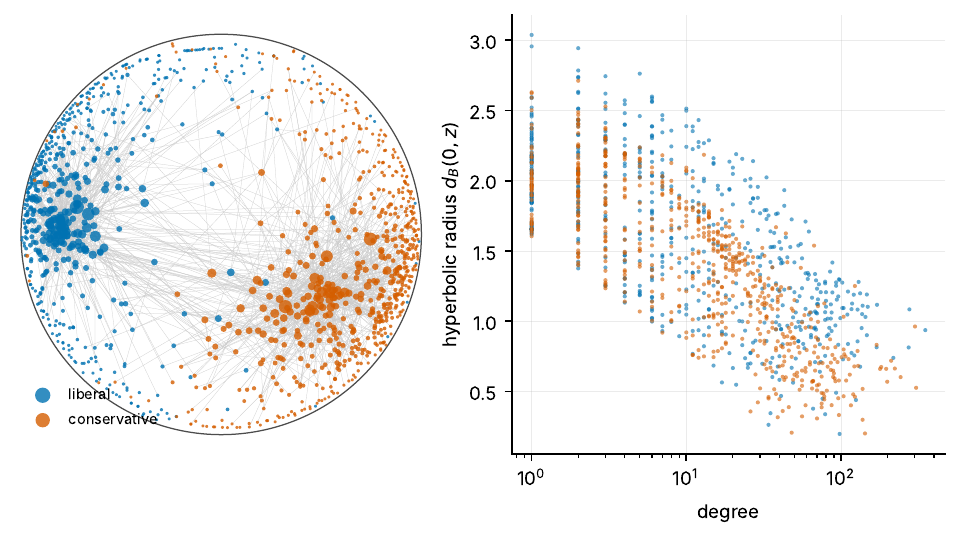}
		\caption{Left: PolBlogs embedded in $\D^1$ (sample of $1500$ edges; marker size increasing with degree). The two camps occupy opposite sides of the disc, hubs lie near the centre. Right: hyperbolic radius against degree.}\label{fig:pb}
	\end{figure}

\begin{figure}[!htbp]\centering
		\includegraphics[width=\textwidth]{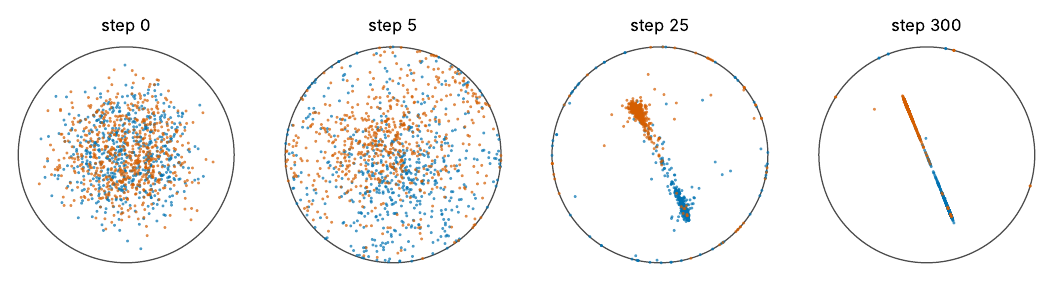}
		\caption{Swarm (a) in the disc from a random $\mathrm{HolNat}_1(0,6)$ start with network-softmax couplings and M\"obius LayerNorm (seed 0). The two camps separate angularly within $25$ steps.}\label{fig:a}
	\end{figure}

\begin{figure}[!htbp]\centering
		\includegraphics[width=\textwidth]{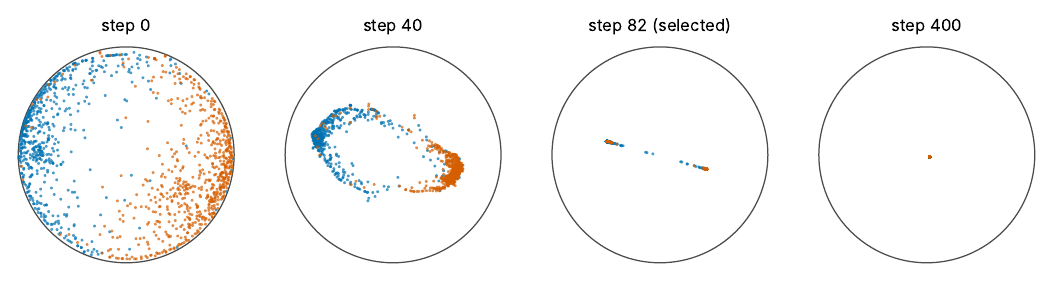}
		\caption{Swarm (b) in the disc from the learned embedding with diastasis-softmax couplings ($c=10$). The cloud contracts into two clusters, one per camp (step $82$, chosen by the label-free rule), which merge into one by step $400$.}\label{fig:b}
	\end{figure}

\begin{figure}[!htbp]\centering
		\includegraphics[width=\textwidth]{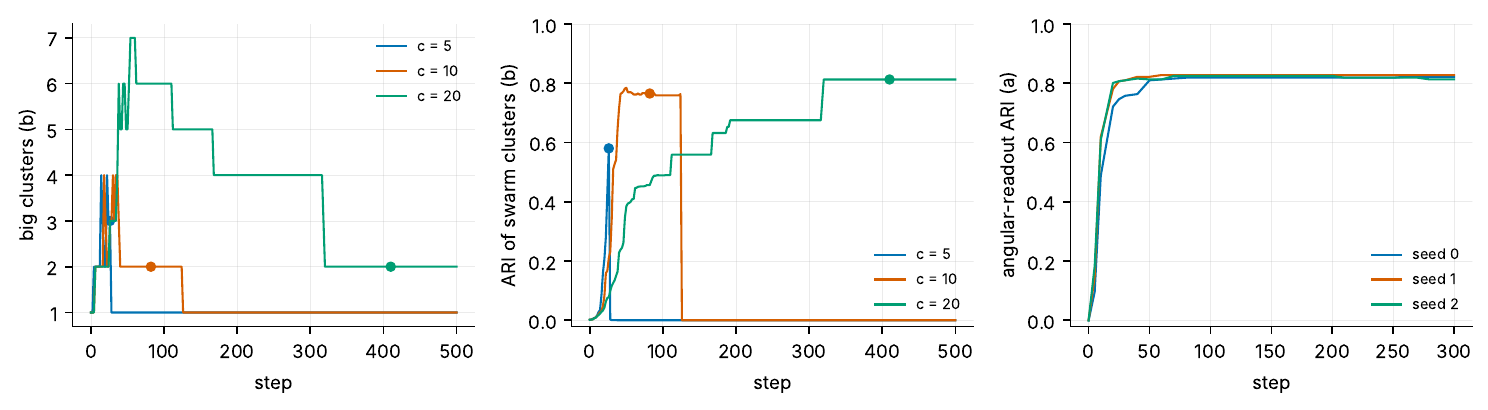}
		\caption{Left and centre: number of swarm clusters and their ARI for swarm (b) in the disc at three values of $c$; dots mark the label-free choice. Right: angular-readout ARI for swarm (a) with M\"obius LayerNorm, three random starts.}\label{fig:dyn}
	\end{figure}

	Figures~\ref{fig:wn}--\ref{fig:dyn} show all methods in the Poincar\'e disc $\D^1$, where Bergman and Poincar\'e swarms coincide and the configurations can be drawn directly. Two features recur. First, the \emph{radial} coordinate encodes popularity: in the PolBlogs embedding (Figure~\ref{fig:pb}) the hubs lie near the centre and peripheral blogs near the boundary, with a Spearman correlation of $-0.75$ between hyperbolic radius and degree (Table~\ref{tab:pb}). Second, and more importantly for this paper, the \emph{angular} coordinate encodes context. In the WordNet embedding (Figure~\ref{fig:wn}) the major subtrees of the mammal hierarchy occupy separate angular sectors. In the PolBlogs embedding the two political camps occupy opposite sides of the disc, although the embedding loss never sees the labels. The configurations thus cluster \emph{angularly}: the direction $z/|z|$ of a node, seen from the centre of the configuration, carries its community, or more generally its context, while the radius carries its prominence. This is the popularity--similarity picture of hyperbolic networks~\citep{krioukov2010,papadopoulos2012}, and it is why an angular readout ($2$-means on directions) recovers the political labels from the static embedding with ARI $0.76$--$0.84$ (Table~\ref{tab:cd}).
	
	The swarm figures show how the dynamics use this structure. In swarm (a) (Figure~\ref{fig:a}) the particles start from a random, label-free configuration, and within $25$ steps the two camps separate into opposite angular sectors. The M\"obius LayerNorm then keeps this configuration at a fixed scale. In swarm (b) (Figure~\ref{fig:b}) the angular separation already present in the embedding is turned into two explicit point clusters, one per camp, which eventually merge. Figure~\ref{fig:dyn} tracks the number of clusters and their ARI over time, showing the two-cluster plateau of (b) and the stable angular readout of (a).
	
	\subsection{Synthetic temporal benchmarks}\label{sec:synth}
	
\begin{figure}[!htbp]\centering
		\includegraphics[width=\textwidth]{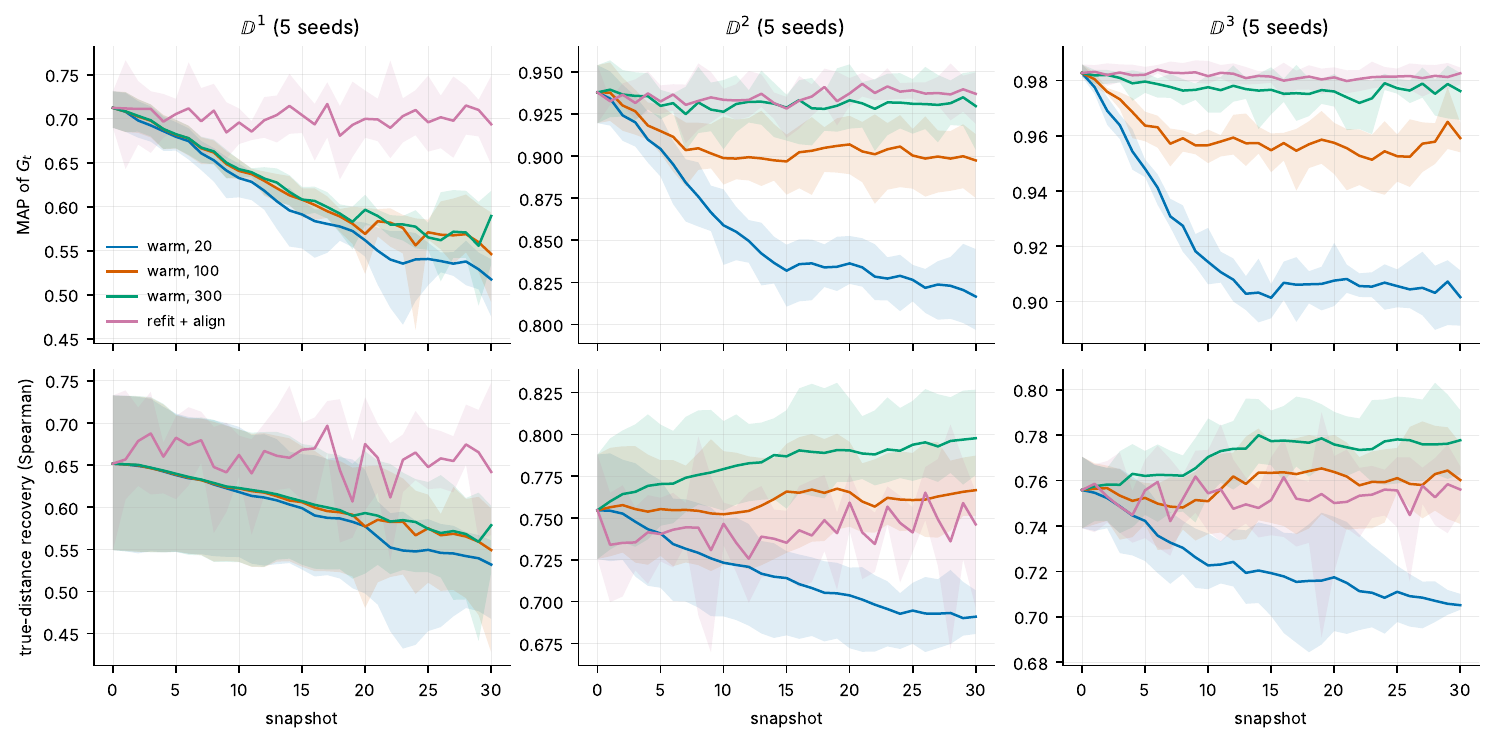}
		\caption{Stage A over time (mean and range over seeds). Top: MAP of the true graph. Bottom: recovery of the true distances. The warm start accumulates information: its distance recovery improves over the snapshots.}\label{fig:T1}
	\end{figure}

\begin{figure}[!htbp]\centering
		\includegraphics[width=\textwidth]{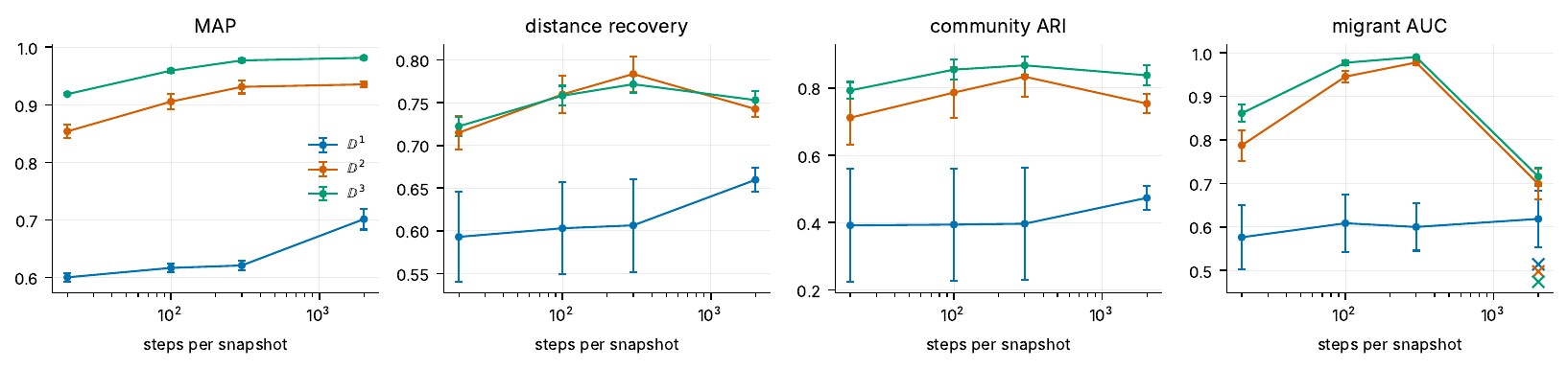}
		\caption{Quality against cost (swarm steps per snapshot; $2000$ = refit with alignment, crosses = refit without alignment).}\label{fig:T2}
	\end{figure}

	\paragraph{Tracking at a fraction of the cost.} As shown in Table~\ref{tab:Amain}, in $\D^2$ and $\D^3$ the warm start with $300$ steps per snapshot ($15\%$ of a refit) matches refitting in reconstruction (MAP $0.931$ vs $0.935$ in $\D^2$, $0.977$ vs $0.982$ in $\D^3$) and recovers the true geometry and communities better (distance recovery $0.784$ vs $0.743$, ARI $0.83$ vs $0.75$ in $\D^2$). Its distance recovery improves over time (Figure~\ref{fig:T1}): the warm start accumulates evidence across snapshots, while refits start afresh. Quality against cost is shown in Figure~\ref{fig:T2}.
	
	\paragraph{Migrant tracking under warm starts.} Migrant detection reaches AUC $0.977$ ($\D^2$) and $0.990$ ($\D^3$) for the warm start, against $0.70$--$0.72$ for aligned refits and chance without alignment. This advantage is consistent with the continuity of the coordinate frame inherited by warm starts. Alignment of independently fitted embeddings does not recover the individual trajectories equally well under the tested protocol. The balance theorem identifies the remaining isometry freedom but does not, by itself, imply this tracking advantage.
	
	\begin{table}[!htbp]\centering\footnotesize\setlength{\tabcolsep}{4pt}
		\caption{Synthetic stage A ($\varepsilon=0.05$, 5 seeds; standard deviations in Supplementary Table~S11). Adamic--Adar gives new-edge AUC $0.804$.}\label{tab:Amain}
		\begin{tabular}{llcccccc}\toprule
			Ball & Method & Steps & MAP & Dist.\ rec. & Comm.\ ARI & New-edge AUC & Migrant AUC\\\midrule
			$\D^1$ & warm & 300 & 0.621 & 0.606 & 0.40 & 0.680 & 0.600\\
			$\D^1$ & refit + align & 2000 & \textbf{0.701} & \textbf{0.660} & \textbf{0.47} & \textbf{0.762} & \textbf{0.618}\\\midrule
			$\D^2$ & warm & 100 & 0.906 & 0.760 & 0.79 & 0.766 & 0.945\\
			$\D^2$ & warm & 300 & 0.931 & \textbf{0.784} & \textbf{0.83} & 0.818 & \textbf{0.977}\\
			$\D^2$ & refit + align & 2000 & \textbf{0.935} & 0.743 & 0.75 & \textbf{0.823} & 0.699\\
			$\D^2$ & refit, no align & 2000 & 0.935 & 0.743 & 0.75 & 0.823 & 0.498\\\midrule
			$\D^3$ & warm & 100 & 0.959 & 0.758 & 0.85 & 0.817 & 0.977\\
			$\D^3$ & warm & 300 & 0.977 & \textbf{0.772} & \textbf{0.87} & \textbf{0.839} & \textbf{0.990}\\
			$\D^3$ & refit + align & 2000 & \textbf{0.982} & 0.753 & 0.84 & 0.836 & 0.716\\
			\bottomrule
		\end{tabular}
	\end{table}
	
	\paragraph{The disc fails, and why.} In $\D^1$ the warm start is worse than refitting. Without migrations it matches refitting (MAP $0.706$ vs $0.708$, stage D) and does not degrade, so the failure comes from migrants: their per-node distance recovery is $0.27$ under the warm start against $0.55$ for refits, while the other nodes are much less affected ($0.54$ vs $0.60$). In two real dimensions a migrating node must pass through the rest of the cloud and is repelled by its non-neighbours. With extra dimensions it can go around ($\D^2$, $300$ steps: migrants $0.62$ vs $0.65$, others $0.76$ vs $0.70$).
	
	\paragraph{Drift speed and noise.} Up to $14\%$ of edges changing per snapshot, the warm start with $300$ steps still matches refitting in MAP and beats it in distance recovery and migrant detection (Supplementary Table~S13, Supplementary Figure~S1). Under observation noise the warm start beats refitting on every metric scored against the truth (with $30\%$ of edges corrupted: community ARI $0.60$ vs $0.49$, distance recovery $0.526$ vs $0.506$, migrant AUC $0.85$ vs $0.63$), because continuing from the previous configuration averages out the noise. The explicit temporal prior adds little: no gain at $10\%$ noise. At $30\%$, $\gamma=1$ raises community ARI to $0.66$ and migrant AUC to $0.91$ but lowers distance recovery slightly ($0.511$) (Supplementary Table~S14, Supplementary Figure~S2).
	
	\paragraph{New edges.} Predicting edges that appear at the next snapshot stays at the level of the Adamic--Adar heuristic ($0.818$ warm, $0.823$ refit, $0.804$ heuristic in $\D^2$).
	
	\subsection{High-school temporal tracking: positional memory}\label{sec:hs}
	
\begin{figure}[!htbp]\centering
		\includegraphics[width=\textwidth]{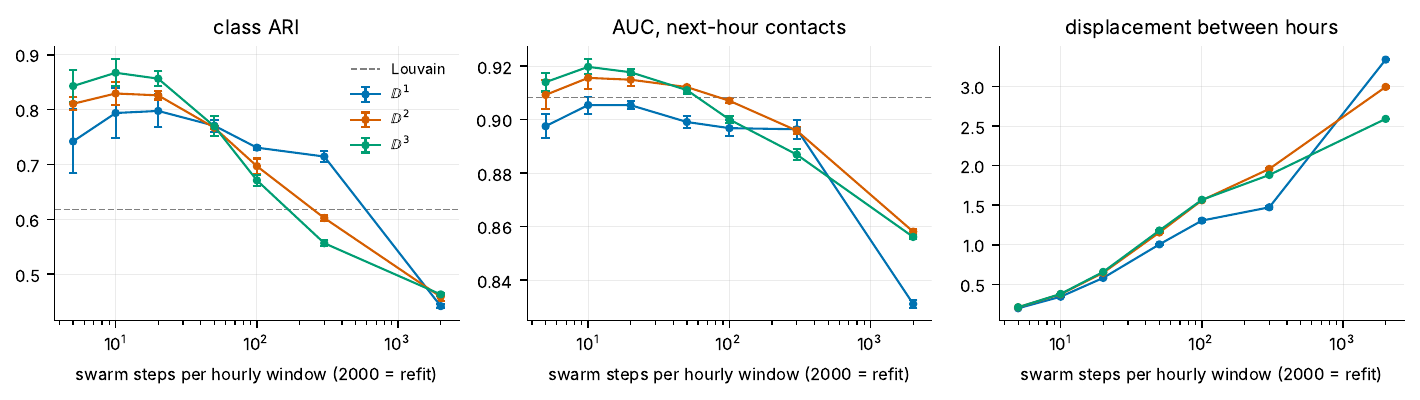}
		\caption{The number of swarm steps per hourly window acts as a memory length ($2000$ = refit).}\label{fig:H2}
	\end{figure}

	Hourly snapshots are too sparse to be embedded on their own: refitting each hour gives class ARI $0.44$--$0.46$, below Louvain on the same hourly graph ($0.62$). The warm start integrates the hours and reaches class ARI $0.80$, $0.83$ and $0.87$ in $\D^1$, $\D^2$, $\D^3$ with $10$--$20$ steps per hour (Table~\ref{tab:hsmain}). The step count behaves as a memory length (Figure~\ref{fig:H2}): class ARI and next-hour AUC peak at $10$--$20$ steps and decrease towards refitting, and the displacement between hours grows with the step count. Next-hour contacts are predicted slightly better than by the cumulative contact history ($0.916$ vs $0.908$ in $\D^2$; new pairs $0.878$ vs $0.855$). Fields of study are recovered poorly by short memories (field ARI $0.33$--$0.66$, large spread): within an hour students mostly meet their own class. Daily windows (Supplementary Table~S16) are dense enough that all methods find the classes (ARI $0.82$--$0.95$). The warm start is still slightly better than refitting and moves students far less between days. Unlike in the synthetic benchmark, the disc is not a failure here: classes are stable, so students need not cross the cloud.
	
	\begin{table}[!htbp]\centering\footnotesize\setlength{\tabcolsep}{3.5pt}
		\caption{High school, hourly windows (3 seeds; full results for $\D^1$--$\D^3$ and all step counts in Supplementary Table~S15). $^\dagger$Uses the whole week.}\label{tab:hsmain}
		\begin{tabular}{@{}l>{\raggedright\arraybackslash}p{0.22\textwidth}ccccc@{}}\toprule
			Ball & Method & \begin{tabular}[c]{@{}c@{}}Class\\ARI\end{tabular} & \begin{tabular}[c]{@{}c@{}}Field\\ARI\end{tabular} & \begin{tabular}[c]{@{}c@{}}AUC\\next hour\end{tabular} & \begin{tabular}[c]{@{}c@{}}AUC\\new pairs\end{tabular} & Displacement\\\midrule
			$\D^2$ & warm, 10 steps & \textbf{0.83} & 0.44 & \textbf{0.916} & \textbf{0.878} & 0.38\\
			$\D^2$ & warm, 100 steps & 0.70 & \textbf{0.62} & 0.907 & 0.852 & 1.56\\
			$\D^2$ & refit + align & 0.46 & 0.31 & 0.858 & 0.764 & 2.99\\\midrule
			$\D^3$ & warm, 10 steps & \textbf{0.87} & 0.56 & \textbf{0.920} & \textbf{0.881} & 0.38\\
			$\D^3$ & refit + align & 0.46 & 0.31 & 0.856 & 0.762 & 2.59\\\midrule
			graph & Louvain per window & 0.62 & 0.29 & -- & -- & --\\
			graph & contact in current window & -- & -- & 0.809 & -- & --\\
			graph & cumulative contact history & -- & -- & 0.908 & 0.855 & --\\
			graph & Adamic--Adar & -- & -- & 0.740 & 0.676 & --\\\midrule
			$\D^2$ / $\D^3$ & whole-week embedding$^\dagger$ & 0.95 / 0.98 & 0.82 / 0.92 & -- & -- & --\\
			\bottomrule
		\end{tabular}
	\end{table}
	
	\subsection{High-school temporal tracking: plastic couplings}
	
\begin{figure}[!htbp]\centering
		\includegraphics[width=\textwidth]{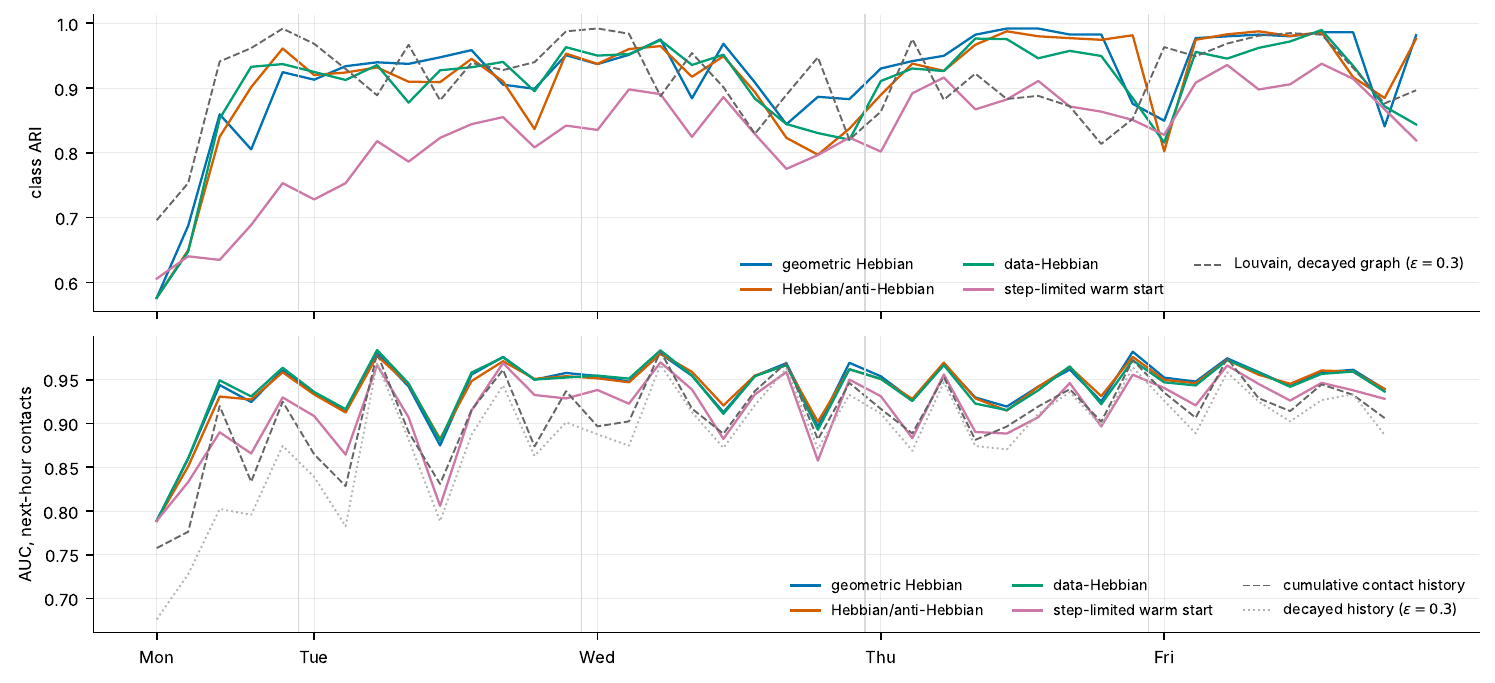}
		\caption{Plastic swarms over the week ($\D^2$, mean over seeds), with the step-limited warm start and the baselines with memory.}\label{fig:P1}
	\end{figure}

	Storing the memory in the couplings is better on every measure than storing it in the positions (Table~\ref{tab:plastic}, Figure~\ref{fig:P1}): class ARI $0.85$--$0.92$ vs $0.83$, field ARI $0.80$--$0.89$ vs $0.44$ (fields now emerge, because the couplings integrate contacts over many hours), next-hour AUC $0.931$--$0.941$ vs $0.916$, and smaller displacement. A plasticity rate $\varepsilon\approx0.3$ (memory of a few hours) is best, while $\varepsilon=0.6$ forgets too fast. With $300$ instead of $100$ steps per window little changes: once memory is in the couplings, the positions may converge. Community tracking ties with Louvain on the decayed graph ($0.91$--$0.92$), so this gain comes mostly from the memory, which simple baselines can also use. In link prediction, the swarm is clearly ahead of the history baselines ($0.940$ vs $0.887$ decayed and $0.908$ cumulative; new pairs $0.918$ vs $0.810$ and $0.855$).
	
	\begin{table}[!htbp]\centering\footnotesize\setlength{\tabcolsep}{2pt}
		\caption{Plastic couplings, hourly windows, $\D^2$, mean over 3 seeds (s.d.\ $\le0.02$ for ARI, $\le0.001$ for AUC; Supplementary Table~S17). The decayed graph equals the data-Hebbian couplings; regularized spectral clustering~\citep{qin2013} with 9 clusters is the aggregated-kernel form of evolutionary spectral clustering~\citep{chi2007}.}\label{tab:plastic}
		\begin{tabular}{@{}>{\raggedright\arraybackslash}p{0.36\textwidth}ccccc@{}}\toprule
			Method ($\D^2$) & \begin{tabular}[c]{@{}c@{}}Class\\ARI\end{tabular} & \begin{tabular}[c]{@{}c@{}}Field\\ARI\end{tabular} & \begin{tabular}[c]{@{}c@{}}AUC\\next hour\end{tabular} & \begin{tabular}[c]{@{}c@{}}AUC\\new pairs\end{tabular} & Displ.\\\midrule
			warm start, 10 steps & 0.83 & 0.44 & 0.916 & 0.878 & 0.38\\
			refit + align & 0.46 & 0.31 & 0.858 & 0.764 & 2.99\\\midrule
			data-Hebbian, $\varepsilon=0.1$ & 0.90 & 0.82 & 0.935 & 0.912 & 0.23\\
			data-Hebbian, $\varepsilon=0.3$ & 0.91 & 0.80 & 0.940 & 0.915 & 0.41\\
			data-Hebbian, $\varepsilon=0.6$ & 0.85 & 0.80 & 0.934 & 0.900 & 0.74\\
			data-Hebbian, $\varepsilon=0.3$, 300 steps & 0.91 & 0.88 & 0.941 & 0.916 & 0.49\\
			geometric Hebbian, $\varepsilon=0.3$ & \textbf{0.92} & 0.86 & \textbf{0.941} & \textbf{0.919} & 0.24\\
			Hebbian/anti-Hebbian, $\varepsilon=0.1$ & 0.89 & 0.85 & 0.931 & 0.907 & 0.29\\
			Hebbian/anti-Hebbian, $\varepsilon=0.3$ & 0.91 & \textbf{0.89} & 0.940 & 0.918 & 0.38\\\midrule
			decayed graph ($\varepsilon=0.1$): Louvain / reg.\ spectral & 0.92 / 0.86 & -- & 0.886 & 0.811 & --\\
			decayed graph ($\varepsilon=0.3$): Louvain / reg.\ spectral & 0.91 / 0.86 & -- & 0.887 & 0.810 & --\\
			cumulative contact history & -- & -- & 0.908 & 0.855 & --\\
			\bottomrule
		\end{tabular}
	\end{table}
	
	\paragraph{Hebbian vs anti-Hebbian.}
	At $\varepsilon=0.3$, the tested plasticity
	rules achieve similar class ARI
	($0.91$--$0.92$) and next-hour AUC
	($0.940$--$0.941$), with differences comparable
	to the variability across seeds. The geometric
	Hebbian and delta rules incorporate feedback
	from the current embedding, but do not establish
	a consistent advantage over data-Hebbian
	plasticity. Whether such prediction-error feedback improves adaptation to structural changes remains an open experimental question.
	
	\subsection{Additional temporal networks: exploratory results}
	
	We also examine next-window link prediction on
	Email-Eu-core and AS-733. On AS-733, the Bergman
	swarm achieves new-edge AUC of $0.908$--$0.931$,
	compared with $0.905$ for the tuned memory-plus-common-neighbour baseline and $0.859$--$0.879$
	for the Euclidean swarm. On Email-Eu-core, the
	Bergman swarm improves over the Euclidean model
	but remains below the strongest memory baseline.
	These preliminary single-seed comparisons are
	reported in Supplementary Table~S23.
	
	\subsection{Comparisons under published protocols and at equal dimension}\label{sec:lit}
	\subsubsection{Static class recovery under BenchTGC}
	\citet{liu2024tgc,liu2026benchtgc} include this network (\emph{School}: 327 nodes, 188{,}508 interactions, 9 classes) in their temporal graph clustering benchmark: the whole interaction sequence is embedded and $K$-means ($K=9$) on the node embeddings is scored by NMI and ARI. We apply the same readout to our whole-week embeddings (6 embeddings per ball, 10 $K$-means seeds; the readout from raw, tangent or angular coordinates changes ARI by less than $0.03$) and add classical baselines on the aggregated graph.
	
	The swarm is among the strong methods but below the best (Table~\ref{tab:benchtgc}). More importantly, plain spectral clustering of the aggregated week graph equals the best published deep method: static class recovery on this data set is easy and does not discriminate between methods.
	
	\begin{table}[!htbp]\centering\small
		\caption{Class recovery under the BenchTGC protocol. Published values from \citet{liu2024tgc} (Table 2, School); ours computed on the same data.}\label{tab:benchtgc}
		\begin{tabular}{@{}>{\raggedright\arraybackslash}p{0.58\textwidth}cc@{}}\toprule
			Method (School, whole week) & NMI & ARI\\\midrule
			best published deep temporal clustering method~\citep{liu2024tgc} & 0.994 & 0.993\\
			range of other published deep methods~\citep{liu2024tgc} & 0.09--0.99 & 0.03--0.99\\\midrule
			graph spectral clustering, aggregated binary graph (9 eigenvectors) & \textbf{0.994} & \textbf{0.993}\\
			graph spectral clustering, aggregated weighted graph & 0.954 & 0.949\\
			Louvain, aggregated binary / weighted graph & 0.930 / 0.896 & 0.810 / 0.857\\\midrule
			swarm $\D^1$ (2 real coordinates) & 0.913 & 0.894\\
			swarm $\D^2$ (4 real coordinates) & 0.960 & 0.955\\
			swarm $\D^3$ (6 real coordinates) & 0.980 & 0.978\\
			\bottomrule
		\end{tabular}
	\end{table}
	
	Supplementary Figure~S4 shows the whole-week embedding in the Poincar\'e disc.
	
	\subsubsection{Next-window prediction with memory-based baselines}
	Following the one-step-ahead protocol of memory-based temporal network prediction~\citep{jungmuller2023}, we score each pair by an exponentially decayed sum of past contacts (binary or counts; decay per window or per real hour, so that nights decay as well), optionally plus a common-neighbour term $\lambda\,(MM)_{uv}$ on the normalised memory $M$. Decay and $\lambda$ are tuned on days 1--2 ($13$ window pairs) and all methods are evaluated on days 3--5 ($26$ window pairs) with the same pairs. Our swarms were not tuned on these days either (the plasticity rate was chosen by hand from a small grid).
	
	Against memory alone, the plastic swarm gains $0.036$ in AUC and $0.08$ for new pairs. A two-parameter common-neighbour term closes this gap and edges slightly ahead (Table~\ref{tab:memory}). The swarm's advantage over contact history is therefore essentially the triadic-closure structure that the geometry recovers on its own. A tuned heuristic captures it as well.
	
	\begin{table}[!htbp]\centering\small
		\caption{Next-hour contact prediction on held-out days 3--5.
			Ranges correspond to baselines tuned for overall AUC or
			new-pair AUC. $^\ast$The 100-step warm-start results are
			reported here; results for other step counts, including
			10 steps, are provided in the Supplementary Material.}
		\label{tab:memory}
		\begin{tabular}{lcc}\toprule
			Method (test days 3--5) & AUC & AUC new pairs\\\midrule
			memory only, decay tuned & 0.913 & 0.851--0.854\\
			memory + common neighbours, tuned & \textbf{0.953}--\textbf{0.954} & \textbf{0.930}--\textbf{0.935}\\\midrule
			swarm $\D^2$, warm start (100 steps)$^\ast$ & 0.912 & 0.856\\
			swarm $\D^2$, plastic, data-Hebbian $\varepsilon=0.3$ & 0.947 & 0.923\\
			swarm $\D^2$, plastic, geometric Hebbian & 0.949 & 0.929\\
			swarm $\D^2$, plastic, Hebbian/anti-Hebbian $\varepsilon=0.3$ & 0.949 & 0.930\\
			\bottomrule
		\end{tabular}
	\end{table}
	
	\subsubsection{Spectral embeddings at equal dimension}
\begin{figure}[!htbp]\centering
		\includegraphics[width=0.825\textwidth]{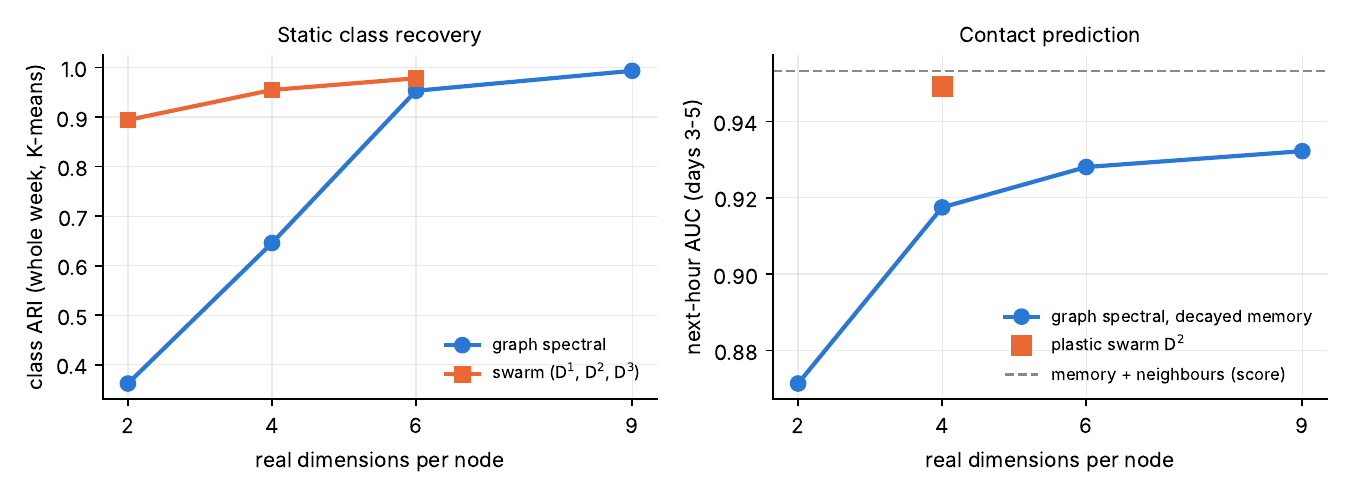}
		\caption{Left: static class recovery against the number of real coordinates per node. Right: next-hour AUC on test days; the plastic swarm uses four real coordinates.}\label{fig:L1}
	\end{figure}

	Hyperbolic embeddings are usually motivated by compactness. We therefore gave spectral embeddings the swarm's budget: $d=2,4,6$ real coordinates per node (and $9$ for reference), rows of the leading eigenvectors of the normalised adjacency (normalised Laplacian) of the aggregated graph for the static task, and of the decayed memory $S_t=(1-\varepsilon)S_{t-1}+\varepsilon A_t$ restricted to active students for tracking; link scores from the rank-$d$ reconstruction or from eigenmap distances (the better of the two is reported). The results are summarized in Table~\ref{tab:equal} and Figure~\ref{fig:L1}.
	
	\begin{table}[!htbp]\centering\small
		\caption{Equal dimension budget ($d$ real coordinates per node). Tracking: spectral with memory $\varepsilon=0.1$ (its best or within $0.04$ of best for every entry); swarm: geometric Hebbian, $\varepsilon=0.3$. AUC on test days 3--5; class ARI over all windows.}\label{tab:equal}
		\begin{tabular}{ccccccc}\toprule
			& \multicolumn{2}{c}{static class ARI} & \multicolumn{4}{c}{hourly tracking}\\\cmidrule(lr){2-3}\cmidrule(lr){4-7}
			$d$ & spectral & swarm & method & class ARI & AUC & AUC new\\\midrule
			2 & 0.36 & \textbf{0.89} & spectral & 0.47 & 0.871 & 0.856\\
			4 & 0.65 & \textbf{0.955} & spectral & 0.75 & 0.917 & 0.900\\
			&      &       & swarm $\D^2$, plastic & \textbf{0.92} & \textbf{0.949} & \textbf{0.929}\\
			6 & 0.95 & \textbf{0.978} & spectral & 0.86 & 0.928 & 0.911\\
			9 & 0.993 & -- & spectral & 0.945 & 0.932 & 0.919\\
			\bottomrule
		\end{tabular}
	\end{table}
	
	At four real dimensions, the swarm outperforms the tested spectral embeddings in static class recovery (ARI $0.955$ versus $0.65$) and temporal tracking (ARI $0.92$ versus $0.75$). With nine coordinates, spectral clustering reaches class ARI $0.993$ on the aggregated graph and $0.945$ in temporal tracking. For next-hour contact prediction, the four-dimensional swarm achieves AUC $0.949$, compared with $0.917$ and $0.932$ for spectral embeddings with four and nine coordinates, respectively. These results support the effectiveness of the learned swarm representation at low dimension, but do not isolate the effect of curvature. Indeed, a matched ranking-loss control in Euclidean, real hyperbolic and Bergman geometries shows that Euclidean and real hyperbolic embeddings can achieve even higher class ARI on the whole-week high-school graph (Supplementary Table~S22).
	
	\subsection{Exploratory Poisson--Szeg\H{o} boundary readout}\label{sec:ps}
	A Poisson--Szeg\H{o} spectral readout based on
	boundary features was also evaluated on whole-week
	high-school embeddings. In $\D^2$, the readout
	achieves class ARI $0.962$--$0.979$ on the six
	original embeddings, compared with $0.951$ for
	angular $K$-means and $0.730$ for the best tested
	Berezin-kernel readout. The improvement over the
	Berezin kernel is also substantial in $\D^3$,
	but the Poisson--Szeg\H{o} readout does not
	consistently outperform angular $K$-means
	across dimensions and classification tasks
	(Supplementary Table~S24).
	
	\subsection{Computational cost}
	
	Computational efficiency remains a limitation of the swarm
	approach. On the high-school network, the plastic swarm in
	$\D^2$ takes approximately $22$--$24$ seconds over $41$
	hourly windows, compared with about $200$ seconds for
	independent refitting, while spectral clustering with memory
	takes less than one second. These are implementation-dependent
	wall-clock measurements, including JAX compilation, rather
	than hardware-independent complexity comparisons.
	
	The current swarm implementation evaluates dense pairwise
	interactions, requiring $O(N^2)$ work per optimization step.
	Thus, its advantage at small embedding dimensions does not
	translate into a computational advantage over spectral or
	memory-based graph methods. 
	
	Detailed execution times for all temporal swarm
	configurations are reported in Supplementary Table~S20.
	
	\section{Conclusion and discussion}\label{sec:concl}\label{sec:discussion}
	
	We have proposed the Bergman ball, with Calabi's diastasis as its basic score, as a representation space for hyperbolic machine learning. Equivariant Bergman swarms built on this score embed networks, detect communities and track slowly varying networks within one framework, and with real symmetric couplings they are gradient flows of explicit potentials. They are competitive with strong specialized methods on each task. At equal dimension, the Bergman ball is more accurate than the real hyperbolic ball on networks with pronounced hubs and as accurate on trees. In link prediction, the Bergman ball gives the best AUC on PolBlogs at four real dimensions. Plastic Bergman swarms predict future contacts in the high school better than contact-history baselines, and on AS-733 the Bergman swarm outperforms both its Euclidean counterpart and the strongest baseline in a single-seed experiment.
	
	The gain over the real ball appears on networks that combine hubs with a less tree-like structure. Hubs alone do not explain it, since WordNet also has heterogeneous degrees and there the real ball is slightly better. A natural hypothesis is that the two curvature scales let one embedding represent hierarchical branching and dense hub neighbourhoods at the same time, and the complex structure may also contribute. Our experiments do not separate these explanations. They also compare the geometries only for reconstruction and link prediction, so the community and temporal results show that Bergman swarms perform well, not that the Bergman geometry is the cause.
	
	The main strength of the framework is that one embedding serves several tasks: directions carry communities, the radius carries prominence, the diastasis gives link probabilities and positions over time give node trajectories. Its weaknesses are also clear. Spectral clustering with enough eigenvectors and a tuned memory-plus-common-neighbour predictor remain slightly better in their own niches. The diastasis-coupled swarm does not cluster in $\D^5$, and the dense pairwise interactions make the swarms slower than spectral and memory-based methods. The evidence is limited to six real networks, one real temporal network with multiple seeds and one synthetic family, and several parameters were chosen by hand from small grids.
	
	The experiments use only a small part of the structure of the Bergman ball, and this structure points to concrete downstream uses. Reproducing kernels give positive-definite kernels on embedded nodes for classification, regression and spectral readouts, of which the Poisson--Szeg\H{o} readout (Section~\ref{sec:ps}) is a first example. Coherent states give probabilistic readouts, such as purity as a label-free indicator of clusters. Complex phases make directed networks and knowledge graphs natural targets. Explicit automorphisms and barycenters supply equivariant layers, and the free node coordinates can be replaced by a differentiable encoder trained with the diastasis loss. Comparing the geometries on community detection and temporal tracking, and extending the swarms to directed and growing networks, are the next steps.
	
	\section*{Supplementary information}
	The supplementary material is appended at the end of this document.
	
	\section*{Acknowledgements}
	Z.K.\ carried out part of this work during a Short-Term Scientific Mission (STSM) in Montenegro, supported by COST Action CA24136 ``Interactions between Control Theory and Machine Learning'' (European Cooperation in Science and Technology).
	
	V.K.\ and V.J.\ acknowledge support from the Ministry of Education, Research and Innovation of Montenegro, projects ``Mathematical analysis, optimization and machine learning'' and ``Complex-analytic and geometric techniques for non-Euclidean machine learning: theory and applications''.
	
	\section*{Statements and Declarations}
	
	\begin{itemize}
		\item \textbf{Funding:} No specific funding was received for conducting this study.
		\item \textbf{Competing interests:} The authors have no competing interests to declare that are relevant to the content of this article.
		\item \textbf{Data availability:} All real networks analysed in this study are publicly available: the WordNet mammal subtree from WordNet~3.0 via NLTK~\citep{miller1995}; the political blogs network~\citep{adamic2005}; the Disease network~\citep{chami2019}; the AS-733 and Email-Eu-core networks~\citep{leskovec2005,paranjape2017} from the Stanford Large Network Dataset Collection (\url{https://snap.stanford.edu/data/}); and the High School 2013 contact data~\citep{mastrandrea2015} from SocioPatterns (\url{https://sociopatterns.org/datasets/high-school-contact-and-friendship-networks/}). The synthetic temporal networks were generated with the procedure described in Section~\ref{sec:synth-design}.
		\item \textbf{Code availability:} The code is available from the corresponding author on reasonable request.
		\item \textbf{Use of AI tools:} The authors used Claude (Anthropic) for literature search, for drafting and editing parts of the text, for checking analytical results, and for writing the experimental code. The authors verified all results and take full responsibility for the content of the manuscript.
	\end{itemize}
	
	\begin{appendices}
		
		\section{Coherent states, link functions and a quantum-theoretic reading}\label{app:quantum}
		
		The analytic structure of the Bergman ball gives a coherent-state interpretation of the constructions used above. Swarms become Schr\"odinger equations for coherent states, the link functions become Born probabilities, and the holomorphic barycenter becomes a maximum-likelihood estimate.
		
		\subsection{Coherent states}
		Let $H_\nu$ be the reproducing kernel Hilbert space with kernel $K_\nu(z,w)=(1-\ip{z}{w})^{-\nu}$ (Section~\ref{sec:geom}). For $\nu>m$ it is the weighted Bergman space with weight proportional to $(1-|z|^2)^{\nu-m-1}$, and $\nu=m$ gives the Hardy space. The group $SU(m,1)$ acts on $H_\nu$ by a projective unitary representation $\pi$ (of a covering group if $\nu$ is not an integer), with $\pi(\phi)e_z=e^{i\theta}e_{\phi(z)}$ for the coherent states $e_z$. Since $\log K_\nu(z,z)$ is $\nu$ times the K\"ahler potential, $z\mapsto[e_z]$ is a holomorphic isometric embedding of $(\D^m,\nu g)$ into projective Hilbert space. This is exactly the situation for which Calabi introduced the diastasis~\citep{calabi1953}. Table~\ref{tab:dict} collects the resulting dictionary.
		
		\begin{table}[!htbp]\centering\small
			\caption{Dictionary between swarms in $\D^m$ and quantum mechanics in $H_\nu$.}\label{tab:dict}
			\begin{tabular}{@{}>{\raggedright\arraybackslash}p{0.40\textwidth}>{\raggedright\arraybackslash}p{0.52\textwidth}@{}}\toprule
				Swarm in $\D^m$ & Quantum picture in $H_\nu$\\\midrule
				particle $z$ & coherent state $e_z$ (up to a phase)\\
				Bergman metric, scaled by $\nu$ & pull-back of the Fubini--Study metric\\
				$k(z,w)^\nu=e^{-D_\nu(z,w)}$ & transition probability $F_\nu(z,w)=|\ip{e_z}{e_w}|^2$\\
				diastasis $D_\nu$ & logarithmic infidelity $-\log F_\nu$\\
				automorphism $\phi$ & unitary operator $\pi(\phi)$\\
				generator $X\in\mathfrak{su}(m,1)$ & self-adjoint operator $\hat H_X=i\,d\pi(X)$\\
				configuration $\{z_i\}$ & density operator $\rho=\frac1N\sum_i|e_{z_i}\rangle\langle e_{z_i}|$\\
				$\frac1N\sum_jk(z,z_j)^\nu$ & Husimi function $Q_\rho(z)=\ip{e_z}{\rho\,e_z}$\\
				purity potential $E_\nu$ (Prop.~\ref{prop:grad}) & $N^2\operatorname{Tr}\rho^2$\\
				$\mathrm{HolNat}_m(a,\nu)$, $\nu>m$ & outcome distribution of the coherent-state measurement in state $e_a$\\
				$\nu$ & inverse Planck constant\\\bottomrule
			\end{tabular}
		\end{table}
		
		The parameter $\nu$ plays the role of an inverse Planck constant, as in Berezin's quantization~\citep{berezin1974}. For large $\nu$ the states are sharply localized and nearly orthogonal unless the points nearly coincide, while for small $\nu$ they overlap strongly. The purity $\operatorname{Tr}\rho^2=N^{-2}E_\nu$ equals $1/N$ for $N$ mutually orthogonal states and $1$ when all states coincide. By Proposition~\ref{prop:flows}(ii), swarm (b) increases the purity in $H_{\beta\nu}$.
		
		For $\nu>m$ the coherent states resolve the identity,
		\[
		c_\nu\int_{\D^m}|e_w\rangle\langle e_w|\,d\lambda(w)=I,\qquad d\lambda=\frac{dV}{(1-|w|^2)^{m+1}},\qquad c_\nu=\frac{\Gamma(\nu)}{\pi^m\Gamma(\nu-m)},
		\]
		which follows from the reproducing property of $H_\nu$. They therefore define a measurement whose outcomes are points of the ball, the analogue of heterodyne detection.
		
		\subsection{Link functions}\label{app:links}
		
		\begin{proposition}\label{prop:born}
			Let $\nu>m$. (i) In the state $e_a$, the outcome of the coherent-state measurement has density $c_\nu|\ip{e_w}{e_a}|^2=c_\nu k(a,w)^\nu$ with respect to $d\lambda$. This is the isometry-equivariant family $\mathrm{HolNat}_m(a,\nu)$. (ii) For the Berezin--Fermi--Dirac link $\operatorname{logit}p=\beta(\tau-\varphi)$,
			\[
			p=\frac{F_\beta}{F_\beta+e^{-\beta\tau}},\qquad F_\beta=|\ip{e^{(\beta)}_z}{e^{(\beta)}_w}|^2,
			\]
			where $e^{(\beta)}$ are the coherent states of $H_\beta$. (iii) The softmax probability of the diastasis loss is the normalized coherent-state overlap score $P(v\mid u)=F_\nu(u,v)/\sum_{v'\in C_u}F_\nu(u,v')$ over the candidate set $C_u$. Because the coherent states need not be orthogonal, this normalization does not by itself define a projective measurement with mutually exclusive outcomes.
		\end{proposition}
		\begin{proof}
			(i) is Born's rule for the measurement above, and $k(a,w)^\nu=|\ip{e_a}{e_w}|^2$. The density of $\mathrm{HolNat}_m(a,s)$ is proportional to $k(a,w)^s$, so the two coincide for $s=\nu$. (ii) $e^{-\beta\varphi}=k^\beta=F_\beta$, so $p=1/(1+e^{-\beta\tau}/F_\beta)$. (iii) $e^{-D_\nu}=F_\nu$, and the final normalization defines a categorical ranking model.
		\end{proof}
		
		The BFD link is the maximum-entropy random graph on fixed positions with independent edges $A_{ij}\sim\mathrm{Bernoulli}(p_{ij})$, a prescribed expected number of edges and a prescribed expected energy $\sum_{i<j}p_{ij}\varphi_{ij}$. With Lagrange multipliers $\beta\tau$ and $-\beta$, stationarity of the entropy gives $\operatorname{logit}p_{ij}=\beta(\tau-\varphi_{ij})$. This is the Fermi--Dirac occupation of a level of energy $\varphi_{ij}$ at chemical potential $\tau$ and inverse temperature $\beta$, as in the hyperbolic random graphs of \citet{krioukov2010}, where the energy is the distance itself. With $\varphi$ in place of the distance, $e^{-\beta\varphi}$ is the Berezin kernel of $H_\beta$, hence the name. By part (ii), $p$ is a saturating function of the coherent-state fidelity: $p\approx e^{\beta\tau}F_\beta$ when $F_\beta\ll e^{-\beta\tau}$, and $p=1/(1+e^{-\beta\tau})$ for coinciding states. The Born link uses the transition probability directly, $p_{ij}=F_\nu(z_i,z_j)$. It is symmetric, equals $1$ for coinciding nodes and needs no additional parameters, but it is not an exact limit of the BFD link. Both Bernoulli links are fitted by maximizing $\sum_{(i,j)\in E}\log p_{ij}+\sum_{(i,j)\notin E}\log(1-p_{ij})$.
		
		The diastasis link instead models a ranking experiment for each observed edge (Section~\ref{sec:emb}). Its softmax is the Boltzmann distribution over candidates with energy $\varphi$ at inverse temperature $\nu$. It is invariant under multiplying all candidate scores of a node by a common factor, so it models relative neighbour choices rather than absolute edge probabilities. Replacing $D_\nu$ by the distance recovers the ranking construction of \citet{nickel2017}.
		
		\subsection{The holomorphic barycenter as a maximum-likelihood state}
		\begin{proposition}\label{prop:mle}
			Let $\xi_1,\dots,\xi_N\in\D^m$ and $\nu>m$. The holomorphic barycenter $a^*$, the minimizer of $M_m(a)=-\sum_k\log(1-|m_a(\xi_k)|^2)$, is
			\[
			a^*=\arg\min_a\sum_kD_\nu(a,\xi_k)=\arg\max_a\prod_kF_\nu(a,\xi_k),
			\]
			the coherent state with the largest geometric-mean fidelity to the ensemble, and the maximum-likelihood estimate of the state $e_a$ from $N$ independent outcomes $\xi_k$ of the coherent-state measurement. It does not depend on $\nu$, and it is characterized by $\sum_km_{a^*}(\xi_k)=0$.
		\end{proposition}
		\begin{proof}
			$M_m(a)=\sum_k\varphi(a,\xi_k)=\nu^{-1}\sum_kD_\nu(a,\xi_k)$, and by Proposition~\ref{prop:born}(i) the log-likelihood of the outcomes is $N\log c_\nu-\sum_kD_\nu(a,\xi_k)$. By \eqref{eq:gradphi}, $\operatorname{grad}M_m(a)=2(s_a^2P_a+s_aQ_a)\sum_km_a(\xi_k)$, and the factor in front is invertible.
		\end{proof}
		
		For comparison, the Lorentzian centroid maximizes the harmonic mean of the fidelities $F_1$, and the modes of the Husimi function maximize their arithmetic mean. The characterization $\sum_km_{a^*}(\xi_k)=0$ says that the ensemble, transported to the origin by $m_{a^*}$, has vanishing linear mean. This is the sense in which the attention average $M_i$ of \eqref{eq:attn} measures the displacement from a weighted barycenter.
		
		\subsection{Swarms and the experiments in quantum terms}
		Each particle $z_i(t)$ corresponds to a coherent state $\psi_i(t)=e_{z_i(t)}$, so a swarm is a system of $N$ Schr\"odinger equations for coherent states. If all particles follow the same infinitesimal automorphism, all states evolve by one unitary propagator. The spectrum of $\rho$, and in particular its purity, is then conserved. This is the quantum form of the fact that global coupling cannot cluster, since clustering changes the spectrum from a mixed state towards a state of small rank. With pairwise couplings, each state has its own Hamiltonian, which depends on the other states. For the attention swarms, particle $i$ follows the gradient of the Husimi function $Q_\rho(z_i)$ of the other states, or of $\log Q_\rho$ with softmax weights. This is a coherent-state version of imaginary-time evolution, and it purifies the ensemble. The network swarm moves each state towards the maximum-likelihood coherent state of its neighbours (Proposition~\ref{prop:mle}). Near consensus its dynamics is linear and evolves by the random-walk matrix of the network, which is why its angular readout reproduces spectral clustering.
		
		Under the Born link, the expected degree of node $i$ is $N\,Q_\rho(z_i)-1$, so it grows with the overlap of the node's state with the rest of the ensemble. This is consistent with hubs lying near the centre of the PolBlogs embedding (Figure~\ref{fig:pb}). The spectrum of $\rho$ ($\nu=2$) also tracks clustering in the disc. Along swarm (b), the effective rank $\exp(-\sum_k\lambda_k\log\lambda_k)$ falls from $33.2$ for the learned embedding to $1.8$ at the two-cluster step selected by the label-free rule, and to $1$ at consensus. Swarm (a) with M\"obius LayerNorm settles at an effective rank of $2.2$. For two equally weighted clusters, the eigenvalues $\frac12(1\pm\sqrt F)$ measure the overlap $F$ between the cluster states. The spectrum can therefore indicate cluster structure without labels, although using it for stopping remains to be tested.
		
		\paragraph{A threshold for clustering.} In swarm (b) the effective exponent is $\nu_{\mathrm{eff}}=\beta\nu$. The coherent states of $H_{\nu_{\mathrm{eff}}}$ have the invariant resolution of the identity, and the corresponding HolNat density is normalizable, exactly when $\nu_{\mathrm{eff}}>m$. We conjecture that below this threshold the swarm purifies globally rather than passing through a two-cluster stage. The runs of Table~\ref{tab:cd} are consistent with $\nu_{\mathrm{eff}}>m$ being necessary but not sufficient. Both runs below the threshold ($\D^2$ with $c=5$, $\nu_{\mathrm{eff}}\approx1.5$, and $\D^5$ with $c=10$, $\nu_{\mathrm{eff}}\approx0.7$) collapsed without a two-cluster stage. Above it, the disc and $\D^2$ clustered at $\nu_{\mathrm{eff}}\approx3$ and the disc at $\nu_{\mathrm{eff}}\approx6$. The disc just above the threshold ($c=5$, $\nu_{\mathrm{eff}}\approx1.5$) and $\D^5$ with $c=80$ ($\nu_{\mathrm{eff}}\approx5.5$) did not cluster. The $\D^5$ embedding is already almost maximally mixed at $\nu=6$ (effective rank $1221$ of $1222$), which may explain the absence of a two-cluster stage there.
		
		\section{Glossary: tools for machine learning in the Bergman ball}\label{app:glossary}
		
		We collect the main objects used in this paper. Throughout, $\D^m$ carries the Bergman metric with potential $-\log(1-|z|^2)$, $k(z,w)=1-|m_w(z)|^2$, and $\nu>0$.
		
		\begin{itemize}
			\item \textbf{Bergman swarms.} Systems of ODEs $\dot z_i=V_i(z_1,\dots,z_N)$ on $(\D^m)^N$ that commute with the diagonal action of $\mathrm{Aut}(\D^m)$. If all particles follow one infinitesimal automorphism, the swarm moves by a curve in $\mathrm{Aut}(\D^m)$ and preserves all mutual distances. Pairwise, distance-dependent couplings, such as the M\"obius attention \eqref{eq:attn}, allow embedding and clustering. Their counterparts in the real hyperbolic ball are the \emph{Poincar\'e swarms}.
			\item \textbf{Coherent states (normalized Bergman kernels).} The unit vectors $e_w=K_\nu(\cdot,w)/\sqrt{K_\nu(w,w)}$ of $H_\nu$, with $K_\nu(z,w)=(1-\ip{z}{w})^{-\nu}$. For $\nu=m+1$ they are the normalized Bergman kernels in the usual sense. They are the Perelomov coherent states of $SU(m,1)$ and transform under automorphisms by $\pi(\phi)e_w=e^{i\theta}e_{\phi(w)}$.
			\item \textbf{Berezin kernel.} $B_\nu(z,w)=|K_\nu(z,w)|^2/(K_\nu(z,z)K_\nu(w,w))=|\ip{e_z}{e_w}|^2=k(z,w)^\nu$. It is invariant under automorphisms, equals $1$ on the diagonal and decays like $e^{-2\nu d_B}$. It is the transition probability between coherent states, the Born link, and the attention weight of swarm (b) (with exponent $\beta\nu$).
			\item \textbf{Calabi's diastasis.} $D_\nu(z,w)=-\log B_\nu(z,w)=\nu\varphi(z,w)=2\nu\log\cosh d_B(z,w)$, the potential-independent function introduced by \citet{calabi1953}. It interpolates between $\nu d_B^2$ and $2\nu d_B$, and it is the energy in the diastasis loss and in the softmax attention.
			\item \textbf{Holomorphic barycenter.} For points $\xi_1,\dots,\xi_N$ and weights $w_k\ge0$, not all zero, the minimizer of $a\mapsto\sum_kw_k\varphi(a,\xi_k)=-\sum_kw_k\log(1-|m_a(\xi_k)|^2)$~\citep{jacimovickalaj2024}. It exists and is unique because $\varphi(\cdot,\xi)$ is strictly geodesically convex, and it is equivariant under automorphisms. By \eqref{eq:gradphi} it is characterized by $\sum_kw_km_a(\xi_k)=0$. It is the maximum-likelihood coherent state of the ensemble (Proposition~\ref{prop:mle}), and the M\"obius-attention update moves each particle towards a weighted holomorphic barycenter (Section~\ref{sec:cd}).
			\item \textbf{M\"obius LayerNorm.} A normalization step for swarms, by analogy with layer normalization in transformers. It first recentres the configuration by the automorphism $m_b$ that sends its holomorphic barycenter $b$ to the origin, which is an isometry. It then applies the geodesic dilation $z\mapsto\tanh(\lambda\operatorname{artanh}|z|)\,z/|z|$, with $\lambda$ chosen so that the median hyperbolic radius takes a prescribed value. The dilation is not an isometry. It keeps the configuration at a fixed scale and prevents collapse to consensus.
			\item \textbf{BFD link.} The Bernoulli link $\operatorname{logit}p=\beta(\tau-\varphi)$, i.e.\ $p=1/(1+e^{\beta(\varphi-\tau)})$, the maximum-entropy random graph with prescribed expected edge count and energy. Equivalently, $p=B_\beta/(B_\beta+e^{-\beta\tau})$ is a saturating function of the Berezin kernel (Appendix~\ref{app:links}).
			\item \textbf{Berezin transform of an operator.} For a bounded operator $T$ on $H_\nu$, its Berezin transform (covariant symbol) is the function $\widetilde T(z)=\ip{T e_z}{e_z}$ on $\D^m$. It is equivariant, $\widetilde{\pi(\phi)^*T\pi(\phi)}=\widetilde T\circ\phi$, and it determines $T$. The Husimi function $Q_\rho(z)=\widetilde\rho(z)=\frac1N\sum_jB_\nu(z,z_j)$ is the Berezin transform of the density operator. It is a kernel density estimate of the configuration with the Berezin kernel.
			\item \textbf{Berezin integral transform of a function.} For $\nu>m$ and a bounded function $f$ on $\D^m$,
			\[
			(\mathcal B_\nu f)(z)=c_\nu\int_{\D^m}f(w)\,B_\nu(z,w)\,d\lambda(w),
			\]
			with $c_\nu$ and $d\lambda$ as in Appendix~\ref{app:quantum}. It is the Berezin transform of the Toeplitz operator $T_f=c_\nu\int f(w)\,|e_w\rangle\langle e_w|\,d\lambda(w)$, satisfies $\mathcal B_\nu1=1$ and commutes with automorphisms. It smooths $f$ at the scale $d_B\sim\nu^{-1/2}$ and tends to the identity as $\nu\to\infty$, the semiclassical limit of Berezin's quantization~\citep{berezin1974}. Applied to the empirical measure of a configuration, it gives $c_\nu$ times the Husimi function.
			\item \textbf{Busemann function and Poisson--Szeg\H{o} kernel.} For a boundary point $\zeta\in\partial\D^m$,
			\[
			b_\zeta(z)=\lim_{w\to\zeta}\bigl(d_B(z,w)-d_B(0,w)\bigr)=\frac12\log\frac{|1-\ip{z}{\zeta}|^2}{1-|z|^2}
			\]
			is the hyperbolic ``height'' of $z$ relative to the ideal point $\zeta$. It is the renormalized limit of the diastasis, $D_\nu(z,w)-D_\nu(0,w)\to2\nu\,b_\zeta(z)$ as $w\to\zeta$. Moreover, $e^{-2m\,b_\zeta(z)}=\bigl((1-|z|^2)/|1-\ip{z}{\zeta}|^2\bigr)^m$ is the Poisson--Szeg\H{o} kernel of the ball~\citep{rudin1980}, which underlies the boundary readout of Section~\ref{sec:ps}. Busemann functions score points against ideal boundary points, which makes them natural for hierarchies whose top-level classes sit at infinity.
		\end{itemize}
		
	\end{appendices}
	
	\bibliographystyle{sn-apacite}
	\bibliography{references}
	
	\clearpage
	

\section*{Supplementary material}

# Supplementary Material for “Beyond real hyperbolic space: network representation learning in the Bergman ball”


Vladimir Jaćimović[1], Zinaid Kapić[2,3,*], Vehid Kurtić[1,4]

[1]Faculty of Natural Sciences and Mathematics, University of Montenegro, Cetinjski put bb., 81000 Podgorica, Montenegro
[2]Faculty of Engineering, University of Rijeka, Rijeka, Croatia
[3]Faculty of Technical Engineering, University of Bihać, Bihać, Bosnia and Herzegovina
[4]Faculty of Philosophy, University of Zenica, 72000 Zenica, Bosnia and Herzegovina

E-mails: vladimirj@ucg.ac.me; zkapic@uniri.hr; vehid.kurtic@unze.ba
[*]Corresponding author: Zinaid Kapić, zkapic@uniri.hr



This supplement provides implementation details, full experimental grids, run statistics and additional results for the static and temporal experiments. It includes the synthetic benchmark stages, high-school contact experiments, comparisons with spectral and memory-based baselines, network characteristics and step-size sensitivity checks. Further exploratory analyses cover matched-geometry class recovery, next-window prediction on additional networks and Poisson–Szegő boundary-feature clustering. Sections, equations, tables and figures are numbered with an S prefix.


## Contents



# S1 Implementation details and hyperparameters of the temporal experiments

| Item | Setting |
| --- | --- |
| Geometry | Bergman ball $\mathbb{D}^m$, $m \in \{1, 2, 3\}$, holomorphic sectional curvature $-4$; $\nu = m + 1$; double precision |
| Loss | diastasis ranking loss (main article) with Möbius prior $s_0 = 1$; soft-coupling version of the ranking objective for plastic swarms |
| Swarm step | $z_i \leftarrow z_i - \eta \, \mathrm{grad}_{z_i} \, \mathcal{L}$, $\eta = 0.03$ (Riemannian gradient, implemented by metric-preconditioning the coordinate derivatives); displacement capped at 0.05 (hyperbolic length), cap annealed geometrically to 0.005 over the last 40% of the steps of each run (each snapshot's run for warm starts); projection into the ball |
| Initial fit | 2000 steps from Gaussian positions, s.d. 0.01, on the first snapshot; shared by all methods of a run |
| Refit | 2000 steps from a fresh Gaussian start per snapshot; seeds of refits fixed per snapshot and seed |
| Alignment | recentre both configurations (iterated involutions until $\sum_i z_i = 0$), then the unitary $U$ (or $U$ composed with conjugation) minimising $\sum_i \lvert U z_i - w_i \rvert^2$ via an SVD of $\sum_i w_i z_i^*$; fitted on nodes shared by the two snapshots |
| Warm start | $S$ steps per snapshot from the previous configuration; on the high school only active students move; a student seen for the first time starts at $0.9\times$ the mean position of its already seen neighbours (or near the origin) |
| Temporal prior | $\gamma \sum_i D_\nu(z_i(t), z_i(t-1))$, $\gamma \in \{0, 0.1, 0.3, 1\}$ |
| Plastic couplings | $S$ initialised to the first window's adjacency; one update per window on pairs of active students; then 100 (or 300) steps on all students seen so far; $p = \min(1, c \, e^{-D_\nu})$, where $c$ is the ratio of the observed contact density to the mean unscaled overlap over active pairs, computed before clipping (the mean after clipping need not equal the density exactly); geometric Hebbian $\eta_g = 0.5$ |
| Readouts | communities: $K$-means ($n_{\text{init}} = 10$) on angular directions of the recentred configuration ($K = 3$ synthetic; 9 classes, 3 fields on the high school); links: $-\varphi$ |
| Baselines | Louvain (networkx, default resolution); regularized spectral clustering with $\tau =$ mean degree, 9 eigenvectors, row-normalised; Adamic–Adar on the current window |

Table S1: Hyperparameters and implementation choices for the temporal experiments. Warm-start step counts and plasticity rates are reported as grids; memory-based graph predictors are tuned on the earlier days as detailed below.

# S2 Synthetic benchmark: details and additional results

## S2.1 Generator

Nodes have native polar coordinates $(r_i, \theta_i)$ in the hyperbolic plane of curvature $-1$. Radii in $[0, R]$ have density $\alpha \sinh(\alpha r)/(\cosh \alpha R - 1)$, $\alpha = 0.75$ (power-law degrees with exponent $2\alpha + 1 = 2.5$). Each node belongs to one of $K = 3$ communities with angular centres $2\pi k/3$, and $\theta_i$ is drawn from a von Mises distribution of concentration 6 around its centre. Edges follow the Fermi–Dirac connection probability $p_{ij} = 1/(1 + e^{(d_{ij}-R)/2T_{\mathrm{FD}}})$, $T_{\mathrm{FD}} = 0.3$, with $R$ calibrated by bisection to a mean degree of 12 ($R \approx 11.0$ for $N = 400$). Link noise is quenched: each pair has a fixed threshold $u_{ij} \sim U(0, 1)$, and $(i, j)$ is an edge while $u_{ij} < p_{ij}(t)$; a fraction (default 0.05%) of thresholds is redrawn per snapshot. In every snapshot each node moves by a random displacement of hyperbolic length $\approx \varepsilon$ (radial and angular components), and each node not already migrating starts, with probability 0.5%, to move along the shorter arc to another community centre over 5 snapshots. Embedding coordinates live in the Bergman ball; on the totally geodesic disc $d_B = d/2$, and the true point of node $i$ is $\tanh(r_i/2)e^{i\theta_i}$.

## S2.2 Metrics

*MAP*: mean average precision of ranking each node's true neighbours in $G_t$ by $-\varphi$. *Distance recovery*: Spearman correlation between true hyperbolic and estimated Bergman distances over all pairs (invariant under isometries, so no alignment is needed). *Community ARI*: angular 3-means against the true communities. *New-edge AUC*: edges of $G_{t+1}$ absent from $G_t$ against non-edges of both. *Migrant AUC*: nodes whose community changed within the last 5 snapshots are positives; the score is the angular displacement of the node over those snapshots, measured in the method's own coordinates (aligned refits: after alignment; unaligned refits: raw). *Per-node distance recovery*: Spearman correlation of true and estimated distances from one node to all others, averaged over migrants or over the other nodes.

## S2.3 Run statistics

| Stage | Ball | $\varepsilon$ | noise | refresh | migr. | seeds | churn | $\bar{k}$ | warm 20 | warm 100 | warm 300 | refit |
|---|---|---|---|---|---|---|---|---|---|---|---|---|
| A | $\mathbb{D}^1$ | 0.05 | 0 | 0.05% | 0.5% | 5 | 6.8% | 12.0 | 28 | 41 | 69 | 319 |
| A | $\mathbb{D}^2$ | 0.05 | 0 | 0.05% | 0.5% | 5 | 6.8% | 12.0 | 30 | 44 | 76 | 336 |
| A | $\mathbb{D}^3$ | 0.05 | 0 | 0.05% | 0.5% | 5 | 6.8% | 12.0 | 31 | 46 | 82 | 372 |
| B | $\mathbb{D}^2$ | 0.05 | 0 | 0.50% | 0.5% | 3 | 7.2% | 12.0 | – | 46 | – | 348 |
| B | $\mathbb{D}^2$ | 0.05 | 0 | 2.00% | 0.5% | 3 | 7.9% | 12.0 | – | 44 | – | 349 |
| B2 | $\mathbb{D}^2$ | 0.05 | 0.1 | 0.05% | 0.5% | 3 | 7.0% | 12.0 | – | 41 | – | 311 |
| B2 | $\mathbb{D}^2$ | 0.05 | 0.3 | 0.05% | 0.5% | 3 | 7.0% | 12.0 | – | 41 | – | 317 |
| C | $\mathbb{D}^2$ | 0.025 | 0 | 0.05% | 0.5% | 3 | 5.8% | 12.0 | 32 | 45 | 77 | 329 |
| C | $\mathbb{D}^2$ | 0.1 | 0 | 0.05% | 0.5% | 3 | 9.4% | 12.0 | 27 | 40 | 71 | 314 |
| C | $\mathbb{D}^2$ | 0.2 | 0 | 0.05% | 0.5% | 3 | 14.3% | 12.0 | 28 | 40 | 72 | 318 |
| D | $\mathbb{D}^1$ | 0.05 | 0 | 0.05% | 0.0% | 3 | 2.4% | 12.0 | – | 30 | 54 | 255 |

Table S2: Synthetic runs: settings, number of seeds, measured churn (fraction of edges changing per snapshot), mean degree, and recorded wall-clock seconds for the respective methods (including compilation overhead).

## S2.4 Stage B: link-threshold refresh

Stage B redraws 0.5% or 2% of the link thresholds per snapshot, intended as an independent source of edge noise. It barely adds noise (churn 7.2% and 7.9% against 6.8%; Table S2), because almost all pairs have connection probability near 0 or 1 and a redrawn threshold rarely changes the edge. The results (Table S3) are therefore close to stage A; this is why the paper uses observation noise (stage B2) instead. Two observations are nevertheless consistent with the paper: the warm start keeps

a large advantage in migrant detection (0.94–0.96 vs 0.70–0.74), and the temporal prior slightly lowers MAP without clear benefit when noise is low.

| Refresh | Method | $\gamma$ | MAP | Dist. recovery | Comm. ARI | New-edge AUC | Migrant AUC |
|---|---|---|---|---|---|---|---|
| 0.5% | warm, 100 | 0 | $0.912 \pm 0.008$ | $0.761 \pm 0.023$ | $0.77 \pm 0.09$ | $0.771 \pm 0.030$ | $0.949 \pm 0.006$ |
| 0.5% | warm, 100 | 0.1 | $0.910 \pm 0.010$ | $0.758 \pm 0.024$ | $0.76 \pm 0.10$ | $0.769 \pm 0.030$ | $0.944 \pm 0.014$ |
| 0.5% | warm, 100 | 0.3 | $0.903 \pm 0.012$ | $0.753 \pm 0.027$ | $0.76 \pm 0.11$ | $0.769 \pm 0.030$ | $0.960 \pm 0.005$ |
| 0.5% | warm, 100 | 1 | $0.887 \pm 0.015$ | $0.743 \pm 0.028$ | $0.75 \pm 0.11$ | $0.754 \pm 0.039$ | $0.943 \pm 0.012$ |
| 0.5% | refit + align | – | $0.938 \pm 0.006$ | $0.746 \pm 0.013$ | $0.76 \pm 0.04$ | $0.823 \pm 0.012$ | $0.738 \pm 0.012$ |
| 0.5% | refit, no align | – | $0.938 \pm 0.006$ | $0.746 \pm 0.013$ | $0.76 \pm 0.04$ | $0.823 \pm 0.012$ | $0.498 \pm 0.035$ |
| 2% | warm, 100 | 0 | $0.910 \pm 0.009$ | $0.761 \pm 0.024$ | $0.77 \pm 0.10$ | $0.792 \pm 0.033$ | $0.941 \pm 0.018$ |
| 2% | warm, 100 | 0.1 | $0.907 \pm 0.009$ | $0.759 \pm 0.021$ | $0.78 \pm 0.10$ | $0.791 \pm 0.031$ | $0.948 \pm 0.016$ |
| 2% | warm, 100 | 0.3 | $0.900 \pm 0.014$ | $0.754 \pm 0.026$ | $0.77 \pm 0.11$ | $0.786 \pm 0.033$ | $0.933 \pm 0.025$ |
| 2% | warm, 100 | 1 | $0.884 \pm 0.018$ | $0.743 \pm 0.027$ | $0.75 \pm 0.11$ | $0.772 \pm 0.035$ | $0.936 \pm 0.017$ |
| 2% | refit + align | – | $0.938 \pm 0.004$ | $0.743 \pm 0.013$ | $0.75 \pm 0.05$ | $0.837 \pm 0.012$ | $0.702 \pm 0.068$ |
| 2% | refit, no align | – | $0.938 \pm 0.004$ | $0.743 \pm 0.013$ | $0.75 \pm 0.05$ | $0.837 \pm 0.012$ | $0.499 \pm 0.049$ |

Table S3: Stage B in $\mathbb{D}^2$ ($\varepsilon = 0.05$), 3 seeds; warm start with 100 steps.

# S3 High school: details and additional results

## S3.1 Data processing

Records (`t i j Ci Cj`, 20 s resolution, Unix time) are converted to local time (UTC+1). Hourly windows are the (day, hour) pairs containing at least one record (41 windows over 2–6 December 2013); daily windows are the five days. Within a window an edge is at least one record; students with at least one edge are active. Classes: 2BIO1–3 (biology), MP, MP*1, MP*2 (mathematics–physics), PC, PC*, PSI* (physics–chemistry and engineering; grouped as one field as in the paper).

## S3.2 Per-window baselines

| Per-window baseline (hourly) | mean | median | min | max |
| --- | ---: | ---: | ---: | ---: |
| Louvain class ARI | 0.618 | 0.634 | 0.380 | 0.829 |
| Louvain field ARI | 0.290 | 0.289 | 0.133 | 0.448 |
| Louvain no. of communities | 20.756 | 19.000 | 9.000 | 44.000 |
| AUC, contact in current window | 0.809 | 0.786 | 0.704 | 0.960 |
| AUC, cumulative history | 0.908 | 0.916 | 0.758 | 0.982 |
| AUC new pairs, cumulative history | 0.855 | 0.862 | 0.629 | 0.965 |
| AUC, Adamic–Adar | 0.740 | 0.732 | 0.609 | 0.872 |
| AUC new pairs, Adamic–Adar | 0.676 | 0.660 | 0.563 | 0.854 |

Table S4: Graph baselines per hourly window (over the 41 windows; AUCs over the 40 window pairs). Louvain finds many small communities in sparse hours, which limits its class ARI.

# S4 Plastic couplings: derivations

**Proposition S1** (soft couplings reduce to the ranking loss)**.** *If $S \in \{0, 1\}^{N \times N}$ is the adjacency matrix $A$, the soft-coupling loss (defined in the main article) equals the ranking loss (defined in the main article).*

*Proof.* With $S = A$ the outer sum runs over edges $(u, v)$. Inside the logarithm, $(1 - S_{uw})$ retains exactly the non-neighbours $w \neq u$; self-pairs are excluded in both implementations. The term $w = v$ is absent because $S_{uv} = 1$, and the prior is unchanged. $\square$

Numerically ($N = 40$, $\mathbb{D}^2$): loss difference 0, gradient difference $3.6 \times 10^{-15}$.

**Proposition S2** (delta rule and the Bernoulli gradient)**.** *For $A_{uv} \sim \mathrm{Bernoulli}(\sigma(\theta_{uv}))$, $\theta_{uv} = \beta(\tau - \varphi(z_u, z_v))$, the log-likelihood $\ell = \sum_{u<v} A_{uv} \log \sigma(\theta_{uv}) + (1 - A_{uv}) \log(1 - \sigma(\theta_{uv}))$ has gradient*

$$\nabla_z \ell = -\beta \sum_{u<v} (A_{uv} - p_{uv}) \, \nabla_z \varphi(z_u, z_v), \qquad p_{uv} = \sigma(\theta_{uv}).$$

*Proof.* $\partial_\theta [A \log \sigma(\theta) + (1 - A) \log(1 - \sigma(\theta))] = A(1 - \sigma) - (1 - A)\sigma = A - \sigma$, and $\nabla_z \theta_{uv} = -\beta \nabla_z \varphi(z_u, z_v)$. $\square$

The Bernoulli log-likelihood gradient contains the residual $A_{uv} - p_{uv}$: under-predicted contacts favour decreasing $\varphi$, while over-predicted contacts favour increasing it. The delta rule $S \leftarrow \mathrm{clip}(S + \varepsilon(A - p), 0, 1)$ uses an analogous prediction residual to update the *couplings*, not the node coordinates. Unlike the data-Hebbian rule, it has no multiplicative forgetting factor and therefore does not implement exponential decay of past residuals. Moreover, the update uses the calibrated, clipped overlap score $p = \min(1, c \, e^{-D_\nu})$ rather than the logistic probability in the proposition; it is not a gradient step of that Bernoulli likelihood with respect to $S$. Because $S \geq 0$, repulsive effects arise from the ranking-loss normalization, not from negative couplings.

**Step count as memory (heuristic).** For a smooth loss and small steps, $S$ steps of gradient descent from $z_0$ approximate the minimiser of $\mathcal{L}(z) + \frac{1}{2\eta S} \|z - z_0\|^2$ along the early part of the path (for a quadratic $\mathcal{L}$ the two coincide to first order in $\eta S$). Fewer steps correspond to a stronger proximal pull to the previous configuration, i.e. a longer memory. The capped, Riemannian steps of the swarm make this only qualitative.

# S5 Comparisons under published protocols and at equal dimension: full grids

## S5.1 BenchTGC protocol: readout variants

| Ball | readout | NMI | ARI |
|---|---|---|---|
| $\mathbb{D}^1$ | raw | $0.913 \pm 0.026$ | $0.894 \pm 0.047$ |
| $\mathbb{D}^1$ | tangent | $0.896 \pm 0.030$ | $0.870 \pm 0.047$ |
| $\mathbb{D}^1$ | angular | $0.914 \pm 0.019$ | $0.902 \pm 0.023$ |
| $\mathbb{D}^2$ | raw | $0.960 \pm 0.010$ | $0.955 \pm 0.012$ |
| $\mathbb{D}^2$ | tangent | $0.958 \pm 0.010$ | $0.951 \pm 0.012$ |
| $\mathbb{D}^2$ | angular | $0.957 \pm 0.010$ | $0.951 \pm 0.012$ |
| $\mathbb{D}^3$ | raw | $0.980 \pm 0.005$ | $0.978 \pm 0.005$ |
| $\mathbb{D}^3$ | tangent | $0.980 \pm 0.006$ | $0.979 \pm 0.006$ |
| $\mathbb{D}^3$ | angular | $0.979 \pm 0.005$ | $0.977 \pm 0.005$ |

Table S5: $K$-means ($K = 9$) on the whole-week swarm embeddings: raw ball coordinates, tangent coordinates at the barycentre (log map) and angular directions. Mean $\pm$ s.d. over 6 embeddings, each with 10 $K$-means seeds. The readout changes ARI by less than 0.03.

## S5.2 Memory-based contact prediction

The score of a pair for window $t+1$ is $M_t(u, v)$ with $M_t = e^{-\beta \Delta_t} M_{t-1} + X_t$, where $X_t$ is the binary adjacency or the contact counts of window $t$ and $\Delta_t$ is 1 (decay per window) or the number of real hours since the previous window (so that overnight gaps decay as well). The neighbour variant adds $\lambda\,(\hat{M}\hat{M})_{uv}/\max(\hat{M}\hat{M})$ with $\hat{M} = M/\max M$. Grid: $\beta \in \{0, 0.05, 0.1, 0.2, 0.35, 0.5, 0.7, 1, 1.5, 2.5\}$, both decay clocks, binary/counts, $\lambda \in \{0, 0.1, 0.3, 1\}$ (160 configurations), tuned on days 1–2.

| Decay per | memory of | $\lambda$ | best $\beta$ (AUC) | train AUC | best $\beta$ (new) | train AUC new |
|---|---|---|---|---|---|---|
| windows | binary | 0.0 | 0.2 | 0.833 | 0.05 | 0.723 |
| windows | binary | 0.1 | 0.1 | 0.923 | 0.1 | 0.885 |
| windows | binary | 0.3 | 0.2 | 0.923 | 0.1 | 0.885 |
| windows | binary | 1.0 | 0.2 | 0.923 | 0.1 | 0.885 |
| windows | counts | 0.0 | 0.35 | 0.834 | 0.1 | 0.722 |
| windows | counts | 0.1 | 0.35 | 0.922 | 0.35 | 0.882 |
| windows | counts | 0.3 | 0.35 | 0.922 | 0.35 | 0.882 |
| windows | counts | 1.0 | 0.35 | 0.921 | 0.35 | 0.881 |
| real hours | binary | 0.0 | 0.05 | 0.833 | 0.05 | 0.722 |
| real hours | binary | 0.1 | 0.05 | 0.923 | 0.05 | 0.884 |
| real hours | binary | 0.3 | 0.05 | 0.923 | 0.05 | 0.885 |
| real hours | binary | 1.0 | 0.05 | 0.922 | 0.05 | 0.885 |
| real hours | counts | 0.0 | 0.1 | 0.834 | 0.05 | 0.722 |
| real hours | counts | 0.1 | 0.1 | 0.922 | 0.05 | 0.882 |
| real hours | counts | 0.3 | 0.1 | 0.922 | 0.05 | 0.881 |
| real hours | counts | 1.0 | 0.1 | 0.920 | 0.05 | 0.880 |

Table S6: Best decay rate and training AUC (days 1–2) for each variant. The neighbour term ($\lambda > 0$) is the decisive ingredient; counts vs binary and the decay clock matter little.

| Method | selected parameters | test AUC | test AUC new |
|---|---|---:|---:|
| memory (tuned decay) – tuned for AUC | $\beta = 0.35$, windows, counts, $\lambda = 0.0$ | 0.913 | 0.851 |
| memory (tuned decay) – tuned for AUC new pairs | $\beta = 0.05$, windows, binary, $\lambda = 0.0$ | 0.913 | 0.854 |
| memory + neighbours (tuned) – tuned for AUC | $\beta = 0.2$, windows, binary, $\lambda = 0.3$ | 0.953 | 0.930 |
| memory + neighbours (tuned) – tuned for AUC new pairs | $\beta = 0.1$, windows, binary, $\lambda = 1.0$ | 0.954 | 0.935 |
| data-Hebbian, $\varepsilon = 0.1$ | (3 runs) | 0.947 | 0.928 |
| data-Hebbian, $\varepsilon = 0.3$ | (3 runs) | 0.947 | 0.923 |
| data-Hebbian, $\varepsilon = 0.6$ | (3 runs) | 0.938 | 0.905 |
| data-Hebbian, $\varepsilon = 0.3$, 300 steps | (3 runs) | 0.947 | 0.923 |
| geometric Hebbian, $\varepsilon = 0.3$ | (3 runs) | 0.949 | 0.929 |
| Hebbian/anti-Hebbian, $\varepsilon = 0.1$ | (3 runs) | 0.944 | 0.924 |
| Hebbian/anti-Hebbian, $\varepsilon = 0.3$ | (3 runs) | 0.949 | 0.930 |
| decayed contact history, $\varepsilon = 0.1$ | (1 run) | 0.913 | 0.854 |
| decayed contact history, $\varepsilon = 0.3$ | (1 run) | 0.913 | 0.851 |
| decayed contact history, $\varepsilon = 0.6$ | (1 run) | 0.912 | 0.850 |
| warm start, 100 steps | (3 runs) | 0.912 | 0.856 |
| warm start, 300 steps | (3 runs) | 0.899 | 0.832 |
| refit + align | (3 runs) | 0.857 | 0.758 |

Table S7: Selected baselines and all swarm variants on the test days 3–5 (26 window pairs). “existing baseline” rows are the decayed-history baselines of the plastic-couplings table in the main article restricted to the test days. Swarm rows: mean over runs (3 seeds).

### S5.3 Spectral embeddings at equal dimension

| $d$ | NMI | ARI |
|---|---:|---:|
| 2 | 0.557 | 0.362 |
| 4 | 0.783 | 0.646 |
| 6 | 0.963 | 0.953 |
| 9 | 0.994 | 0.993 |

Table S8: Static: spectral clustering of the aggregated week graph with $d$ row-normalised eigenvectors of the normalised adjacency, $K$-means $K = 9$ (10 seeds).

| $\varepsilon$ | $d$ | class ARI | AUC low-rank | AUC new low-rank | AUC eigenmap | AUC new eigenmap |
|---|---|---|---|---|---|---|
| 0.1 | 2 | 0.465 | 0.802 | 0.797 | 0.871 | 0.856 |
| 0.1 | 4 | 0.750 | 0.890 | 0.882 | 0.917 | 0.900 |
| 0.1 | 6 | 0.864 | 0.919 | 0.909 | 0.928 | 0.911 |
| 0.1 | 9 | 0.945 | 0.932 | 0.919 | 0.932 | 0.913 |
| 0.3 | 2 | 0.501 | 0.779 | 0.760 | 0.874 | 0.850 |
| 0.3 | 4 | 0.716 | 0.882 | 0.868 | 0.917 | 0.896 |
| 0.3 | 6 | 0.854 | 0.908 | 0.892 | 0.924 | 0.902 |
| 0.3 | 9 | 0.919 | 0.927 | 0.910 | 0.930 | 0.908 |
| 0.6 | 2 | 0.472 | 0.733 | 0.695 | 0.862 | 0.824 |
| 0.6 | 4 | 0.641 | 0.853 | 0.830 | 0.906 | 0.875 |
| 0.6 | 6 | 0.722 | 0.894 | 0.874 | 0.918 | 0.890 |
| 0.6 | 9 | 0.798 | 0.914 | 0.892 | 0.922 | 0.893 |
| data-Hebbian, $\varepsilon = 0.1$ | | 0.896 | 0.947 / 0.928 | | | |
| data-Hebbian, $\varepsilon = 0.3$ | | 0.906 | 0.947 / 0.923 | | | |
| data-Hebbian, $\varepsilon = 0.6$ | | 0.851 | 0.938 / 0.905 | | | |
| data-Hebbian, $\varepsilon = 0.3$, 300 steps | | 0.906 | 0.947 / 0.923 | | | |
| geometric Hebbian, $\varepsilon = 0.3$ | | 0.919 | 0.949 / 0.929 | | | |
| Hebbian/anti-Hebbian, $\varepsilon = 0.1$ | | 0.892 | 0.944 / 0.924 | | | |
| Hebbian/anti-Hebbian, $\varepsilon = 0.3$ | | 0.911 | 0.949 / 0.930 | | | |

Table S9: Hourly tracking with spectral embeddings of the decayed memory $S_t = (1 - \varepsilon)S_{t-1} + \varepsilon A_t$ restricted to active students. Class ARI over all windows; AUC on test days 3–5. Low-rank: score $\sum_{k \leq d} \lambda_k u_k u_k^\top$ of the normalised memory; eigenmap: minus the Euclidean distance between row-normalised eigenvector coordinates. Bottom rows: plastic swarms in $\mathbb{D}^2$ ($d = 4$), class ARI over all windows and AUC / AUC new on the test days.

# S6 Exploratory: a spectral readout with the Berezin kernel (negative)

Spectral clustering is the standard readout for graph embeddings, so we tried a spectral readout of the swarm embedding with the ball's own kernel: the Gram matrix $K_{ij} = e^{-\beta\varphi(z_i,z_j)}$ of the Berezin kernel ($\beta = \nu$ is the loss's exponent; it is positive definite for every $\beta > 0$), normalised as $D^{-1/2}KD^{-1/2}$, its top $q$ eigenvectors (row-normalised) and $K$-means. In quantum terms $K_{ij}$ is the fidelity of the coherent states at $z_i$ and $z_j$.

| Ball | readout | NMI | ARI |
|---|---|---:|---:|
| $\mathbb{D}^1$ | angular $K$-means (reference) | 0.914 | $0.902 \pm 0.022$ |
| $\mathbb{D}^1$ | Berezin, $\beta = 0.25\,\nu$, $q = 2$ | 0.686 | $0.502 \pm 0.057$ |
| $\mathbb{D}^1$ | Berezin, $\beta = 0.25\,\nu$, $q = 9$ | 0.932 | $0.926 \pm 0.020$ |
| $\mathbb{D}^1$ | Berezin, $\beta = 0.5\,\nu$, $q = 2$ | 0.746 | $0.596 \pm 0.045$ |
| $\mathbb{D}^1$ | Berezin, $\beta = 0.5\,\nu$, $q = 9$ | 0.934 | $0.928 \pm 0.018$ |
| $\mathbb{D}^1$ | Berezin, $\beta = 1\,\nu$, $q = 2$ | 0.843 | $0.724 \pm 0.055$ |
| $\mathbb{D}^1$ | Berezin, $\beta = 1\,\nu$, $q = 9$ | 0.929 | $0.908 \pm 0.027$ |
| $\mathbb{D}^1$ | Berezin, $\beta = 2\,\nu$, $q = 2$ | 0.832 | $0.659 \pm 0.099$ |
| $\mathbb{D}^1$ | Berezin, $\beta = 2\,\nu$, $q = 9$ | 0.917 | $0.871 \pm 0.031$ |
| $\mathbb{D}^1$ | Berezin, $\beta = 4\,\nu$, $q = 2$ | 0.750 | $0.521 \pm 0.096$ |
| $\mathbb{D}^1$ | Berezin, $\beta = 4\,\nu$, $q = 9$ | 0.712 | $0.466 \pm 0.115$ |
| $\mathbb{D}^2$ | angular $K$-means (reference) | 0.957 | $0.951 \pm 0.011$ |
| $\mathbb{D}^2$ | Berezin, $\beta = 0.25\,\nu$, $q = 4$ | 0.695 | $0.478 \pm 0.036$ |
| $\mathbb{D}^2$ | Berezin, $\beta = 0.25\,\nu$, $q = 9$ | 0.814 | $0.668 \pm 0.038$ |
| $\mathbb{D}^2$ | Berezin, $\beta = 0.5\,\nu$, $q = 4$ | 0.843 | $0.680 \pm 0.054$ |
| $\mathbb{D}^2$ | Berezin, $\beta = 0.5\,\nu$, $q = 9$ | 0.878 | $0.728 \pm 0.044$ |
| $\mathbb{D}^2$ | Berezin, $\beta = 1\,\nu$, $q = 4$ | 0.825 | $0.637 \pm 0.069$ |
| $\mathbb{D}^2$ | Berezin, $\beta = 1\,\nu$, $q = 9$ | 0.856 | $0.691 \pm 0.097$ |
| $\mathbb{D}^2$ | Berezin, $\beta = 2\,\nu$, $q = 4$ | 0.099 | $0.023 \pm 0.010$ |
| $\mathbb{D}^2$ | Berezin, $\beta = 2\,\nu$, $q = 9$ | 0.109 | $0.030 \pm 0.008$ |
| $\mathbb{D}^2$ | Berezin, $\beta = 4\,\nu$, $q = 4$ | 0.168 | $0.078 \pm 0.026$ |
| $\mathbb{D}^2$ | Berezin, $\beta = 4\,\nu$, $q = 9$ | 0.142 | $0.059 \pm 0.007$ |
| $\mathbb{D}^3$ | angular $K$-means (reference) | 0.979 | $0.977 \pm 0.005$ |
| $\mathbb{D}^3$ | Berezin, $\beta = 0.25\,\nu$, $q = 6$ | 0.776 | $0.560 \pm 0.081$ |
| $\mathbb{D}^3$ | Berezin, $\beta = 0.25\,\nu$, $q = 9$ | 0.844 | $0.696 \pm 0.066$ |
| $\mathbb{D}^3$ | Berezin, $\beta = 0.5\,\nu$, $q = 6$ | 0.847 | $0.651 \pm 0.017$ |
| $\mathbb{D}^3$ | Berezin, $\beta = 0.5\,\nu$, $q = 9$ | 0.868 | $0.695 \pm 0.087$ |
| $\mathbb{D}^3$ | Berezin, $\beta = 1\,\nu$, $q = 6$ | 0.113 | $0.035 \pm 0.019$ |
| $\mathbb{D}^3$ | Berezin, $\beta = 1\,\nu$, $q = 9$ | 0.134 | $0.046 \pm 0.023$ |
| $\mathbb{D}^3$ | Berezin, $\beta = 2\,\nu$, $q = 6$ | 0.141 | $0.049 \pm 0.014$ |
| $\mathbb{D}^3$ | Berezin, $\beta = 2\,\nu$, $q = 9$ | 0.154 | $0.054 \pm 0.018$ |
| $\mathbb{D}^3$ | Berezin, $\beta = 4\,\nu$, $q = 6$ | 0.139 | $0.049 \pm 0.013$ |
| $\mathbb{D}^3$ | Berezin, $\beta = 4\,\nu$, $q = 9$ | 0.142 | $0.054 \pm 0.021$ |

Table S10: Berezin-kernel spectral clustering on the whole-week embeddings (6 embeddings per ball, 10 $K$-means seeds), for $\beta/\nu \in \{0.25, 0.5, 1, 2, 4\}$ and $q \in \{9, 2m\}$, against the angular $K$-means readout.

**Result and diagnosis.** The Berezin readout helps only in $\mathbb{D}^1$ (best ARI 0.928 vs 0.902) and is much worse in $\mathbb{D}^2$ and $\mathbb{D}^3$ (at best 0.73 and 0.70, against 0.951 and 0.977; Table S10). The swarm places students very close to the boundary: on one embedding per ball, the median radius after recentring is 0.951, 0.9994 and 0.9998 in $\mathbb{D}^1$, $\mathbb{D}^2$, $\mathbb{D}^3$, the median pairwise $\varphi$ is 5.0, 13.9 and 16.2, and the 99th percentile of $K$ at $\beta = \nu$ is 0.79, $7 \times 10^{-12}$ and $2 \times 10^{-21}$. In $\mathbb{D}^2$ and $\mathbb{D}^3$ the Gram matrix is nearly diagonal for the tested exponent, with most off-diagonal overlaps numerically negligible. The Berezin transform commutes with all isometries, so its kernel depends on the distance only, and for the exponents examined here the resulting distance-based kernel is extremely local near the boundary. Community structure in these embeddings lives in boundary directions as seen from the barycentre, which is what the angular readout captures. A readout based on Poisson–Szegő boundary features is evaluated in Section S14.

# S7 Complete temporal experimental results and supplementary visualizations

For completeness, this section reports the full numerical results accompanying the synthetic temporal benchmarks and the high-school contact experiments, including the additional plots. Summary findings and the main comparisons are in the main article.

## S7.1 Synthetic benchmark

| Ball | Method | Steps/snap. | MAP | MAP ($t$=30) | Dist. recovery | Comm. ARI | New-edge AUC | Migrant AUC |
|---|---|---|---|---|---|---|---|---|
| $\mathbb{D}^1$ | warm, 20 | 20 | $0.600 \pm 0.008$ | $0.517 \pm 0.027$ | $0.593 \pm 0.053$ | $0.39 \pm 0.17$ | $0.686 \pm 0.021$ | $0.576 \pm 0.073$ |
| $\mathbb{D}^1$ | warm, 100 | 100 | $0.616 \pm 0.008$ | $0.546 \pm 0.037$ | $0.603 \pm 0.054$ | $0.39 \pm 0.17$ | $0.682 \pm 0.026$ | $0.609 \pm 0.066$ |
| $\mathbb{D}^1$ | warm, 300 | 300 | $0.621 \pm 0.009$ | $0.589 \pm 0.036$ | $0.606 \pm 0.054$ | $0.40 \pm 0.17$ | $0.680 \pm 0.026$ | $0.600 \pm 0.054$ |
| $\mathbb{D}^1$ | refit + align | 2000 | $0.701 \pm 0.018$ | $0.694 \pm 0.037$ | $0.660 \pm 0.014$ | $0.47 \pm 0.04$ | $0.762 \pm 0.012$ | $0.618 \pm 0.065$ |
| $\mathbb{D}^1$ | refit, no align | 2000 | $0.701 \pm 0.018$ | $0.694 \pm 0.037$ | $0.660 \pm 0.014$ | $0.47 \pm 0.04$ | $0.762 \pm 0.012$ | $0.514 \pm 0.046$ |
| $\mathbb{D}^2$ | warm, 20 | 20 | $0.854 \pm 0.012$ | $0.817 \pm 0.020$ | $0.715 \pm 0.020$ | $0.71 \pm 0.08$ | $0.698 \pm 0.028$ | $0.787 \pm 0.035$ |
| $\mathbb{D}^2$ | warm, 100 | 100 | $0.906 \pm 0.014$ | $0.897 \pm 0.017$ | $0.760 \pm 0.022$ | $0.79 \pm 0.08$ | $0.766 \pm 0.027$ | $0.945 \pm 0.014$ |
| $\mathbb{D}^2$ | warm, 300 | 300 | $0.931 \pm 0.011$ | $0.930 \pm 0.019$ | $0.784 \pm 0.021$ | $0.83 \pm 0.06$ | $0.818 \pm 0.024$ | $0.977 \pm 0.007$ |
| $\mathbb{D}^2$ | refit + align | 2000 | $0.935 \pm 0.005$ | $0.937 \pm 0.011$ | $0.743 \pm 0.009$ | $0.75 \pm 0.03$ | $0.823 \pm 0.014$ | $0.699 \pm 0.036$ |
| $\mathbb{D}^2$ | refit, no align | 2000 | $0.935 \pm 0.005$ | $0.937 \pm 0.011$ | $0.743 \pm 0.009$ | $0.75 \pm 0.03$ | $0.823 \pm 0.014$ | $0.498 \pm 0.027$ |
| $\mathbb{D}^3$ | warm, 20 | 20 | $0.919 \pm 0.001$ | $0.902 \pm 0.008$ | $0.722 \pm 0.011$ | $0.79 \pm 0.03$ | $0.730 \pm 0.020$ | $0.861 \pm 0.019$ |
| $\mathbb{D}^3$ | warm, 100 | 100 | $0.959 \pm 0.004$ | $0.959 \pm 0.005$ | $0.758 \pm 0.012$ | $0.85 \pm 0.03$ | $0.817 \pm 0.017$ | $0.977 \pm 0.006$ |
| $\mathbb{D}^3$ | warm, 300 | 300 | $0.977 \pm 0.003$ | $0.976 \pm 0.007$ | $0.772 \pm 0.010$ | $0.87 \pm 0.03$ | $0.839 \pm 0.015$ | $0.990 \pm 0.002$ |
| $\mathbb{D}^3$ | refit + align | 2000 | $0.982 \pm 0.003$ | $0.983 \pm 0.003$ | $0.753 \pm 0.010$ | $0.84 \pm 0.03$ | $0.836 \pm 0.012$ | $0.716 \pm 0.021$ |
| $\mathbb{D}^3$ | refit, no align | 2000 | $0.982 \pm 0.003$ | $0.983 \pm 0.003$ | $0.753 \pm 0.010$ | $0.84 \pm 0.03$ | $0.836 \pm 0.012$ | $0.474 \pm 0.010$ |

Table S11: Synthetic stage A, 5 seeds each. Adamic–Adar gives new-edge AUC 0.804 on the same snapshots.

| Setting | Method | MAP | MAP ($t$=30) | Dist. recovery | Per-node dist., migrants | Per-node dist., others |
|---|---|---|---|---|---|---|
| $\mathbb{D}^1$, with migrations | warm, 100 | $0.616 \pm 0.008$ | $0.546 \pm 0.037$ | $0.603 \pm 0.054$ | $0.265 \pm 0.045$ | $0.535 \pm 0.074$ |
| $\mathbb{D}^1$, with migrations | warm, 300 | $0.621 \pm 0.009$ | $0.589 \pm 0.036$ | $0.606 \pm 0.054$ | $0.269 \pm 0.046$ | $0.537 \pm 0.075$ |
| $\mathbb{D}^1$, with migrations | refit + align | $0.701 \pm 0.018$ | $0.694 \pm 0.037$ | $0.660 \pm 0.014$ | $0.547 \pm 0.016$ | $0.595 \pm 0.018$ |
| $\mathbb{D}^2$, with migrations | warm, 100 | $0.906 \pm 0.014$ | $0.897 \pm 0.017$ | $0.760 \pm 0.022$ | $0.436 \pm 0.069$ | $0.730 \pm 0.027$ |
| $\mathbb{D}^2$, with migrations | warm, 300 | $0.931 \pm 0.011$ | $0.930 \pm 0.019$ | $0.784 \pm 0.021$ | $0.615 \pm 0.050$ | $0.757 \pm 0.025$ |
| $\mathbb{D}^2$, with migrations | refit + align | $0.935 \pm 0.005$ | $0.937 \pm 0.011$ | $0.743 \pm 0.009$ | $0.650 \pm 0.015$ | $0.696 \pm 0.010$ |
| $\mathbb{D}^3$, with migrations | warm, 100 | $0.959 \pm 0.004$ | $0.959 \pm 0.005$ | $0.758 \pm 0.012$ | $0.578 \pm 0.036$ | $0.726 \pm 0.014$ |
| $\mathbb{D}^3$, with migrations | warm, 300 | $0.977 \pm 0.003$ | $0.976 \pm 0.007$ | $0.772 \pm 0.010$ | $0.683 \pm 0.026$ | $0.741 \pm 0.012$ |
| $\mathbb{D}^3$, with migrations | refit + align | $0.982 \pm 0.003$ | $0.983 \pm 0.003$ | $0.753 \pm 0.010$ | $0.670 \pm 0.009$ | $0.711 \pm 0.012$ |
| $\mathbb{D}^1$, no migrations | warm, 100 | $0.705 \pm 0.016$ | $0.706 \pm 0.013$ | $0.682 \pm 0.050$ | – | – |
| $\mathbb{D}^1$, no migrations | warm, 300 | $0.706 \pm 0.015$ | $0.708 \pm 0.012$ | $0.684 \pm 0.050$ | – | – |
| $\mathbb{D}^1$, no migrations | refit + align | $0.708 \pm 0.023$ | $0.704 \pm 0.021$ | $0.673 \pm 0.026$ | – | – |

Table S12: Per-node distance recovery separates migrating nodes from the rest. Stage A rows: 5 seeds; no-migration rows: 3 seeds.

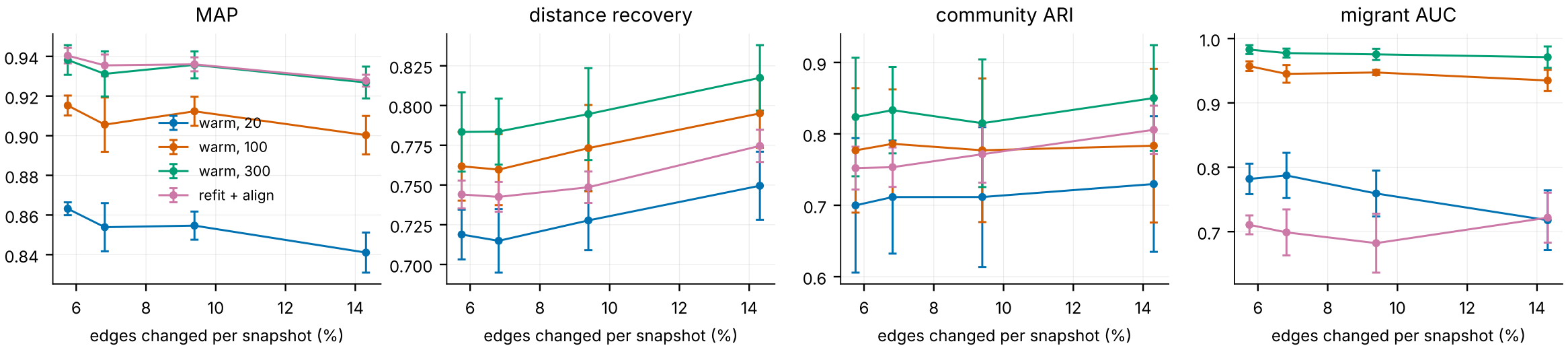


Figure S1: Stage C: metrics against the fraction of edges changing per snapshot ($\mathbb{D}^2$).

| $\varepsilon$ (churn) | Method | MAP | MAP ($t$=30) | Dist. recovery | Comm. ARI | Migrant AUC |
|---|---|---|---|---|---|---|
| 0.025 (5.8%) | warm, 20 | $0.863 \pm 0.003$ | $0.825 \pm 0.002$ | $0.719 \pm 0.016$ | $0.70 \pm 0.09$ | $0.782 \pm 0.024$ |
| 0.025 (5.8%) | warm, 100 | $0.915 \pm 0.005$ | $0.909 \pm 0.004$ | $0.762 \pm 0.022$ | $0.78 \pm 0.09$ | $0.957 \pm 0.008$ |
| 0.025 (5.8%) | warm, 300 | $0.938 \pm 0.007$ | $0.937 \pm 0.006$ | $0.783 \pm 0.025$ | $0.82 \pm 0.08$ | $0.983 \pm 0.007$ |
| 0.025 (5.8%) | refit + align | $0.940 \pm 0.004$ | $0.940 \pm 0.002$ | $0.744 \pm 0.009$ | $0.75 \pm 0.03$ | $0.711 \pm 0.015$ |
| 0.05 (6.8%) | warm, 20 | $0.854 \pm 0.012$ | $0.817 \pm 0.020$ | $0.715 \pm 0.020$ | $0.71 \pm 0.08$ | $0.787 \pm 0.035$ |
| 0.05 (6.8%) | warm, 100 | $0.906 \pm 0.014$ | $0.897 \pm 0.017$ | $0.760 \pm 0.022$ | $0.79 \pm 0.08$ | $0.945 \pm 0.014$ |
| 0.05 (6.8%) | warm, 300 | $0.931 \pm 0.011$ | $0.930 \pm 0.019$ | $0.784 \pm 0.021$ | $0.83 \pm 0.06$ | $0.977 \pm 0.007$ |
| 0.05 (6.8%) | refit + align | $0.935 \pm 0.005$ | $0.937 \pm 0.011$ | $0.743 \pm 0.009$ | $0.75 \pm 0.03$ | $0.699 \pm 0.036$ |
| 0.1 (9.4%) | warm, 20 | $0.855 \pm 0.007$ | $0.829 \pm 0.016$ | $0.728 \pm 0.019$ | $0.71 \pm 0.10$ | $0.759 \pm 0.036$ |
| 0.1 (9.4%) | warm, 100 | $0.912 \pm 0.007$ | $0.910 \pm 0.014$ | $0.773 \pm 0.027$ | $0.78 \pm 0.10$ | $0.947 \pm 0.004$ |
| 0.1 (9.4%) | warm, 300 | $0.936 \pm 0.007$ | $0.932 \pm 0.012$ | $0.795 \pm 0.029$ | $0.81 \pm 0.09$ | $0.975 \pm 0.009$ |
| 0.1 (9.4%) | refit + align | $0.936 \pm 0.004$ | $0.942 \pm 0.010$ | $0.749 \pm 0.010$ | $0.77 \pm 0.04$ | $0.682 \pm 0.046$ |
| 0.2 (14.3%) | warm, 20 | $0.841 \pm 0.010$ | $0.811 \pm 0.015$ | $0.750 \pm 0.021$ | $0.73 \pm 0.09$ | $0.718 \pm 0.046$ |
| 0.2 (14.3%) | warm, 100 | $0.900 \pm 0.010$ | $0.891 \pm 0.011$ | $0.795 \pm 0.022$ | $0.78 \pm 0.11$ | $0.935 \pm 0.017$ |
| 0.2 (14.3%) | warm, 300 | $0.927 \pm 0.008$ | $0.918 \pm 0.008$ | $0.817 \pm 0.021$ | $0.85 \pm 0.07$ | $0.971 \pm 0.017$ |
| 0.2 (14.3%) | refit + align | $0.928 \pm 0.003$ | $0.920 \pm 0.010$ | $0.775 \pm 0.010$ | $0.81 \pm 0.03$ | $0.722 \pm 0.039$ |

Table S13: Stage C in $\mathbb{D}^2$ ($\varepsilon = 0.05$: the 5 stage-A seeds; others 3 seeds). Churn: mean fraction of edges changing per snapshot.

| Corrupted | Method | $\gamma$ | MAP (true graph) | Dist. recovery | Comm. ARI | New-edge AUC | Migrant AUC |
|---|---|---|---|---|---|---|---|
| 10% | warm, 100 | 0 | $0.859 \pm 0.011$ | $0.675 \pm 0.011$ | $0.72 \pm 0.03$ | $0.795 \pm 0.012$ | $0.941 \pm 0.020$ |
| 10% | warm, 100 | 0.1 | $0.858 \pm 0.011$ | $0.675 \pm 0.016$ | $0.74 \pm 0.01$ | $0.792 \pm 0.014$ | $0.940 \pm 0.023$ |
| 10% | warm, 100 | 0.3 | $0.856 \pm 0.012$ | $0.674 \pm 0.011$ | $0.71 \pm 0.04$ | $0.793 \pm 0.015$ | $0.943 \pm 0.027$ |
| 10% | warm, 100 | 1 | $0.845 \pm 0.021$ | $0.667 \pm 0.014$ | $0.69 \pm 0.01$ | $0.782 \pm 0.011$ | $0.943 \pm 0.028$ |
| 10% | refit + align | – | $0.837 \pm 0.015$ | $0.632 \pm 0.005$ | $0.66 \pm 0.02$ | $0.785 \pm 0.013$ | $0.668 \pm 0.007$ |
| 10% | refit, no align | – | $0.837 \pm 0.015$ | $0.632 \pm 0.005$ | $0.66 \pm 0.02$ | $0.785 \pm 0.013$ | $0.495 \pm 0.035$ |
| 30% | warm, 100 | 0 | $0.633 \pm 0.032$ | $0.526 \pm 0.012$ | $0.60 \pm 0.05$ | $0.754 \pm 0.012$ | $0.854 \pm 0.022$ |
| 30% | warm, 100 | 0.1 | $0.636 \pm 0.033$ | $0.526 \pm 0.015$ | $0.60 \pm 0.05$ | $0.751 \pm 0.014$ | $0.869 \pm 0.026$ |
| 30% | warm, 100 | 0.3 | $0.639 \pm 0.035$ | $0.521 \pm 0.010$ | $0.64 \pm 0.06$ | $0.759 \pm 0.007$ | $0.873 \pm 0.028$ |
| 30% | warm, 100 | 1 | $0.645 \pm 0.037$ | $0.511 \pm 0.013$ | $0.66 \pm 0.05$ | $0.760 \pm 0.005$ | $0.912 \pm 0.025$ |
| 30% | refit + align | – | $0.616 \pm 0.029$ | $0.506 \pm 0.008$ | $0.49 \pm 0.01$ | $0.737 \pm 0.011$ | $0.630 \pm 0.029$ |
| 30% | refit, no align | – | $0.616 \pm 0.029$ | $0.506 \pm 0.008$ | $0.49 \pm 0.01$ | $0.737 \pm 0.011$ | $0.498 \pm 0.013$ |

Table S14: Stage B2 in $\mathbb{D}^2$, 3 seeds. In every snapshot a fraction of the true edges is dropped and as many spurious edges are added; the swarm sees only the noisy graph.

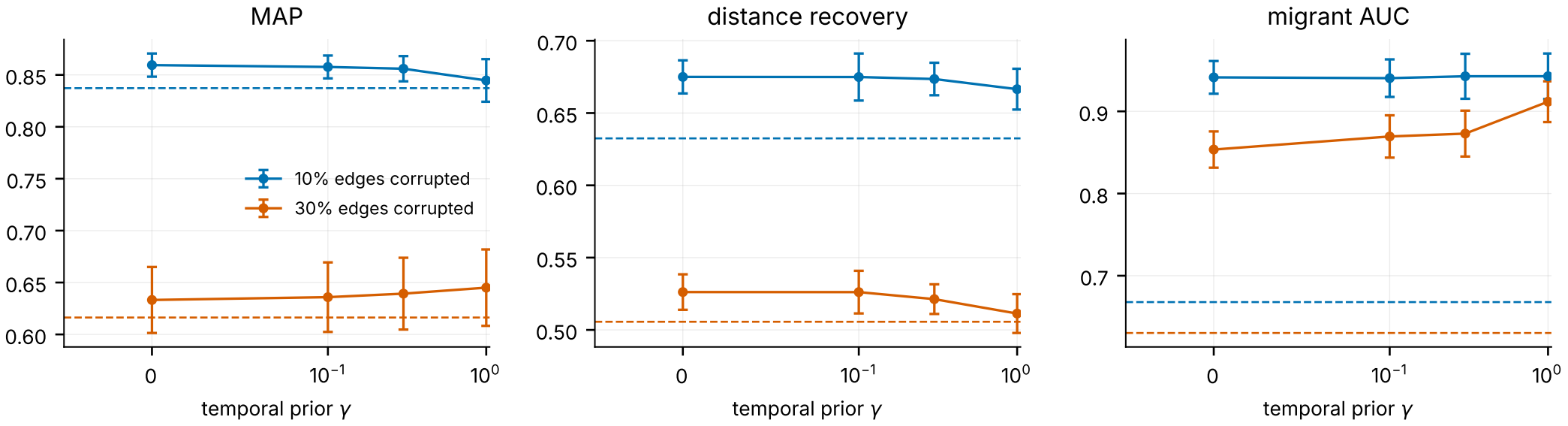


Figure S2: Stage B2: effect of the temporal prior $\gamma$ (warm start, 100 steps); dashed: refit with alignment.

## S7.2 High school

| Ball | Method | Class ARI | Field ARI | AUC next hour | AUC, new pairs | Displacement |
|---|---|---|---|---|---|---|
| $\mathbb{D}^1$ | warm, 5 | $0.74 \pm 0.06$ | $0.33 \pm 0.08$ | $0.898 \pm 0.005$ | $0.864 \pm 0.005$ | $0.20 \pm 0.00$ |
| $\mathbb{D}^1$ | warm, 10 | $0.79 \pm 0.05$ | $0.35 \pm 0.07$ | $0.905 \pm 0.003$ | $0.869 \pm 0.004$ | $0.34 \pm 0.00$ |
| $\mathbb{D}^1$ | warm, 20 | $0.80 \pm 0.03$ | $0.33 \pm 0.08$ | $0.905 \pm 0.002$ | $0.863 \pm 0.003$ | $0.58 \pm 0.00$ |
| $\mathbb{D}^1$ | warm, 50 | $0.77 \pm 0.01$ | $0.42 \pm 0.12$ | $0.899 \pm 0.002$ | $0.846 \pm 0.004$ | $1.00 \pm 0.01$ |
| $\mathbb{D}^1$ | warm, 100 | $0.73 \pm 0.00$ | $0.46 \pm 0.08$ | $0.897 \pm 0.003$ | $0.842 \pm 0.005$ | $1.31 \pm 0.02$ |
| $\mathbb{D}^1$ | warm, 300 | $0.71 \pm 0.01$ | $0.49 \pm 0.03$ | $0.896 \pm 0.004$ | $0.840 \pm 0.006$ | $1.47 \pm 0.02$ |
| $\mathbb{D}^1$ | refit + align | $0.44 \pm 0.00$ | $0.23 \pm 0.03$ | $0.831 \pm 0.002$ | $0.723 \pm 0.004$ | $3.34 \pm 0.00$ |
| $\mathbb{D}^1$ | refit, no align | $0.44 \pm 0.00$ | $0.23 \pm 0.03$ | $0.831 \pm 0.002$ | $0.723 \pm 0.004$ | $3.65 \pm 0.03$ |
| $\mathbb{D}^1$ | whole-week embedding† | $0.91 \pm 0.04$ | $0.56 \pm 0.13$ | – | – | – |
| $\mathbb{D}^2$ | warm, 5 | $0.81 \pm 0.01$ | $0.38 \pm 0.10$ | $0.909 \pm 0.005$ | $0.875 \pm 0.008$ | $0.21 \pm 0.00$ |
| $\mathbb{D}^2$ | warm, 10 | $0.83 \pm 0.02$ | $0.44 \pm 0.07$ | $0.916 \pm 0.004$ | $0.878 \pm 0.005$ | $0.38 \pm 0.00$ |
| $\mathbb{D}^2$ | warm, 20 | $0.83 \pm 0.01$ | $0.47 \pm 0.09$ | $0.915 \pm 0.002$ | $0.871 \pm 0.003$ | $0.65 \pm 0.00$ |
| $\mathbb{D}^2$ | warm, 50 | $0.77 \pm 0.00$ | $0.57 \pm 0.04$ | $0.912 \pm 0.000$ | $0.862 \pm 0.000$ | $1.16 \pm 0.01$ |
| $\mathbb{D}^2$ | warm, 100 | $0.70 \pm 0.01$ | $0.62 \pm 0.07$ | $0.907 \pm 0.001$ | $0.852 \pm 0.002$ | $1.56 \pm 0.00$ |
| $\mathbb{D}^2$ | warm, 300 | $0.60 \pm 0.00$ | $0.58 \pm 0.02$ | $0.896 \pm 0.001$ | $0.832 \pm 0.003$ | $1.96 \pm 0.01$ |
| $\mathbb{D}^2$ | refit + align | $0.46 \pm 0.01$ | $0.31 \pm 0.01$ | $0.858 \pm 0.001$ | $0.764 \pm 0.001$ | $2.99 \pm 0.01$ |
| $\mathbb{D}^2$ | refit, no align | $0.46 \pm 0.01$ | $0.31 \pm 0.01$ | $0.858 \pm 0.001$ | $0.764 \pm 0.001$ | $3.33 \pm 0.02$ |
| $\mathbb{D}^2$ | whole-week embedding† | $0.95 \pm 0.01$ | $0.82 \pm 0.13$ | – | – | – |
| $\mathbb{D}^3$ | warm, 5 | $0.84 \pm 0.03$ | $0.52 \pm 0.13$ | $0.914 \pm 0.003$ | $0.879 \pm 0.005$ | $0.21 \pm 0.00$ |
| $\mathbb{D}^3$ | warm, 10 | $0.87 \pm 0.02$ | $0.56 \pm 0.16$ | $0.920 \pm 0.003$ | $0.881 \pm 0.004$ | $0.38 \pm 0.00$ |
| $\mathbb{D}^3$ | warm, 20 | $0.86 \pm 0.01$ | $0.60 \pm 0.16$ | $0.918 \pm 0.001$ | $0.872 \pm 0.002$ | $0.66 \pm 0.00$ |
| $\mathbb{D}^3$ | warm, 50 | $0.77 \pm 0.02$ | $0.66 \pm 0.09$ | $0.911 \pm 0.001$ | $0.858 \pm 0.002$ | $1.18 \pm 0.00$ |
| $\mathbb{D}^3$ | warm, 100 | $0.67 \pm 0.01$ | $0.58 \pm 0.05$ | $0.900 \pm 0.001$ | $0.838 \pm 0.002$ | $1.57 \pm 0.00$ |
| $\mathbb{D}^3$ | warm, 300 | $0.56 \pm 0.01$ | $0.44 \pm 0.01$ | $0.887 \pm 0.002$ | $0.815 \pm 0.004$ | $1.88 \pm 0.00$ |
| $\mathbb{D}^3$ | refit + align | $0.46 \pm 0.00$ | $0.31 \pm 0.00$ | $0.856 \pm 0.001$ | $0.762 \pm 0.001$ | $2.59 \pm 0.00$ |
| $\mathbb{D}^3$ | refit, no align | $0.46 \pm 0.00$ | $0.31 \pm 0.00$ | $0.856 \pm 0.001$ | $0.762 \pm 0.001$ | $2.91 \pm 0.02$ |
| $\mathbb{D}^3$ | whole-week embedding† | $0.98 \pm 0.01$ | $0.92 \pm 0.05$ | – | – | – |
| graph | Louvain per window (21 communities) | 0.62 | 0.29 | – | – | – |
| graph | contact in current window | – | – | 0.809 | – | – |
| graph | cumulative contact history | – | – | 0.908 | 0.855 | – |
| graph | Adamic–Adar, current window | – | – | 0.740 | 0.676 | – |

Table S15: Hourly windows (41), three seeds. † Reference using the whole week's contacts.

| Ball | Method | Class ARI | Field ARI | AUC next day | AUC, new pairs | Displacement |
|---|---|---|---|---|---|---|
| $\mathbb{D}^1$ | warm, 20 | $0.90 \pm 0.04$ | $0.74 \pm 0.19$ | $0.895 \pm 0.010$ | $0.849 \pm 0.016$ | $0.52 \pm 0.00$ |
| $\mathbb{D}^1$ | warm, 50 | $0.90 \pm 0.04$ | $0.73 \pm 0.20$ | $0.891 \pm 0.009$ | $0.840 \pm 0.014$ | $0.79 \pm 0.01$ |
| $\mathbb{D}^1$ | warm, 100 | $0.91 \pm 0.04$ | $0.72 \pm 0.21$ | $0.892 \pm 0.008$ | $0.841 \pm 0.013$ | $0.88 \pm 0.02$ |
| $\mathbb{D}^1$ | warm, 300 | $0.89 \pm 0.03$ | $0.68 \pm 0.24$ | $0.892 \pm 0.009$ | $0.840 \pm 0.013$ | $0.96 \pm 0.03$ |
| $\mathbb{D}^1$ | refit + align | $0.82 \pm 0.02$ | $0.72 \pm 0.17$ | $0.883 \pm 0.007$ | $0.825 \pm 0.012$ | $2.33 \pm 0.17$ |
| $\mathbb{D}^1$ | refit, no align | $0.82 \pm 0.02$ | $0.72 \pm 0.17$ | $0.883 \pm 0.007$ | $0.825 \pm 0.012$ | $2.95 \pm 0.37$ |
| $\mathbb{D}^1$ | whole-week embedding† | $0.90 \pm 0.01$ | $0.80 \pm 0.25$ | – | – | – |
| $\mathbb{D}^2$ | warm, 20 | $0.93 \pm 0.01$ | $0.73 \pm 0.08$ | $0.901 \pm 0.006$ | $0.851 \pm 0.010$ | $0.64 \pm 0.00$ |
| $\mathbb{D}^2$ | warm, 50 | $0.92 \pm 0.02$ | $0.78 \pm 0.10$ | $0.899 \pm 0.005$ | $0.846 \pm 0.009$ | $1.13 \pm 0.01$ |
| $\mathbb{D}^2$ | warm, 100 | $0.90 \pm 0.02$ | $0.84 \pm 0.07$ | $0.898 \pm 0.004$ | $0.844 \pm 0.006$ | $1.51 \pm 0.01$ |
| $\mathbb{D}^2$ | warm, 300 | $0.90 \pm 0.01$ | $0.82 \pm 0.04$ | $0.896 \pm 0.003$ | $0.840 \pm 0.005$ | $1.92 \pm 0.03$ |
| $\mathbb{D}^2$ | refit + align | $0.88 \pm 0.00$ | $0.77 \pm 0.04$ | $0.890 \pm 0.001$ | $0.831 \pm 0.003$ | $3.03 \pm 0.06$ |
| $\mathbb{D}^2$ | refit, no align | $0.88 \pm 0.00$ | $0.77 \pm 0.04$ | $0.890 \pm 0.001$ | $0.831 \pm 0.003$ | $3.63 \pm 0.17$ |
| $\mathbb{D}^2$ | whole-week embedding† | $0.96 \pm 0.01$ | $0.75 \pm 0.02$ | – | – | – |
| $\mathbb{D}^3$ | warm, 20 | $0.95 \pm 0.01$ | $0.84 \pm 0.13$ | $0.892 \pm 0.002$ | $0.839 \pm 0.002$ | $0.68 \pm 0.00$ |
| $\mathbb{D}^3$ | warm, 50 | $0.95 \pm 0.01$ | $0.85 \pm 0.12$ | $0.899 \pm 0.001$ | $0.844 \pm 0.000$ | $1.30 \pm 0.01$ |
| $\mathbb{D}^3$ | warm, 100 | $0.94 \pm 0.01$ | $0.85 \pm 0.09$ | $0.897 \pm 0.001$ | $0.840 \pm 0.001$ | $1.79 \pm 0.01$ |
| $\mathbb{D}^3$ | warm, 300 | $0.94 \pm 0.00$ | $0.87 \pm 0.07$ | $0.896 \pm 0.001$ | $0.838 \pm 0.002$ | $2.33 \pm 0.02$ |
| $\mathbb{D}^3$ | refit + align | $0.92 \pm 0.01$ | $0.85 \pm 0.02$ | $0.889 \pm 0.002$ | $0.826 \pm 0.003$ | $4.32 \pm 0.19$ |
| $\mathbb{D}^3$ | refit, no align | $0.92 \pm 0.01$ | $0.85 \pm 0.02$ | $0.889 \pm 0.002$ | $0.826 \pm 0.003$ | $4.97 \pm 0.16$ |
| $\mathbb{D}^3$ | whole-week embedding† | $0.98 \pm 0.00$ | $0.94 \pm 0.03$ | – | – | – |
| graph | Louvain per window (8 communities) | 0.89 | 0.45 | – | – | – |
| graph | contact in current window | – | – | 0.894 | – | – |
| graph | cumulative contact history | – | – | 0.907 | 0.854 | – |
| graph | Adamic–Adar, current window | – | – | 0.887 | 0.833 | – |

Table S16: Daily windows (5), three seeds.

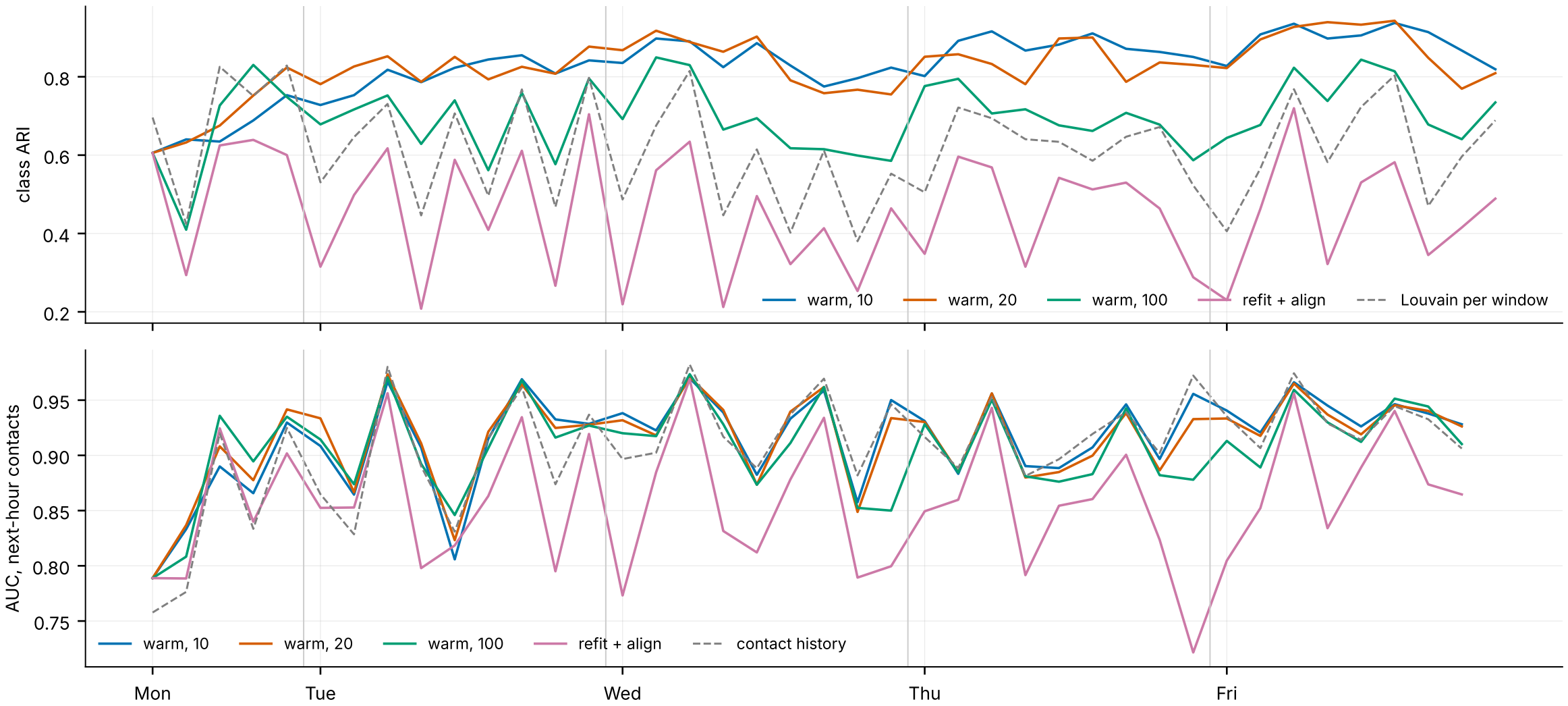


Figure S3: Hourly windows in $\mathbb{D}^2$ (mean over seeds): class ARI (top) and AUC of next-hour contacts (bottom) of the step-limited warm start, with Louvain on each hourly graph and the contact-history baseline.

| Method | Class ARI | Field ARI | AUC next hour | AUC, new pairs | Displacement |
|---|---|---|---|---|---|
| step-limited warm start, 10 steps | $0.83 \pm 0.02$ | $0.44 \pm 0.07$ | $0.916 \pm 0.004$ | $0.878 \pm 0.005$ | $0.38 \pm 0.00$ |
| step-limited warm start, 20 steps | $0.83 \pm 0.01$ | $0.47 \pm 0.09$ | $0.915 \pm 0.002$ | $0.871 \pm 0.003$ | $0.65 \pm 0.00$ |
| refit + align | $0.46 \pm 0.01$ | $0.31 \pm 0.01$ | $0.858 \pm 0.001$ | $0.764 \pm 0.001$ | $2.99 \pm 0.01$ |
| data-Hebbian, $\varepsilon = 0.1$ | $0.90 \pm 0.02$ | $0.82 \pm 0.05$ | $0.935 \pm 0.000$ | $0.912 \pm 0.000$ | $0.23 \pm 0.00$ |
| data-Hebbian, $\varepsilon = 0.3$ | $0.91 \pm 0.01$ | $0.80 \pm 0.10$ | $0.940 \pm 0.000$ | $0.915 \pm 0.001$ | $0.41 \pm 0.01$ |
| data-Hebbian, $\varepsilon = 0.6$ | $0.85 \pm 0.02$ | $0.80 \pm 0.06$ | $0.934 \pm 0.000$ | $0.900 \pm 0.000$ | $0.74 \pm 0.01$ |
| data-Hebbian, $\varepsilon = 0.3$, 300 steps | $0.91 \pm 0.01$ | $0.88 \pm 0.00$ | $0.941 \pm 0.000$ | $0.916 \pm 0.001$ | $0.49 \pm 0.01$ |
| geometric Hebbian, $\varepsilon = 0.3$, $\eta = 0.5$ | $0.92 \pm 0.01$ | $0.86 \pm 0.05$ | $0.941 \pm 0.000$ | $0.919 \pm 0.001$ | $0.24 \pm 0.01$ |
| Hebbian/anti-Hebbian, $\varepsilon = 0.1$ | $0.89 \pm 0.01$ | $0.85 \pm 0.05$ | $0.931 \pm 0.000$ | $0.907 \pm 0.001$ | $0.29 \pm 0.01$ |
| Hebbian/anti-Hebbian, $\varepsilon = 0.3$ | $0.91 \pm 0.01$ | $0.89 \pm 0.03$ | $0.940 \pm 0.001$ | $0.918 \pm 0.001$ | $0.38 \pm 0.01$ |
| decayed graph, $\varepsilon = 0.1$: Louvain (8 comm.) / reg. spectral | 0.92 / 0.86 | – | 0.886 | 0.811 | – |
| decayed graph, $\varepsilon = 0.3$: Louvain (8 comm.) / reg. spectral | 0.91 / 0.86 | – | 0.887 | 0.810 | – |
| decayed graph, $\varepsilon = 0.6$: Louvain (9 comm.) / reg. spectral | 0.87 / 0.77 | – | 0.886 | 0.808 | – |
| cumulative contact history (no decay) | – | – | 0.908 | 0.855 | – |
| Louvain on the current window only | 0.62 | – | – | – | – |

Table S17: Hourly windows, $\mathbb{D}^2$, three seeds (the baselines are deterministic). Step-limited warm start and refit from Table S15.

Figure S4 shows the whole-week embedding in the disc. It uses contacts from the entire week and is therefore a retrospective view of the class structure, not a causal representation.

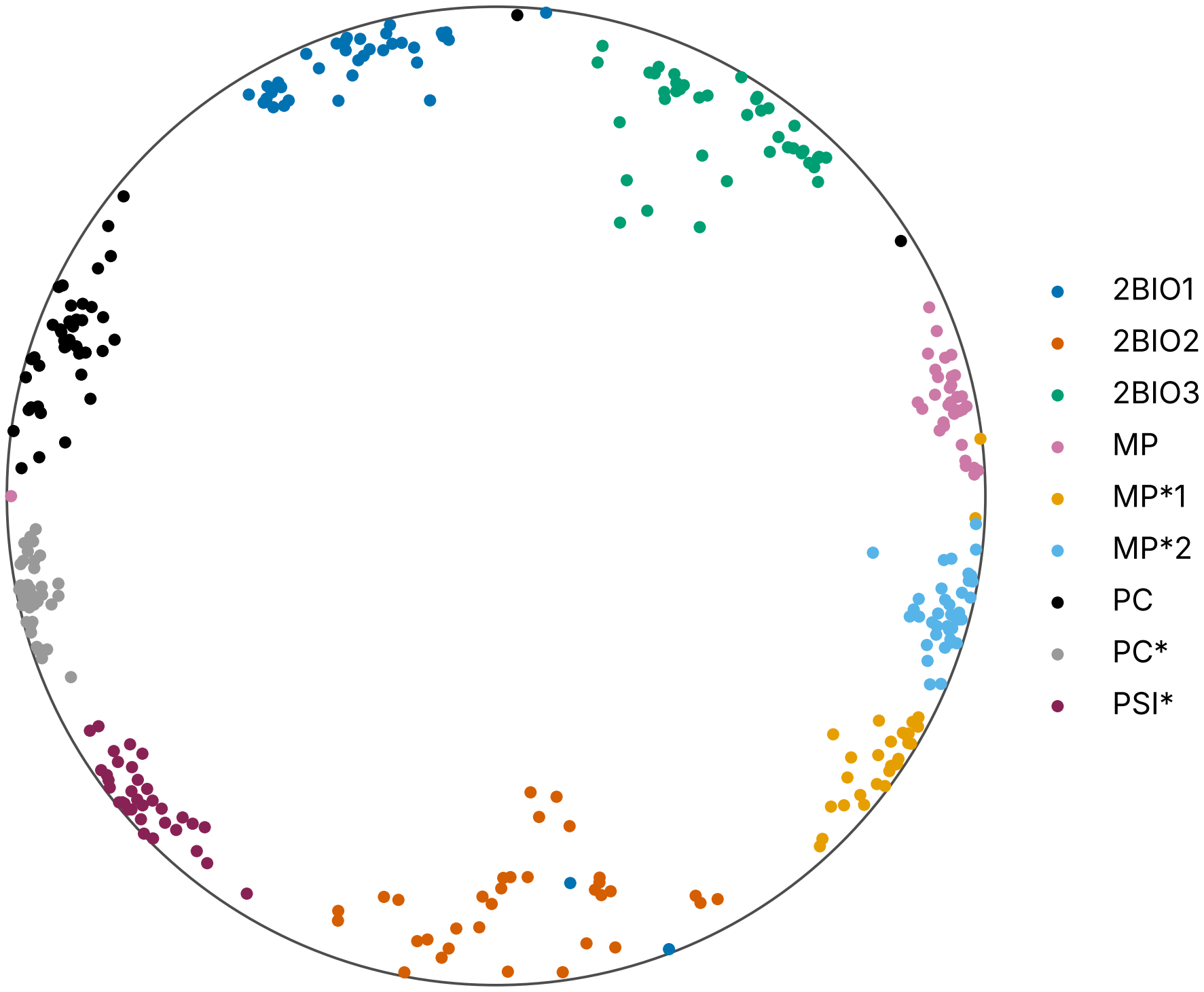


Figure S4: Embedding of the whole week's contacts in the Poincaré disc (balanced). The nine classes occupy angular sectors, and classes of the same field are neighbours.

# S8 Networks used in the comparison of geometries

The comparison of Euclidean, real hyperbolic and Bergman geometries in the main article uses, besides WordNet mammals and PolBlogs, four networks. *Disease* is the tree-structured network of [1]. *AS-733* is the Internet at the level of autonomous systems [2]; following the hyperbolic temporal-embedding literature we use its 30 snapshots between 1997 and 2000 and restrict it to the 2000 most connected autonomous systems. *Email-Eu-core* is the temporal e-mail network of a European research institution [3] (986 people, 803 days). Its original directed sender–recipient interactions are symmetrized into unordered pairs, giving 16,064 distinct undirected edges in the full-period aggregate. The *high-school* network is the SocioPatterns contact network of the main article, aggregated over the whole week. All networks are symmetrized and embedded with the diastasis ranking loss at four real dimensions, with the protocol of the main article (three seeds, step size chosen by the training loss on seed 0).

**Gromov $\delta$.** For a quadruple of nodes $x, y, z, w$ let $S_1 \geq S_2 \geq S_3$ be the three sums $d(x, y)+d(z, w)$, $d(x, z)+d(y, w)$, $d(x, w)+d(y, z)$ of shortest-path distances. The four-point value is $(S_1 - S_2)/2$; it vanishes for every quadruple of a tree [4]. We report its mean over 500,000 random quadruples of the largest connected component. The maximum over quadruples is less informative here, because the diameters are small (2–13).

**Degree heterogeneity.** As a measure of hubs we use, following [5], the Gini coefficient $G = \sum_i (2i - n - 1)k_{(i)}/(n \sum_i k_i)$ of the degrees $k_{(1)} \leq \cdots \leq k_{(n)}$ of the same graph (largest connected component, symmetrized, without self-loops). It is 0 when all degrees are equal and approaches 1 when the degrees are concentrated on a few hubs. Table S18 lists both measures. We do not use the ratio of the maximum to the mean degree, because the transitive closure of WordNet joins the root to every node and makes this ratio uninformative. Neither measure alone orders the gains in the main article: the high school and PolBlogs have similar $\delta$ but very different Gini coefficients, and the Bergman ball is ahead of the real ball on the three networks that combine a large Gini coefficient with a non-tree structure.

| Network | Nodes | Edges | Mean degree | Diameter | mean $\delta$ | Gini |
| --- | ---: | ---: | ---: | ---: | ---: | ---: |
| Disease | 1044 | 1043 | 2.0 | 10 | 0.000 | 0.40 |
| WordNet mammals | 1170 | 6448 | 11.0 | 2 | 0.002 | 0.51 |
| AS-733 (Internet) | 1999 | 8700 | 8.7 | 6 | 0.148 | 0.59 |
| Email-Eu-core | 986 | 16064 | 32.6 | 7 | 0.190 | 0.54 |
| PolBlogs | 1222 | 16714 | 27.4 | 8 | 0.204 | 0.62 |
| High school (whole week) | 327 | 5818 | 35.6 | 4 | 0.229 | 0.21 |

Table S18: Networks of the comparison of geometries: largest connected component of the aggregated, undirected graph.

# S9 Step-size sensitivity of the Bernoulli links

| Loss | $\eta = 0.01$ | $\eta = 0.03$ | $\eta = 0.1$ |
|---|---|---|---|
| BFD | 20 912 / 31.0 / 0.458 | 18 383 / 11.3 / 0.551 | 17 885 / 7.8 / 0.570 |
| Born | 23 008 / 21.3 / 0.376 | 22 985 / 21.0 / 0.376 | 22 967 / 20.8 / 0.377 |
| Diastasis | 18 280 / 5.6 / 0.937 | 17 434 / 4.3 / 0.947 | 16 796 / 3.3 / 0.954 |

Table S19: WordNet mammals in $\mathbb{D}^2$, 2000 steps, seed 0: final training loss / mean rank / MAP for each step size.

The loss comparison in the main article uses the same fixed training budget and step-size grid for all losses. Table S19 reports 2000-step runs at three step sizes. Within this budget, BFD improves substantially as the step size increases and performs best at the upper boundary of the tested grid. This demonstrates sensitivity to optimization but, by itself, does not establish whether the model has converged or what it could achieve with further tuning. The Born link changes little across the tested step sizes, which alone does not identify the source of its lower reconstruction MAP. Longer-training experiments would be needed to assess convergence and the attainable performance of these objectives. Thus, the BFD and Born results in the main article are comparisons under the stated protocol, not upper bounds on either model.

# S10 Computational run times

Table S20 reports the measured execution times for the high-school temporal experiments. The timings include JAX compilation overhead, which can dominate short runs. Consequently, differences between configurations with small numbers of optimization steps should not be interpreted as precise computational speed comparisons.

| Ball | Method | runs | seconds (41 windows) |
|---|---|---:|---:|
| $\mathbb{D}^1$ | refit + align | 3 | 184 |
| $\mathbb{D}^1$ | warm, 5 | 3 | 50 |
| $\mathbb{D}^1$ | warm, 10 | 3 | 30 |
| $\mathbb{D}^1$ | warm, 20 | 3 | 56 |
| $\mathbb{D}^1$ | warm, 50 | 3 | 35 |
| $\mathbb{D}^1$ | warm, 100 | 3 | 39 |
| $\mathbb{D}^1$ | warm, 300 | 3 | 56 |
| $\mathbb{D}^2$ | refit + align | 3 | 199 |
| $\mathbb{D}^2$ | warm, 5 | 3 | 50 |
| $\mathbb{D}^2$ | warm, 10 | 3 | 30 |
| $\mathbb{D}^2$ | warm, 20 | 3 | 55 |
| $\mathbb{D}^2$ | warm, 50 | 3 | 36 |
| $\mathbb{D}^2$ | warm, 100 | 3 | 41 |
| $\mathbb{D}^2$ | warm, 300 | 3 | 60 |
| $\mathbb{D}^2$ | plastic, Hebbian/anti-Hebbian, $\varepsilon = 0.1$ | 3 | 22 |
| $\mathbb{D}^2$ | plastic, Hebbian/anti-Hebbian, $\varepsilon = 0.3$ | 3 | 22 |
| $\mathbb{D}^2$ | plastic, geometric Hebbian, $\varepsilon = 0.3$ | 3 | 24 |
| $\mathbb{D}^2$ | plastic, data-Hebbian, $\varepsilon = 0.1$ | 3 | 41 |
| $\mathbb{D}^2$ | plastic, data-Hebbian, $\varepsilon = 0.3$ | 3 | 23 |
| $\mathbb{D}^2$ | plastic, data-Hebbian, $\varepsilon = 0.3$, 300 steps | 3 | 65 |
| $\mathbb{D}^2$ | plastic, data-Hebbian, $\varepsilon = 0.6$ | 3 | 23 |
| $\mathbb{D}^3$ | refit + align | 3 | 204 |
| $\mathbb{D}^3$ | warm, 5 | 3 | 47 |
| $\mathbb{D}^3$ | warm, 10 | 3 | 26 |
| $\mathbb{D}^3$ | warm, 20 | 3 | 56 |
| $\mathbb{D}^3$ | warm, 50 | 3 | 35 |
| $\mathbb{D}^3$ | warm, 100 | 3 | 41 |
| $\mathbb{D}^3$ | warm, 300 | 3 | 59 |

Table S20: Wall-clock execution times for all 41 hourly high-school windows, averaged over three seeds on one CPU thread. Times include JAX compilation. Independent refits require approximately 199 seconds in $\mathbb{D}^2$, whereas selected plastic-swarm configurations require 22–24 seconds.

# S11 Reproduction of the temporal experiments

The temporal experiments were implemented in Python using JAX and the `bswarm` package. Table S21 summarizes the principal scripts; all paths are relative to the root directory of the code archive.

| Experiment | Scripts and reproduction instructions |
| --- | --- |
| Synthetic benchmarks | `experiments/exp_temporal2.py`<br>Using the configurations in Table S2.<br>`experiments/run_temporal_queue.sh`<br>`experiments/make_temporal_report.py` |
| High-school warm start and independent refitting | `experiments/exp_highschool.py`<br>*Parameters:* `-window hour|day`, `-m {1,2,3}`, `-seed {0,1,2}`.<br>`experiments/make_highschool_report.py` |
| Plastic couplings | `experiments/exp_plastic.py`<br>*Parameters:* `-m 2`, `-seed {0,1,2}`.<br>`experiments/make_plastic_report.py` |
| Published-protocol and spectral baselines | `experiments/exp_lit_baselines.py`<br>`experiments/exp_spectral_lowdim.py`<br>`experiments/make_lit_figure.py` |
| Berezin-kernel spectral readout | `experiments/exp_berezin_spectral.py` |
| Supplementary tables | `experiments/make_sm_temporal.py`<br>Generates the supplementary result tables. |

Table S21: Main scripts for reproducing the temporal experiments and generating their numerical reports. All paths are relative to the root directory of the code archive.

The code archive also contains the high-school contact dataset, the numerical results and the intermediate outputs used to prepare the figures and tables.

# S12 Additional geometry control: High-school class recovery

To distinguish the effect of the ranking objective from that of the underlying geometry, we compare the recovery of the nine high-school classes using the same diastasis-based ranking-loss formulation in three spaces of equal real dimension.

All embeddings are trained on the aggregated whole-week contact graph. The experiment uses three seeds, with the learning rate selected according to the training loss for seed 0.

| Geometry | Class ARI | MAP | Training loss (range) |
| --- | --- | --- | --- |
| Bergman $\mathbb{D}^2$ | $0.952 \pm 0.013$ | 0.797 | 31 400–32 600 |
| Poincaré $\mathbb{B}^4$ | $0.987 \pm 0.005$ | 0.810 | 30 700–31 400 |
| Euclidean $\mathbb{R}^4$ | $0.989 \pm 0.003$ | 0.797 | 35 800–36 300 |

Table S22: High-school whole-week embedding at four real coordinates per node. Class recovery is measured by the adjusted Rand index (ARI). Results are based on three seeds, with the learning rate selected using the training loss for seed 0.

The three geometries yield comparable reconstruction MAP, whereas Euclidean and real hyperbolic embeddings achieve higher class ARI than the Bergman embedding under this protocol. These results indicate that negative curvature is not necessary for high class-recovery accuracy under the

tested ranking-loss protocol. However, they do not fully isolate the effects of the ranking objective, geometry and optimization.

# S13 Exploratory temporal prediction on additional networks

We extend the temporal link-prediction comparison to two additional real networks: Email-Eu-core and AS-733. Email-Eu-core contains 986 nodes observed over 803 days, aggregated into 19 nonempty 30-day windows. AS-733 contains 30 snapshots from 1997–2000, restricted to the 2000 most connected autonomous systems. For both networks, the second half of the temporal windows is used for evaluation.

| Method | Metric | High school | Email-Eu-core | AS-733 |
| --- | --- | --- | --- | --- |
| Spectral memory embedding, $d = 4$ | AUC | 0.917 | 0.855–0.861 | – |
| | AUC new | 0.900 | 0.811–0.831 | – |
| Tuned memory | AUC | 0.913 | 0.926 | 0.985 |
| | AUC new | 0.851–0.854 | 0.838 | 0.729 |
| Memory + common neighbours | AUC | 0.953–0.954 | 0.971 | 0.995 |
| | AUC new | 0.930–0.935 | 0.943 | 0.905 |
| Euclidean swarm $\mathbb{R}^4$ | AUC | 0.945–0.946 | 0.931–0.935 | 0.933–0.939 |
| | AUC new | 0.922–0.927 | 0.896–0.904 | 0.859–0.879 |
| Bergman swarm $\mathbb{D}^2$ | AUC | 0.947–0.949 | 0.940–0.945 | 0.956–0.974 |
| | AUC new | 0.923–0.929 | 0.907–0.913 | 0.908–0.931 |
| Bergman minus Euclidean | AUC new | $\approx 0.00$ | $\approx +0.01$ | +0.04–0.07 |

Table S23: Exploratory next-window link prediction on three real temporal networks. Swarm ranges cover data-Hebbian, geometric Hebbian and delta plasticity with $\varepsilon = 0.3$. The high-school Bergman results use three seeds; other swarm configurations use one seed. Ranges across plasticity rules are not uncertainty intervals.

On AS-733, the Bergman swarm achieves new-edge AUC of 0.908–0.931, compared with 0.905 for the tuned memory-plus-common-neighbour baseline and 0.859–0.879 for the Euclidean swarm. On Email-Eu-core, the Bergman swarm improves upon the Euclidean model but remains below the tuned memory-plus-common-neighbour baseline.

Overall AUC remains higher for the memory-based baseline on both networks. These exploratory comparisons suggest that geometry may matter more for predicting new links in networks with pronounced hubs, but the single-seed results do not establish a statistically reliable advantage.

# S14 Exploratory Poisson–Szegő boundary readout

The Berezin-kernel readout of Section S6 performed poorly in higher-dimensional Bergman balls. Here we examine a readout based on boundary features given by the Poisson–Szegő kernel.

The configuration is first recentered at its holomorphic barycenter. For $M = 4000$ uniformly sampled boundary points $\zeta$, each node $z$ is represented by the features

$$P(z, \zeta)^s, \qquad P(z, \zeta) = \frac{(1 - |z|^2)^m}{|1 - \langle z, \zeta \rangle|^{2m}}.$$

The features are normalized per node, and their Gram matrix is used for spectral clustering with nine eigenvectors and $K$-means ($K = 9$).

Table S24 compares the Poisson–Szegő readout with angular $K$-means and the previously tested Berezin-kernel readout. The Poisson–Szegő ranges correspond to $s \in \{0.05, 0.10, 0.15, 0.20\}$.

The Poisson–Szegő readout substantially improves class recovery over the Berezin-kernel readout in $\mathbb{D}^2$ and $\mathbb{D}^3$. In $\mathbb{D}^2$, the embeddings achieve class ARI 0.962–0.979, compared with 0.730 for the Berezin readout and 0.951 for angular $K$-means.

The improvement is not uniform across all tasks. In particular, field recovery in $\mathbb{D}^3$ does not consistently improve over angular $K$-means. Thus, the boundary-feature readout provides a promising alternative to the Berezin kernel, rather than a universally superior readout.

| **Ball** | **ARI** | **Angular** | **Berezin** | **Poisson–Szegő** |
|---|---|---|---|---|
| $\mathbb{D}^1$ | Classes | 0.902 | 0.928 | 0.921–0.922 |
| | Fields | 0.684 | – | 0.687–0.689 |
| $\mathbb{D}^2$ | Classes | 0.951 | 0.730 | 0.962–0.979 |
| | Fields | 0.783 | – | 0.754–0.785 |
| $\mathbb{D}^3$ | Classes | 0.977 | 0.700 | 0.967–0.978 |
| | Fields | 0.929 | – | 0.772–0.901 |

Table S24: Poisson–Szegő spectral readout on the six whole-week high-school embeddings per ball. ARI is reported for the nine classes and their educational fields. Poisson–Szegő ranges cover four values of $s$. Berezin results are available for class ARI only (Section S6). Higher values are better.


	
\end{document}